\RequirePackage{iftex}
\ifPDFTeX\pdfoutput=1\fi
\documentclass[10pt,twocolumn,letterpaper]{article}
\usepackage[T1]{fontenc}
\usepackage[pagenumbers]{cvpr}

\usepackage{booktabs}
\usepackage{colortbl}
\usepackage{amsmath,amssymb}
\usepackage{graphicx}
\usepackage{caption}
\definecolor{oursbg}{RGB}{228,241,250}

\definecolor{bestbg}{RGB}{205,227,255}
\definecolor{bestfg}{RGB}{10,55,135}
\definecolor{secondbg}{RGB}{239,246,255}
\definecolor{secondfg}{RGB}{49,113,180}
\definecolor{rankBestBlue}{RGB}{205,227,255}
\definecolor{rankSecondBlue}{RGB}{243,249,255}

\usepackage{array}
\definecolor{bestbg}{RGB}{219,234,250}
\definecolor{bestfg}{RGB}{15,60,120}
\definecolor{secondfg}{RGB}{55,113,171}
\newcommand{\best}[1]{\cellcolor{bestbg}\textcolor{bestfg}{\textbf{#1}}}
\newcommand{\second}[1]{\textcolor{secondfg}{\underline{#1}}}

\usepackage{multirow}

\usepackage{float}

\usepackage[colaction]{multicol}

\AtBeginEnvironment{equation}{\setlength{\abovedisplayskip}{3pt plus 1pt minus 1pt}\setlength{\belowdisplayskip}{3pt plus 1pt minus 1pt}\setlength{\abovedisplayshortskip}{3pt plus 1pt minus 1pt}\setlength{\belowdisplayshortskip}{3pt plus 1pt minus 1pt}}

\usepackage{placeins}
\definecolor{cvprblue}{rgb}{0.21,0.49,0.74}
\usepackage[breaklinks,colorlinks,allcolors=cvprblue]{hyperref}
\hypersetup{pdftitle={Geometry Between Frames: Arbitrary-Time 3D Geometry via Token-Space Interpolation},pdfauthor={Wenxuan Chen, Qiaowei Miao, Yawei Luo}}

\title{Geometry Between Frames:  Arbitrary-Time 3D Geometry via  Token-Space Interpolation}
\author{%
\href{https://openreview.net/profile?id=\string~Wenxuan_Chen4}{Wenxuan Chen}\thanks{Co-first authors.}\qquad
\href{https://openreview.net/profile?id=\string~Qiaowei_Miao1}{Qiaowei Miao}\textsuperscript{*}\qquad
\href{https://openreview.net/profile?id=\string~Yawei_Luo3}{Yawei Luo}\thanks{Corresponding author.}%
\\[4pt] Zhejiang University
\\[2pt] {\small\texttt{\href{mailto:cwx4802@zju.edu.cn}{cwx4802@zju.edu.cn}\quad\href{mailto:qiaoweimiao@zju.edu.cn}{qiaoweimiao@zju.edu.cn}\quad\href{mailto:yaweiluo@zju.edu.cn}{yaweiluo@zju.edu.cn}}}
}

\makeatletter
\IfFileExists{paper_teaser.pdf}{%
\g@addto@macro\@maketitle{%
  \begin{center}
    \includegraphics[width=\textwidth]{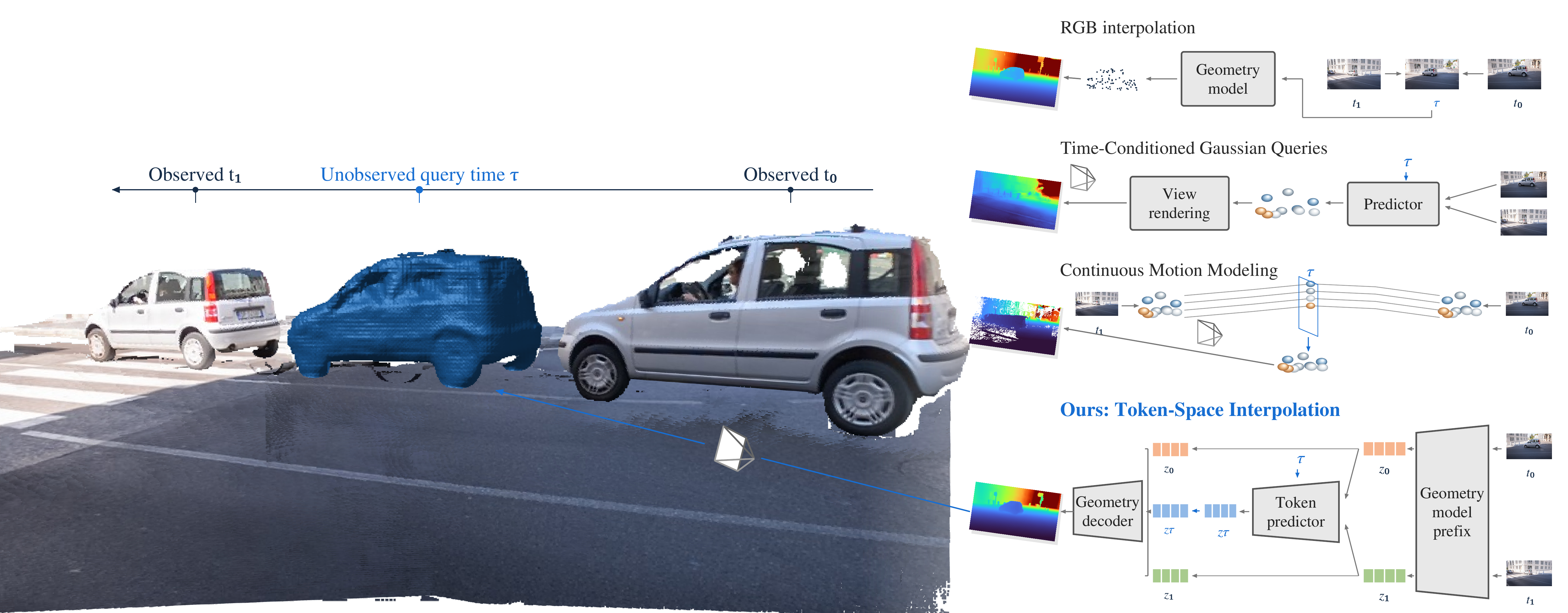}
    \captionsetup{hypcap=false}
\captionof{figure}{\textbf{Comparison of reconstruction paradigms.}  Geometry Between Frames (GBF) predicts geometry at unobserved frames. By modeling inter-frame relationships in geometric token space, GBF leverages the spatial geometric information already organized within these tokens to directly model 3D structure and produce dense geometric outputs.}
    \label{fig:overview}
  \end{center}
}
}{}
\makeatother

\begin{document}
\maketitle

\begin{abstract}
Frame-wise reconstruction recovers geometry at observed frames, but accurately estimating geometry at unobserved intermediate frames remains challenging. Some methods estimate unobserved intermediate states through image synthesis or Gaussian rendering, yet their appearance-oriented objectives do not guarantee accurate intermediate geometry. Others explicitly interpolate reconstructed geometry, but limited source coverage under viewpoint and visibility changes can leave holes in the intermediate geometry. We propose Geometry Between Frames (GBF), a framework for reconstructing the geometry of unobserved frames at arbitrary intermediate timestamps    by predicting the internal geometric tokens of feed-forward geometric models.Specifically, GBF uses geometry guidance to reorganize the geometric model's internal tokens extracted from the observed frames. Then a target-time-conditioned Transformer aggregates the reorganized tokens to model the relationship between neighboring frames' internal tokens and infer intermediate geometric tokens. These tokens are decoded into depth maps and 3D point clouds through the geometric model's original decoding pipeline, without requiring RGB observations at the target frames. Extensive experiments demonstrate that GBF can be applied to multiple feed-forward geometric models and achieves SOTA performance across multiple datasets.
\end{abstract}

\section{Introduction}
\label{sec:intro}

Feed-forward 3D reconstruction models have recently made substantial progress. Models such as VGGT predict point clouds, depth maps, and camera parameters from input images, with strong reconstruction accuracy and generalization~\cite{da3,vggt,pi3,vggtomega,fast3r,flare,mapanything}. However, these models typically reconstruct geometry only at observed frames. In real-world dynamic scenes, camera and object motion continuously alter the spatial layout, projective relationships, and visibility, so that intermediate states can differ substantially from those at observed timestamps. Reconstructing geometry only at these discrete observations therefore leaves the intervening scene evolution unaccounted for. To obtain a more complete scene representation from sparse observations, we study geometry reconstruction between frames, which aims to recover geometric states at arbitrary intermediate timestamps without target-time RGB images.

Existing approaches recover intermediate states using different representations, but the resulting geometry remains limited in accuracy and completeness. Video frame interpolation methods~\cite{ife,bimvfi,vtinker} synthesize intermediate RGB images that can be passed to a reconstruction model, while Gaussian-based reconstruction methods~\cite{c4g,tokengs} generate time-conditioned Gaussian representations. Both primarily optimize image synthesis and rendering, providing limited constraints on accurate 3D geometry~\cite{gs2d,vggtworld}. Other approaches predict continuous 3D motion for points or Gaussians~\cite{ufo,movies,traceanything}, or perform explicit geometric interpolation by reprojecting and fusing observed geometry using interpolated camera poses. Their reliance on source coverage and cross-view correspondences makes them susceptible to holes and structural misalignment under visibility changes as well as camera and object motion.

To address these limitations, we propose GBF, a framework for reconstructing geometry at unobserved intermediate frames. Geometric reconstruction models encode observed images into internal tokens and decode them into geometry. Motivated by studies of temporal consistency in token space~\cite{tokenflow} and token prediction in geometric models~\cite{z3d,vggtworld}, we posit that motion-induced changes between observations are reflected in changes in their corresponding internal tokens. To learn this relationship, we use a target-time-conditioned Transformer~\cite{attention} that aggregates internal tokens from observed frames to predict the complete internal tokens at the target timestamp. The predicted tokens are then passed through the original decoding pipeline to recover geometry.

This prediction approach directly exploits the 3D geometric information already organized within the geometric model's internal tokens, addressing the limited geometric constraints of appearance-oriented synthesis and rendering. Moreover, predicting complete target tokens enables the geometric decoder to recover dense depth maps, avoiding gaps in the output grid.However, recovering geometry for an unobserved target frame also requires estimating its camera state.Multiple plausible camera trajectories exist between sparse observations, so the observations and target timestamp alone do not uniquely determine the actual target camera. In addition, camera and object motion are coupled in the observed tokens, making target token prediction more difficult.We therefore introduce a geometry-guided token reorganization mechanism. First, we fit and interpolate the observed camera trajectory to obtain a camera prior at the target timestamp. Then we use the observed geometry to spatially reorganize the observed tokens according to the prior view. Organizing tokens in a common camera view decouples camera and object motion at the token level, allowing the predictor to focus on object motion. It also constrains the predicted tokens to follow the spatial layout of the prior view, providing a clear camera condition for target token prediction.We evaluate GBF on multiple datasets for depth estimation and point cloud reconstruction. Extensive experiments show that GBF recovers accurate, dense intermediate-state geometry from sparse observations and substantially outperforms alternative approaches.

Our main contributions are as follows:

\begin{itemize}
\item We propose GBF, a framework for inferring unobserved geometry via token-space interpolation. It recovers geometry by predicting the complete internal tokens at the target timestamp, without target RGB images.
\item We introduce a geometry-guided token reorganization mechanism that spatially reorganizes observed tokens to decouple camera and object motion and improve prediction accuracy.
\item We experimentally validate GBF's applicability to multiple feed-forward 3D and 4D geometric models and demonstrate its superior performance across multiple datasets through comprehensive comparisons.
\end{itemize}

\section{Related Work}
\label{sec:related_work}

\noindent\textbf{Feed-Forward Geometric Reconstruction.} Feed-forward reconstruction models have advanced 3D perception by directly predicting geometry from images. DUSt3R introduces pointmap regression for unposed image pairs~\cite{dust3r}. MASt3R combines geometric regression with image matching~\cite{mast3r}. Models such as VGGT extend feed-forward reconstruction to joint multi-view geometric estimation~\cite{da3,vggt,pi3,vggtomega,fast3r,flare,mapanything}, supporting frame-by-frame reconstruction in both static scenes and dynamic videos.To capture scene motion, feed-forward 4D models such as D4RT~\cite{d4rt}, 4RC~\cite{fourrc}, and Point4D~\cite{point4d} jointly model geometry and motion, supporting geometric reconstruction and cross-frame point tracking. However, their standard per-frame geometry recovery and motion queries are primarily frame-aligned with observed timestamps, limiting their ability to directly recover dense geometry at unobserved intermediate timestamps.

\noindent\textbf{Intermediate Scene Reconstruction.} Existing methods construct intermediate states through video frame interpolation, time-conditioned Gaussian querying, explicit 3D motion prediction, and explicit interpolation of reconstructed geometry. Table~\ref{tab:method_comparison} compares representative approaches for inter-frame geometry inference.



\begin{table}[t]
    \centering
    \caption{\textbf{Comparison of approaches to inter-frame geometry reconstruction.}}
    \label{tab:method_comparison}
    \small
    \setlength{\tabcolsep}{2pt}
    \renewcommand{\arraystretch}{1.1}
    \resizebox{\linewidth}{!}{%
    \begin{tabular}{@{}lccc@{}}
        \toprule
        \begin{tabular}[c]{@{}l@{}}Method Category\end{tabular}
        & \begin{tabular}[c]{@{}c@{}}3D\\Modeling\end{tabular}
        & \begin{tabular}[c]{@{}c@{}}Direct Geometry\\Prediction\end{tabular}
        & \begin{tabular}[c]{@{}c@{}}Geometric\\Output Density\end{tabular} \\
        \midrule
        Video Frame Interp. & $\times$ & $\times$ & $\checkmark$ \\
        Time-Cond. GS       & $\checkmark$ & $\times$ & $\checkmark$ \\
        Cont. Motion Modeling  & $\checkmark$ & $\checkmark$ & $\times$ \\
        Explicit Geo. Interp. & $\checkmark$ & $\checkmark$ & $\times$ \\
        \midrule
        \textbf{GBF (Ours)} & $\boldsymbol{\checkmark}$
                           & $\boldsymbol{\checkmark}$
                           & $\boldsymbol{\checkmark}$ \\
        \bottomrule
    \end{tabular}%
}
\end{table}

Video frame interpolation methods synthesize intermediate RGB images from observed frames. BiM-VFI and VTinker improve synthesis quality through motion estimation, image warping, and appearance fusion~\cite{bimvfi,vtinker}. Their synthesized frames can subsequently be passed to geometric models for reconstruction. However, these methods primarily optimize image appearance, and their motion modeling targets 2D pixel correspondences rather than directly constraining 3D structure and camera parameters. Their synthesized images can therefore lead to inaccurate geometric reconstruction.

Time-conditioned Gaussian querying methods, such as C4G and TokenGS, directly generate 3D Gaussian representations at intermediate target timestamps from observed images~\cite{c4g,tokengs}. However, Gaussian configurations learned for rendering do not necessarily align with scene surfaces. Their depth estimates blend contributions from multiple Gaussians, which can introduce depth ambiguity and blur geometric boundaries. Thus, sharp rendered images do not guarantee accurate geometry~\cite{gs2d}.

Continuous motion modeling recovers intermediate states through 3D motion prediction.Trace Anything predicts continuous point trajectories~\cite{traceanything}, while UFO, MoVieS, and DGGT model the motion of pixel-aligned Gaussians~\cite{ufo,movies,dggt}.
However, camera and object motion can expose target-view regions not covered by source observations. Propagating existing points or Gaussians alone struggles to fill these regions, leaving holes in the target geometry. Furthermore, errors in source geometry and motion prediction can introduce outliers and local deformations, limiting the accuracy of intermediate geometry.

Explicit geometric interpolation uses depth and camera parameters recovered from observed frames~\cite{da3,vggt,pi3} to reproject and fuse observed geometry in a target view obtained by camera trajectory fitting and interpolation. This process primarily handles viewpoint changes, so object motion requires additional estimation, for example using optical flow. Visibility changes and source geometry errors can also cause holes and cross-frame misalignment.

In contrast, we predict the complete internal tokens at the target timestamp and reuse the geometric model's decoding pipeline. This exploits the geometric information already organized within these tokens to improve reconstruction accuracy, while producing dense target geometry.

\noindent\textbf{Prediction in Geometric Token Spaces.} A closely related line of work predicts or aligns the internal tokens of geometric models and reuses their decoding pipelines to recover geometry. For example, VGGT-World predicts future tokens from observed tokens to forecast geometric states~\cite{vggtworld}. Z3D instead targets static scenes, generating tokens for novel viewpoints to recover geometry at unobserved views~\cite{z3d}. Recent work such as Latent Bridge also adopts this paradigm in different forms and for different purposes~\cite{latentbridge}. These studies demonstrate the feasibility and effectiveness of using the internal tokens of geometric models to infer information beyond direct observations. Inspired by these studies, we predict and decode internal tokens to reconstruct geometry at arbitrary intermediate timestamps between observed frames.

\raggedbottom
\section{Method}
\label{sec:method}
\begingroup
\setlength{\abovedisplayskip}{6pt plus 1pt minus 1pt}
\setlength{\belowdisplayskip}{6pt plus 1pt minus 1pt}
\setlength{\textfloatsep}{8pt plus 2pt minus 2pt}

We present GBF, a framework that reconstructs geometry at unobserved intermediate frames from a sparsely sampled monocular image sequence. We first introduce the task and token interface, followed by the target token predictor, geometry guidance, and training procedure. Fig.~\ref{fig:geoli_framework} shows the overall framework.

\begin{figure*}[t]
\centering
\includegraphics[width=\textwidth]{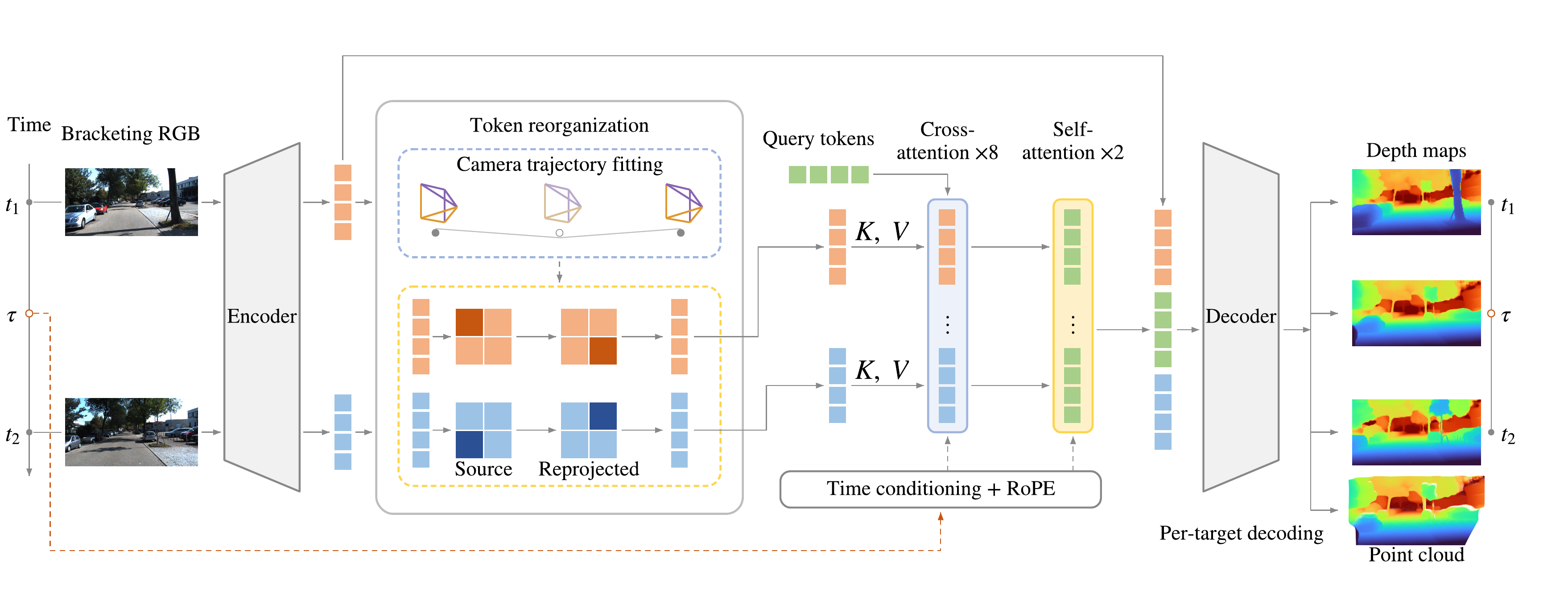}
\caption{\textbf{Overview of GBF.} GBF reorganizes observed tokens using geometry guidance, predicts target tokens with a target-time-conditioned Transformer, and decodes them into geometry through the backbone's decoding pipeline.}
\label{fig:geoli_framework}
\end{figure*}

\subsection{Problem Formulation and Token Interface}
\label{sec:geoli_task}

The inputs are $N$ monocular RGB frames ${\mathcal{I}}_{\mathrm{o}} = {( {I}_{i} )}_{i = 1}^{N}$ at timestamps ${\mathcal{T}}_{\mathrm{o}} = {( {t}_{i} )}_{i = 1}^{N}$, together with $M$ unobserved query timestamps ${\mathcal{T}}_{\mathrm{q}} = {( {\tau}_{j} )}_{j = 1}^{M}$ between observations. GBF builds on a geometric backbone $\Phi$ to recover geometry at these query timestamps without target RGB images.
\begin{equation}
{( {\hat{\mathcal{Y}}}_{{\tau}_{j}} )}_{j = 1}^{M} = {\mathrm{GBF}}_{\Phi} ( {\mathcal{I}}_{\mathrm{o}} , {\mathcal{T}}_{\mathrm{o}} , {\mathcal{T}}_{\mathrm{q}} )
\label{eq-1}
\end{equation}

To this end, GBF introduces target token prediction between token extraction and geometric readout in $\Phi$. The backbone processes ${\mathcal{I}}_{\mathrm{o}}$ to recover the observed geometry, while its prefix ${\mathcal{E}}_{\ell}$ provides the internal tokens at layer $\ell$.
\begin{equation}
{\mathbf{F}}_{\mathrm{o}} = {\mathcal{E}}_{\ell} ( {\mathcal{I}}_{\mathrm{o}} ) \in {\mathbb{R}}^{N \times ( P + {N}_{\mathrm{s}} ) \times d}
\label{eq-2}
\end{equation}

Each frame's tokens ${\mathbf{F}}_{i} \in {\mathbb{R}}^{( P + {N}_{\mathrm{s}} ) \times d}$ retain the backbone's native structure, with $P = {H}_{\mathrm{p}} {W}_{\mathrm{p}}$ spatial patch tokens on an ${H}_{\mathrm{p}} \times {W}_{\mathrm{p}}$ grid and ${N}_{\mathrm{s}}$ special tokens, all of dimension $d$. These tokens are first reorganized by the geometry-guided mechanism. A target-time-conditioned predictor ${f}_{\theta}$ then reads the reorganized tokens and predicts the complete internal tokens ${\hat{\mathbf{F}}}_{{\tau}_{j}}$ at each query timestamp.

Predicted tokens for each target frame are stacked with the original observed tokens ${\mathbf{F}}_{\mathrm{o}}$ along the frame dimension and passed through the decoding pipeline ${\mathcal{D}}_{\ell}$ after layer $\ell$ to recover the target geometry
\begin{equation}
{\hat{\mathcal{Y}}}_{{\tau}_{j}} = {[ {\mathcal{D}}_{\ell} ( [ {\mathbf{F}}_{1} , \ldots , {\mathbf{F}}_{N} , {\hat{\mathbf{F}}}_{{\tau}_{j}} ] ) ]}_{\mathrm{target}}
\label{eq-3}
\end{equation}

GBF can be instantiated on multiple feed-forward 3D and 4D geometric backbones, such as VGGT, Pi3X, and 4RC. The token extraction layer $\ell$ is selected according to the backbone. The target geometry ${\hat{\mathcal{Y}}}_{{\tau}_{j}}$ follows the backbone's native output format.

\subsection{Target-Time-Conditioned Token Prediction}
\label{sec:geoli_prediction}

We implement the predictor ${f}_{\theta}$ as a Transformer whose backbone consists of an eight-block observation-reading module ${\mathcal{R}}_{\theta}$ followed by a two-block joint target-refinement module ${\mathcal{J}}_{\theta}$, as shown in Fig.~\ref{fig:geoli_framework}. For target timestamp ${\tau}_{j}$, geometry guidance reorganizes the observed tokens according to their spatial layout in the prior view, yielding ${\mathbf{F}}_{j}^{\mathrm{cond}} \in {\mathbb{R}}^{N ( P + {N}_{\mathrm{s}} ) \times d}$. We detail this reorganization in Sec.~\ref{sec:geoli_guidance} and describe the predictor's computation below.

\begin{figure}[!t]
\centering
\includegraphics[width=\columnwidth]{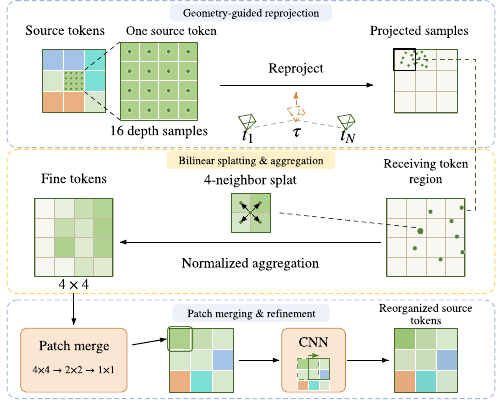}
\caption{\textbf{Geometry-guided token reorganization.} Observed tokens are spatially reorganized according to the camera prior using observed geometry.}
\label{fig:geoli_guidance}
\end{figure}

First, each target is initialized with learnable vectors as ${\mathbf{Z}}_{j}^{( 0 )} \in {\mathbb{R}}^{( P + {N}_{\mathrm{s}} ) \times d}$, comprising a complete spatial patch grid and the special tokens required by the backbone. The target tokens then pass through eight observation-reading blocks and cross-attend to ${\mathbf{F}}_{j}^{\mathrm{cond}}$. Target tokens provide the queries $Q$, while observation and target tokens jointly provide the keys and values $K , V$, producing updated target tokens ${\mathbf{Z}}_{j}^{\mathrm{r}}$.
\begin{equation}
{\mathbf{Z}}_{j}^{\mathrm{r}} = {\mathcal{R}}_{\theta} ( {\mathbf{Z}}_{j}^{( 0 )} , {\mathbf{F}}_{j}^{\mathrm{cond}} ; {\mathcal{T}}_{\mathrm{o}} , {\tau}_{j} )
\label{eq-4}
\end{equation}

Here, window-normalized timestamps are combined with 2D grid positions and encoded into the attention queries and keys through spatiotemporal RoPE~\cite{roformer}, allowing target tokens to perceive spatiotemporal relationships when reading observed tokens. In addition, temporal conditioning also modulates token updates in each Transformer block through AdaLN~\cite{dit}.

After observation reading, tokens from all targets are concatenated into ${\mathbf{Z}}^{\mathrm{r}} = [ {\mathbf{Z}}_{1}^{\mathrm{r}} ; \ldots ; {\mathbf{Z}}_{M}^{\mathrm{r}} ] \in {\mathbb{R}}^{M ( P + {N}_{\mathrm{s}} ) \times d}$ and passed through ${\mathcal{J}}_{\theta}$. Full self-attention over the concatenated target tokens aggregates information across target timestamps and spatial positions, and the output mapping ${\mathcal{P}}_{\theta}$ produces the complete internal tokens for all targets.
\begin{equation}
[ {\hat{\mathbf{F}}}_{{\tau}_{1}} ; \ldots ; {\hat{\mathbf{F}}}_{{\tau}_{M}} ] = {\mathcal{P}}_{\theta} ( {\mathcal{J}}_{\theta} ( {\mathbf{Z}}^{\mathrm{r}} ; {\mathcal{T}}_{\mathrm{o}} , {\mathcal{T}}_{\mathrm{q}} ) )
\label{eq-5}
\end{equation}

Each target token tensor ${\hat{\mathbf{F}}}_{{\tau}_{j}} \in {\mathbb{R}}^{( P + {N}_{\mathrm{s}} ) \times d}$ retains the backbone's native token layout and is decoded into geometry through the decoding pipeline in Eq.~\eqref{eq-3}.

\subsection{Geometry-Guided Token Reorganization}
\label{sec:geoli_guidance}

In practice, we observe two challenges in target token prediction. First, multiple plausible camera trajectories exist between sparse observations, so the observations and a query timestamp do not uniquely determine the target camera state. Second, changes between observations combine camera and object motion, whose coupling makes token prediction more difficult.

We therefore introduce geometry-guided token reorganization. First, the geometric backbone recovers depth ${D}_{i}$ and camera parameters ${C}_{i}$ from the observations. Then we fit and interpolate the recovered camera trajectory to obtain a camera prior ${\bar{C}}_{j}$ for target timestamp ${\tau}_{j}$. Using the observed depth and this prior, we reorganize the internal tokens of each observed frame according to their spatial layout in the prior view, as illustrated in Fig.~\ref{fig:geoli_guidance}.

The reorganization operator $\mathcal{W}$ first samples 16 points on a $4 \times 4$ grid within the image region of each patch and reads their corresponding depths. Each sample carries the feature vector of its source token and is reprojected using its depth onto a fine grid of resolution $4 {H}_{\mathrm{p}} \times 4 {W}_{\mathrm{p}}$ in the prior view.

The feature carried by each projected point is distributed to four neighboring grid locations using bilinear weights. Features accumulated at the same grid location are then aggregated using weights based on confidence and projected depth. Two patch-merging stages then reduce each $4 \times 4$ group of fine-grid features to one observation token, followed by a depth-gated CNN for local refinement.

This reorganization is performed independently for each observed frame. The reorganized patch tokens retain their source timestamps and are concatenated with the source-frame special tokens to form the complete observation tokens ${\mathbf{F}}_{i \to {\tau}_{j}} \in {\mathbb{R}}^{( P + {N}_{\mathrm{s}} ) \times d}$. Tokens from all observed frames are then concatenated along the token dimension to form the predictor's conditioning tokens.
\begin{equation}
\begin{aligned}
{\mathbf{F}}_{i \to {\tau}_{j}} &= \mathcal{W} ( {\mathbf{F}}_{i} , {D}_{i} , {C}_{i} , {\bar{C}}_{j} ) \\
{\mathbf{F}}_{j}^{\mathrm{cond}} &= {\mathrm{Concat}}_{i = 1}^{N} {\mathbf{F}}_{i \to {\tau}_{j}}
\end{aligned}
\label{eq-6}
\end{equation}

Organizing tokens in a common view decouples camera and object motion at the token level, allowing the predictor to focus on object motion. The camera prior also guides the predictor to generate target tokens consistent with the prior view, thereby resolving viewpoint ambiguity in intermediate prediction.

\subsection{Training}
\label{sec:geoli_training}

\noindent\textbf{Training data.} We train GBF on A2D~\cite{geoli_a2d}, Cityscapes~\cite{geoli_cityscapes}, Dynamic Replica~\cite{geoli_dynamic_replica}, JHMDB~\cite{geoli_jhmdb}, KITTI~\cite{geoli_kitti}, and TartanAir~\cite{geoli_tartanair}. We train a separate token predictor for each geometric backbone using the same training data and sampling settings.

We construct training samples by selecting sparse observed frames from each training video and using frames between the observations as prediction targets. Observed images provide conditioning tokens, and target images provide ground-truth target tokens ${\mathbf{F}}_{{\tau}_{j}}^{\star} \in {\mathbb{R}}^{(P+N_{\mathrm{s}})\times d}$ for supervision and are not fed to the predictor.
\begin{equation}
{\mathbf{F}}_{{\tau}_{j}}^{\star} = {[ {\mathcal{E}}_{\ell} ( [ {I}_{1} , \ldots , {I}_{N} , {I}_{{\tau}_{j}} ] ) ]}_{\mathrm{target}}
\label{eq-7}
\end{equation}

\noindent\textbf{Training losses.} We train the predictor using a feature reconstruction loss and an attention consistency loss. The feature reconstruction loss measures the mean squared error between predicted and ground-truth target tokens, averaged over targets, tokens, and channels.
\begin{equation}
{\mathcal{L}}_{\mathrm{feat}} = \frac{1}{M ( P + {N}_{\mathrm{s}} ) d} {\sum}_{j = 1}^{M} {\Vert {\hat{\mathbf{F}}}_{{\tau}_{j}} - {\mathbf{F}}_{{\tau}_{j}}^{\star} \Vert}_{F}^{2}
\label{eq-8}
\end{equation}

The attention consistency loss $\mathcal{L}_{\mathrm{attn}}$ is computed from the global attention in backbone layer $\ell+1$. It uses KL divergence to match the attention distributions of predicted and ground-truth target tokens over the same observed patch tokens. The overall objective is
\begin{equation}
\mathcal{L} = {\mathcal{L}}_{\mathrm{feat}} + \lambda {\mathcal{L}}_{\mathrm{attn}}
\label{eq-9}
\end{equation}

During training, the geometric backbone remains frozen, and only the token predictor and learnable components of geometry guidance are updated. For geometry guidance during training, we use the camera estimated by the backbone from the target image as the training prior so that the conditioning view matches the corresponding ground-truth target tokens. This consistent pairing teaches the predictor to produce tokens consistent with the camera prior. At inference, the unavailable target camera is estimated by fitting and interpolating the observed trajectory. Implementation, data splits, and sampling details are provided in Appendices~\ref{app:sec:impl} and~\ref{app:sec:eval}.
\par\endgroup

\flushbottom
\setlength{\textfloatsep}{10pt}
\section{Experiments}
\label{sec:experiments}

\setcounter{dbltopnumber}{1}
\begingroup
\definecolor{rgbRows}{HTML}{FEEBD2}
\definecolor{gaussianRows}{HTML}{DBEBFC}
\definecolor{motionRows}{HTML}{DEF2DF}
\definecolor{geoliRows}{HTML}{EEE6F8}
\definecolor{explicitRows}{HTML}{EDEDED}
\renewcommand{\best}[1]{\textbf{#1}}
\renewcommand{\second}[1]{\underline{#1}}
\begin{table*}[t]
\caption{\textbf{Depth estimation on eight datasets.} We compare four baseline families with GBF on five backbones. Bold and underline indicate the best and second-best available results in each column. $\delta_{1.25}$ is reported in percent.}\label{tab:depth}
\centering
\begingroup
\fontsize{6.5}{7.5}\selectfont
\setlength{\tabcolsep}{0pt}
\renewcommand{\arraystretch}{1.4}
\begin{tabular}{@{}p{81pt}*{16}{>{\centering\arraybackslash}p{\dimexpr(\textwidth-81pt)/16\relax}}@{}}
\toprule
 & \multicolumn{6}{c}{\textbf{Static scenes}} & \multicolumn{10}{c}{\textbf{Dynamic scenes}} \\
\cmidrule(lr){2-7}\cmidrule(lr){8-17}
Method & \multicolumn{2}{c}{\textbf{ETH3D}} & \multicolumn{2}{c}{\textbf{NRGBD}} & \multicolumn{2}{c}{\textbf{ScanNet++}} & \multicolumn{2}{c}{\textbf{BONN-D}} & \multicolumn{2}{c}{\textbf{TUM-D}} & \multicolumn{2}{c}{\textbf{Sintel}} & \multicolumn{2}{c}{\textbf{StaDy4D-D}} & \multicolumn{2}{c}{\textbf{DyCheck}} \\
\cmidrule(lr){2-3} \cmidrule(lr){4-5} \cmidrule(lr){6-7} \cmidrule(lr){8-9} \cmidrule(lr){10-11} \cmidrule(lr){12-13} \cmidrule(lr){14-15} \cmidrule(lr){16-17}
 & AbsRel$\downarrow$ & $\delta_{1.25}\uparrow$ & AbsRel$\downarrow$ & $\delta_{1.25}\uparrow$ & AbsRel$\downarrow$ & $\delta_{1.25}\uparrow$ & AbsRel$\downarrow$ & $\delta_{1.25}\uparrow$ & AbsRel$\downarrow$ & $\delta_{1.25}\uparrow$ & AbsRel$\downarrow$ & $\delta_{1.25}\uparrow$ & AbsRel$\downarrow$ & $\delta_{1.25}\uparrow$ & AbsRel$\downarrow$ & $\delta_{1.25}\uparrow$ \\ \midrule
\rowcolor{rgbRows}BiM  & 0.119 & 90.4 & 0.045 & 95.6 & 0.131 & 84.3 & 0.084 & 92.3 & 0.155 & 84.7 & 0.866 & 67.4 & 0.154 & 87.3 & 0.131 & 86.8 \\
\rowcolor{rgbRows}IFE  & 0.110 & 91.0 & 0.041 & 95.8 & 0.158 & 79.6 & 0.094 & 91.2 & \second{0.136} & 85.4 & 0.858 & 67.7 & 0.158 & 86.9 & \second{0.127} & 86.1 \\
\rowcolor{rgbRows}VTinker  & 0.136 & 88.3 & 0.087 & 91.4 & 0.161 & 78.7 & 0.105 & 90.0 & 0.138 & 84.8 & 0.855 & 65.8 & 0.164 & 84.9 & 0.138 & 85.1 \\
\midrule
\rowcolor{gaussianRows}C4G  & 0.211 & 78.2 & 0.097 & 90.4 & 0.254 & 67.3 & 0.157 & 84.3 & 0.210 & 74.2 & 0.854 & 39.9 & 0.572 & 50.8 & 0.204 & 76.9 \\
\rowcolor{gaussianRows}TokenGS  & 0.103 & 92.3 & 0.032 & 96.8 & 0.128 & 85.1 & 0.096 & 91.2 & 0.168 & 83.8 & 1.180 & 63.0 & 0.250 & 85.9 & 0.131 & 86.2 \\
\midrule
\rowcolor{motionRows}UFO  & 0.134 & 87.7 & 0.053 & 95.6 & 0.142 & 83.2 & 0.096 & 90.5 & 0.178 & 79.2 & 0.428 & 49.4 & 0.241 & 67.7 & 0.173 & 82.2 \\
\rowcolor{motionRows}DGGT  & 0.119 & 85.5 & 0.050 & 93.4 & 0.123 & 82.2 & 0.150 & 81.9 & 0.208 & 77.9 & \second{0.353} & 68.0 & 0.239 & 75.3 & 0.152 & 82.2 \\
\rowcolor{motionRows}MoVieS  & 0.112 & 89.7 & 0.038 & 97.2 & 0.133 & 83.9 & 0.108 & 90.5 & 0.209 & 80.8 & 0.364 & 61.2 & 0.234 & 72.9 & 0.153 & 84.1 \\
\rowcolor{motionRows}Trace Anything & 0.157 & 59.2 & 0.110 & 77.7 & 0.220 & 51.7 & 0.149 & 75.1 & 0.229 & 64.2 & 0.520 & 38.6 & 0.359 & 46.3 & 0.211 & 58.0 \\
\midrule
\rowcolor{explicitRows}Pi3X + Flow  & 0.095 & 87.9 & \best{0.026} & 93.3 & \best{0.109} & 79.9 & 0.108 & 88.2 & 0.155 & 82.2 & 1.141 & 60.6 & 0.149 & 78.0 & 0.130 & 82.7 \\
\rowcolor{explicitRows}VGGT-$\Omega$ + Flow  & 0.098 & 87.5 & \second{0.027} & 93.9 & 0.123 & 78.9 & 0.102 & 88.4 & 0.138 & 85.3 & 0.488 & \second{71.7} & 0.164 & 78.9 & 0.138 & 84.5 \\
\rowcolor{explicitRows}DA3 + Flow  & 0.103 & 86.7 & \best{0.026} & 93.5 & 0.124 & 78.0 & 0.104 & 87.8 & 0.205 & 81.1 & 0.706 & 58.0 & 0.160 & 75.8 & 0.135 & 82.4 \\
\rowcolor{explicitRows}4RC + Trajectory  & 0.103 & 87.0 & 0.028 & 91.0 & 0.115 & 79.7 & 0.081 & 90.2 & 0.170 & 80.7 & 0.528 & 57.2 & 0.191 & 68.7 & 0.134 & 81.1 \\
\rowcolor{explicitRows}Point4D + Trajectory  & 0.121 & 78.9 & 0.050 & 87.4 & 0.127 & 72.1 & 0.082 & 86.4 & 0.203 & 76.3 & 0.558 & 55.3 & 0.281 & 56.6 & 0.142 & 78.1 \\
\midrule
\rowcolor{geoliRows}GBF (Pi3X)  & \best{0.091} & \best{93.7} & \best{0.026} & \second{97.6} & \best{0.109} & \best{87.1} & \best{0.067} & \best{94.3} & 0.148 & \second{86.5} & 0.813 & 69.6 & \best{0.128} & \second{89.7} & \best{0.125} & \second{87.6} \\
\rowcolor{geoliRows}GBF (VGGT-$\Omega$)  & \second{0.093} & \second{92.9} & \second{0.027} & \best{97.7} & 0.126 & 85.5 & \second{0.075} & 93.3 & \best{0.129} & \best{89.2} & \best{0.344} & \best{82.5} & \second{0.143} & \best{90.1} & 0.136 & \best{88.5} \\
\rowcolor{geoliRows}GBF (DA3)  & 0.107 & 91.4 & \second{0.027} & 97.5 & 0.114 & 86.5 & 0.083 & 92.3 & 0.194 & 83.6 & 0.458 & 66.8 & 0.147 & 86.8 & 0.141 & 85.7 \\
\rowcolor{geoliRows}GBF (4RC)  & 0.106 & 92.0 & \second{0.027} & 97.5 & \second{0.111} & 86.8 & 0.078 & \second{93.5} & 0.175 & 83.2 & 0.501 & 62.7 & 0.167 & 82.2 & 0.139 & 85.9 \\
\rowcolor{geoliRows}GBF (Point4D)  & 0.113 & 92.7 & 0.041 & 96.4 & \second{0.111} & \second{87.0} & 0.077 & 93.3 & 0.226 & 83.4 & 0.606 & 66.1 & 0.253 & 81.1 & 0.148 & 86.1 \\
\bottomrule
\end{tabular}
\par\endgroup
\end{table*}

\begin{table*}[t]
\caption{\textbf{Point-cloud reconstruction on eight datasets.} We compare four baseline families with GBF on five backbones. Lower is better for both CD and PE. Bold and underline indicate the best and second-best available results in each column.}\label{tab:cloud}
\centering
\begingroup
\fontsize{6.5}{7.5}\selectfont
\setlength{\tabcolsep}{0pt}
\renewcommand{\arraystretch}{1.4}
\begin{tabular}{@{}p{81pt}*{16}{>{\centering\arraybackslash}p{\dimexpr(\textwidth-81pt)/16\relax}}@{}}
\toprule
 & \multicolumn{6}{c}{\textbf{Static scenes}} & \multicolumn{10}{c}{\textbf{Dynamic scenes}} \\
\cmidrule(lr){2-7}\cmidrule(lr){8-17}
Method & \multicolumn{2}{c}{\textbf{ETH3D}} & \multicolumn{2}{c}{\textbf{NRGBD}} & \multicolumn{2}{c}{\textbf{ScanNet++}} & \multicolumn{2}{c}{\textbf{BONN-D}} & \multicolumn{2}{c}{\textbf{TUM-D}} & \multicolumn{2}{c}{\textbf{Sintel}} & \multicolumn{2}{c}{\textbf{StaDy4D-D}} & \multicolumn{2}{c}{\textbf{DyCheck}} \\
\cmidrule(lr){2-3} \cmidrule(lr){4-5} \cmidrule(lr){6-7} \cmidrule(lr){8-9} \cmidrule(lr){10-11} \cmidrule(lr){12-13} \cmidrule(lr){14-15} \cmidrule(lr){16-17}
 & CD$\downarrow$ & PE$\downarrow$ & CD$\downarrow$ & PE$\downarrow$ & CD$\downarrow$ & PE$\downarrow$ & CD$\downarrow$ & PE$\downarrow$ & CD$\downarrow$ & PE$\downarrow$ & CD$\downarrow$ & PE$\downarrow$ & CD$\downarrow$ & PE$\downarrow$ & CD$\downarrow$ & PE$\downarrow$ \\ \midrule
\rowcolor{rgbRows}BiM  & 0.078 & 0.390 & 0.039 & 0.145 & 0.086 & 0.452 & 0.055 & 0.257 & 0.192 & 0.534 & 0.889 & 6.950 & 2.070 & 7.863 & 0.035 & 0.142 \\
\rowcolor{rgbRows}IFE  & 0.075 & 0.472 & 0.034 & 0.153 & 0.118 & 0.844 & 0.063 & 0.294 & 0.189 & 0.539 & 0.900 & 4.335 & 2.293 & 7.914 & 0.035 & 0.142 \\
\rowcolor{rgbRows}VTinker  & 0.085 & 0.467 & 0.062 & 0.278 & 0.119 & 0.636 & 0.067 & 0.355 & 0.189 & 0.526 & 1.019 & 5.369 & 2.681 & 8.436 & 0.035 & 0.151 \\
\midrule
\rowcolor{gaussianRows}C4G  & 0.127 & 0.763 & 0.070 & 0.356 & 0.195 & 0.796 & 0.088 & 0.483 & 0.266 & 0.850 & 1.508 & 12.250 & 5.661 & 17.476 & 0.057 & 0.229 \\
\rowcolor{gaussianRows}TokenGS  & \second{0.060} & 0.341 & 0.028 & 0.116 & 0.086 & 0.426 & 0.060 & 0.254 & 0.204 & 0.543 & 1.056 & 5.736 & 2.333 & 8.045 & 0.035 & 0.143 \\
\midrule
\rowcolor{motionRows}UFO  & 0.087 & 0.421 & 0.043 & 0.185 & 0.098 & 0.472 & 0.055 & 0.277 & 0.266 & 0.654 & 1.233 & 5.142 & 7.051 & 16.525 & 0.046 & 0.177 \\
\rowcolor{motionRows}DGGT  & 0.079 & 0.374 & 0.040 & 0.142 & 0.076 & 0.415 & 0.089 & 0.351 & 0.224 & 0.626 & 0.758 & 4.021 & 3.401 & 12.662 & 0.042 & 0.175 \\
\rowcolor{motionRows}MoVieS  & 0.075 & 0.365 & 0.036 & 0.125 & 0.099 & 0.442 & 0.071 & 0.275 & 0.250 & 0.659 & 0.821 & 4.782 & 5.026 & 13.670 & 0.042 & 0.152 \\
\rowcolor{motionRows}Trace Anything & 0.156 & 0.506 & 0.105 & 0.317 & 0.193 & 0.633 & 0.117 & 0.378 & 0.289 & 0.796 & 1.634 & 7.254 & 7.146 & 19.895 & 0.077 & 0.229 \\
\midrule
\rowcolor{explicitRows}Pi3X + Flow  & 0.062 & 0.325 & 0.022 & 0.094 & \second{0.067} & 0.393 & 0.059 & 0.255 & 0.178 & 0.506 & 0.960 & 9.388 & \second{2.030} & \second{7.417} & \best{0.033} & 0.140 \\
\rowcolor{explicitRows}VGGT-$\Omega$ + Flow  & 0.070 & \second{0.316} & \best{0.016} & \second{0.084} & 0.085 & 0.428 & 0.064 & 0.265 & \best{0.122} & \second{0.389} & 0.763 & 9.480 & 2.383 & 8.163 & \second{0.034} & \second{0.135} \\
\rowcolor{explicitRows}DA3 + Flow  & 0.072 & 0.344 & 0.024 & 0.091 & 0.081 & 0.425 & 0.062 & 0.283 & 0.240 & 0.609 & 1.004 & 14.996 & 4.292 & 12.113 & 0.038 & 0.144 \\
\rowcolor{explicitRows}4RC + Trajectory  & 0.068 & 0.360 & 0.026 & 0.097 & 0.070 & 0.399 & 0.050 & 0.236 & 0.228 & 0.623 & 1.211 & 10.883 & 5.914 & 16.171 & 0.039 & 0.160 \\
\rowcolor{explicitRows}Point4D + Trajectory  & 0.081 & 0.368 & 0.049 & 0.161 & 0.077 & 0.432 & 0.048 & 0.233 & 0.258 & 0.622 & 0.851 & 9.590 & 4.432 & 12.766 & 0.036 & 0.138 \\
\midrule
\rowcolor{geoliRows}GBF (Pi3X)  & \best{0.057} & 0.323 & 0.022 & 0.095 & \best{0.066} & 0.393 & \best{0.042} & \best{0.208} & 0.182 & 0.508 & 0.828 & \best{3.590} & \best{2.000} & \best{6.866} & \best{0.033} & 0.136 \\
\rowcolor{geoliRows}GBF (VGGT-$\Omega$)  & 0.065 & \best{0.307} & \second{0.017} & \best{0.083} & 0.085 & 0.426 & 0.047 & 0.224 & \second{0.124} & \best{0.376} & \best{0.621} & \second{3.869} & 2.254 & 7.477 & \best{0.033} & \best{0.131} \\
\rowcolor{geoliRows}GBF (DA3)  & 0.072 & 0.341 & 0.025 & 0.097 & 0.071 & 0.397 & 0.049 & 0.249 & 0.253 & 0.643 & 0.908 & 14.986 & 4.170 & 10.957 & 0.039 & 0.144 \\
\rowcolor{geoliRows}GBF (4RC)  & 0.068 & 0.367 & 0.025 & 0.096 & \second{0.067} & \best{0.386} & \second{0.046} & 0.223 & 0.240 & 0.614 & 1.168 & 14.070 & 5.721 & 13.908 & 0.041 & 0.161 \\
\rowcolor{geoliRows}GBF (Point4D)  & 0.075 & 0.345 & 0.046 & 0.146 & \best{0.066} & \second{0.390} & \second{0.046} & \second{0.215} & 0.316 & 0.728 & \second{0.716} & 10.188 & 4.155 & 12.340 & 0.039 & 0.145 \\
\bottomrule
\end{tabular}
\par\endgroup
\end{table*}
\par\endgroup

We evaluate GBF on depth estimation and point cloud reconstruction at intermediate timestamps in dynamic and static scenes.

\subsection{Experimental Setup}
\label{sec:geoli_exp-1}

\noindent\textbf{Datasets and protocol.} We evaluate static scenes from ETH3D~\cite{eth3d}, NRGBD~\cite{nrgbd}, and ScanNet++~\cite{scannetpp}, and dynamic scenes from Bonn~\cite{bonn_refusion}, TUM~\cite{tum_rgbd}, Sintel~\cite{sintel}, StaDy4D~\cite{stady4d}, and DyCheck~\cite{dycheck}. We apply a consistent set of sample selection rules based on temporal intervals, the numbers of observed and target frames, and camera-motion distributions to construct a representative and balanced evaluation set for reliable performance assessment.

\noindent\textbf{Evaluated methods.} To assess GBF's applicability across geometric backbones, we instantiate it on 3D backbones such as Pi3X~\cite{pi3}, VGGT-$\Omega$~\cite{vggtomega}, and DA3~\cite{da3}, as well as 4D backbones such as 4RC~\cite{fourrc} and Point4D~\cite{point4d}. We compare GBF with nine existing methods covering frame interpolation, time-conditioned Gaussian reconstruction, and continuous motion modeling.To assess the gains provided by our framework beyond the backbones' existing geometric reconstruction capabilities, we also compare GBF with explicit geometric interpolation baselines on each of the five backbones.

Our task is to recover the geometry of actual unobserved frames at the queried target timestamps, including changes induced by both camera and object motion. The target camera state must therefore also be estimated from the observations, rather than provided as a known input. For frame interpolation followed by reconstruction and for GBF, camera estimation is part of their reconstruction pipelines. For Gaussian-based methods that require a target camera for rendering, we estimate this camera by fitting and interpolating the observed camera trajectory. Predictions from all methods are then evaluated against the ground-truth geometry of the actual target frames to assess their ability to reconstruct real unobserved frames.
We describe below how we obtain the target depth and point clouds from their outputs.

For BiM-VFI~\cite{bimvfi}, IFE~\cite{ife}, and VTinker~\cite{vtinker}, Pi3X jointly processes synthesized target images and observed frames to recover depth and point clouds. For Gaussian-based methods, we fit and interpolate the observed camera trajectory estimated by Pi3X to obtain the target camera. From this viewpoint, C4G~\cite{c4g} and TokenGS~\cite{tokengs} render RGB images, which are then fed into Pi3X to reconstruct depth and point clouds, whereas DGGT~\cite{dggt}, MoVieS~\cite{movies}, and UFO~\cite{ufo} directly render depth and back-project it into point clouds using the same camera. Trace Anything~\cite{traceanything} also uses this fitted camera to project the point cloud obtained from target-time trajectory queries into the target view to obtain depth.

For Pi3X, VGGT-$\Omega$, and DA3, we additionally use optical flow estimated by RAFT~\cite{raft} to assist motion estimation and strengthen the explicit geometric interpolation baseline. The baseline uses optical flow to establish pixel correspondences between observed frames, combines them with depth to estimate 3D motion, and interpolates the resulting 3D points to the target timestamp. For 4RC and Point4D, the baseline directly interpolates the output 3D point trajectories to obtain target-time positions. For both baseline types, the resulting intermediate point clouds are projected into the view of the fitted and interpolated camera and fused to obtain target depth. Detailed computational procedures for all evaluated methods are provided in Appendix~\ref{app:sec:output-recipes}.

\noindent\textbf{Evaluation metrics.} We evaluate depth reconstruction using AbsRel and \(\delta_{1.25}\), and point cloud reconstruction using Chamfer distance (CD) and point error (PE). CD averages the accuracy and completion errors used in $\pi^3$~\cite{pi3}, while PE is based on the metric reported in VGGT-$\Omega$~\cite{vggtomega}. Each metric is evaluated on common targets and averaged equally across windows. The detailed evaluation protocol is provided in Appendix~\ref{app:sec:eval}.

\subsection{Intermediate-State Reconstruction Results}
\label{sec:geoli_exp-2}

Tables~\ref{tab:depth} and~\ref{tab:cloud} report comparisons of depth and point cloud metrics across multiple test datasets for existing methods, GBF instantiated on five backbones, and explicit interpolation methods. We first examine GBF with Pi3X and VGGT-$\Omega$, two strong geometric backbones, and assess its applicability across all five backbones in Sec.~\ref{sec:gbf_backbone_applicability}.

\begin{figure*}[!t]
\centering
\includegraphics[width=\textwidth]{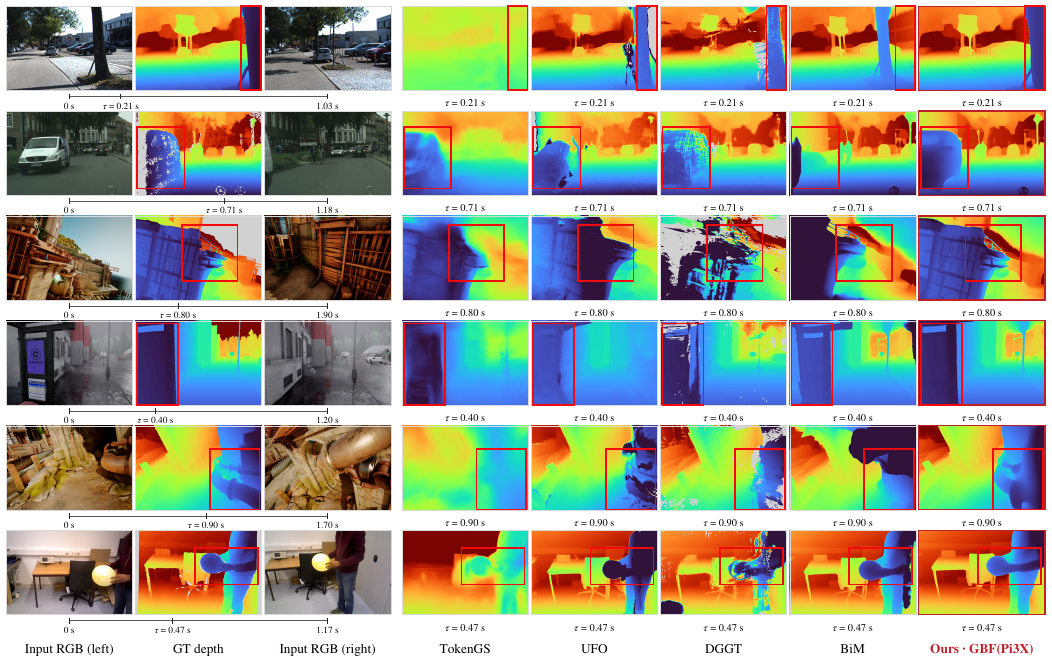}
\caption{\textbf{Qualitative comparison of intermediate-time depth.} Each row shows two observed RGB frames, reference depth at $\tau$, and the predictions of TokenGS, UFO, DGGT, BiM-VFI, and GBF.}
\label{fig:depth_scene_rows}
\end{figure*}

On dynamic Bonn scenes, GBF with Pi3X reduces AbsRel from 0.081 to 0.067 and CD from 0.048 to 0.042, corresponding to reductions of 17.3\% and 12.5\% relative to the best result among all comparison baselines for each metric. Overall, Tables~\ref{tab:depth} and~\ref{tab:cloud} show that GBF with Pi3X and VGGT-$\Omega$ achieves a comprehensive advantage in depth estimation and point cloud reconstruction across static and dynamic scenes.

In addition, we present qualitative comparisons of intermediate-time depth reconstruction in Fig.~\ref{fig:depth_scene_rows}. These examples show that GBF recovers the positions and contours of moving objects more accurately, demonstrating its strong ability to model observation changes jointly induced by camera and object motion.

\subsection{Applicability Across Geometric Backbones}
\label{sec:gbf_backbone_applicability}

To evaluate the generality and effectiveness of the framework, we compare GBF on each of the five backbones with its corresponding optical-flow-assisted geometric interpolation or trajectory interpolation baseline. As shown in Tables~\ref{tab:depth} and~\ref{tab:cloud}, GBF yields substantial improvements on both 3D and 4D backbones.

For example, on Sintel, GBF reduces DA3's AbsRel from 0.706 to 0.458, a reduction of 35.1\%. On StaDy4D, GBF reduces 4RC's PE from 16.171 to 13.908, a reduction of 14.0\%.Overall, GBF outperforms the corresponding same-backbone interpolation baselines on most comparable dataset--metric combinations, demonstrating the effectiveness of token-space
Interpolation in extending intermediate-state reconstruction capabilities and the generality of the framework across feed-forward geometric models.

\noindent\textbf{Viewpoint control.} The main evaluation uses fitted camera priors to estimate the actual target cameras and assesses geometry reconstruction at the target timestamps without target RGB inputs. Beyond this setting, our geometry-guided token reorganization also accepts other target camera priors to predict geometry from specified viewpoints. We evaluate this capability across five geometric backbones in Appendix~\ref{app:sec:novel-view}.

\subsection{Ablation Study}
\label{sec:geoli_ablation}

To evaluate the effectiveness of geometry guidance, we compare GBF with and without geometry-guided token reorganization on dynamic ADT~\cite{adt} and static NRGBD, using Pi3X and VGGT-$\Omega$ as geometric backbones.

\begingroup
\setlength{\intextsep}{3pt}
\captionsetup{skip=3pt}
\begin{table}[!t]
\caption{\textbf{Ablation of geometry-guided token reorganization.} We compare GBF with and without guidance on dynamic ADT and static NRGBD.}
\label{tab:geometry_guidance_ablation}
\centering
\begingroup
\small
\setlength{\tabcolsep}{2.5pt}
\renewcommand{\arraystretch}{1.12}
\resizebox{\columnwidth}{!}{%
\begin{tabular}{@{}llrrrrrrrr@{}}
\toprule
 & & \multicolumn{4}{c}{ADT (dynamic)} & \multicolumn{4}{c}{NRGBD (static)} \\
\cmidrule(lr){3-6} \cmidrule(lr){7-10}
Backbone & Guidance & AbsRel$\downarrow$ & $\delta_{1.25}\uparrow$ & CD$\downarrow$ & PE$\downarrow$ & AbsRel$\downarrow$ & $\delta_{1.25}\uparrow$ & CD$\downarrow$ & PE$\downarrow$ \\
\midrule
\multirow{2}{*}{Pi3X} & -- & 0.208 & 76.96 & 0.167 & 0.728 & 0.037 & 96.45 & 0.027 & 0.127 \\
 & $\checkmark$ & \textbf{0.200} & \textbf{78.14} & \textbf{0.155} & \textbf{0.710} & \textbf{0.026} & \textbf{97.59} & \textbf{0.022} & \textbf{0.095} \\
\midrule
\multirow{2}{*}{VGGT-$\Omega$} & -- & 0.180 & 82.40 & 0.127 & 0.577 & 0.042 & 96.25 & 0.023 & 0.137 \\
 & $\checkmark$ & \textbf{0.174} & \textbf{84.93} & \textbf{0.111} & \textbf{0.502} & \textbf{0.027} & \textbf{97.69} & \textbf{0.017} & \textbf{0.083} \\
\bottomrule
\end{tabular}%
}
\endgroup
\end{table}

\endgroup

Table~\ref{tab:geometry_guidance_ablation} shows consistent improvements in all depth and point-cloud metrics across both datasets and backbones. The gains are particularly pronounced on static NRGBD. For Pi3X, AbsRel decreases from 0.037 to 0.026 and PE from 0.127 to 0.095, corresponding to reductions of 29.7\% and 25.2\%, respectively. On dynamic ADT, the same backbone also reduces CD from 0.167 to 0.155, a 7.2\% reduction. These results demonstrate that geometry-guided token reorganization improves intermediate geometry reconstruction in both static and dynamic scenes.

\section{Conclusion}
\label{sec:conclusion}

We presented GBF, a framework that reconstructs geometry at unobserved intermediate frames from sparse observations. The framework reorganizes observed tokens through geometry guidance, uses a Transformer to predict complete internal tokens at the target timestamp, and recovers dense geometry through the geometric backbone's decoding pipeline. Experiments show that GBF can be applied to multiple 3D and 4D geometric backbones and improves intermediate-time depth estimation and point cloud reconstruction over their corresponding explicit interpolation baselines. With strong backbones such as Pi3X and VGGT-$\Omega$, GBF substantially outperforms existing intermediate-state reconstruction methods. These results support our central insight that changes between observations induced by camera and object motion are reflected in the corresponding internal tokens of geometric models. Modeling this correspondence enables the prediction of unobserved intermediate geometry in token space, and its effectiveness across backbones suggests a general approach to extending existing geometric models.

\noindent\textbf{Limitations.} GBF estimates the target camera by fitting and interpolating the observed camera trajectory. When this estimate deviates from the actual target camera, the resulting prior can introduce errors into token reorganization and geometric reconstruction. Although geometry guidance also enables viewpoint control, as evaluated in Appendix~\ref{app:sec:novel-view}, predictions are more reliable near the actual camera trajectory. Larger translational and rotational deviations from this trajectory can lead to some degradation in reconstruction quality.

\noindent\textbf{Future work.} We will explore more diverse multi-view training data to improve geometric reconstruction under large camera rotations and translations, further extending the range of viewpoint control.

{
\small
\setlength{\bibsep}{0pt}
\bibliographystyle{ieeenat_fullname}
\bibliography{main}

\begin{thebibliography}{45}
\providecommand{\natexlab}[1]{#1}
\providecommand{\url}[1]{\texttt{#1}}
\expandafter\ifx\csname urlstyle\endcsname\relax
  \providecommand{\doi}[1]{doi: #1}\else
  \providecommand{\doi}{doi: \begingroup \urlstyle{rm}\Url}\fi

\bibitem[Akola and Fouhey(2026)]{z3d}
Denis~M. Akola and David~F. Fouhey.
\newblock Zero-shot novel depth synthesis using {3D} foundation models scene
  representations.
\newblock In \emph{European Conference on Computer Vision (ECCV)}, pages
  400--419, 2026.

\bibitem[Azinovi{\'c} et~al.(2022)Azinovi{\'c}, Martin-Brualla, Goldman,
  Nie{\ss}ner, and Thies]{nrgbd}
Dejan Azinovi{\'c}, Ricardo Martin-Brualla, Dan~B. Goldman, Matthias
  Nie{\ss}ner, and Justus Thies.
\newblock Neural {RGB-D} surface reconstruction.
\newblock In \emph{Proceedings of the IEEE/CVF Conference on Computer Vision
  and Pattern Recognition (CVPR)}, pages 6290--6301, 2022.

\bibitem[Butler et~al.(2012)Butler, Wulff, Stanley, and Black]{sintel}
Daniel~J. Butler, Jonas Wulff, Garrett~B. Stanley, and Michael~J. Black.
\newblock A naturalistic open source movie for optical flow evaluation.
\newblock In \emph{European Conference on Computer Vision (ECCV)}, pages
  611--625, 2012.

\bibitem[Chen et~al.(2026{\natexlab{a}})Chen, Xin, Wang, Li, and Gao]{ife}
Keyi Chen, Jingwei Xin, Nannan Wang, Jie Li, and Xinbo Gao.
\newblock Video frame interpolation via appearance-based intermediate flow
  estimation.
\newblock \emph{IEEE Transactions on Image Processing}, 35:\penalty0
  2335--2349, 2026{\natexlab{a}}.

\bibitem[Chen et~al.(2026{\natexlab{b}})Chen, Xiong, Chen, Li, Wang, Luo, Chen,
  Sun, Wang, Chen, Li, Zhang, Ye, and Zhao]{dggt}
Xiaoxue Chen, Ziyi Xiong, Yuantao Chen, Gen Li, Nan Wang, Hongcheng Luo, Long
  Chen, Haiyang Sun, Bing Wang, Guang Chen, Hongyang Li, Ya-Qin Zhang, Hangjun
  Ye, and Hao Zhao.
\newblock {DGGT}: Feedforward {4D} reconstruction of dynamic driving scenes
  using unposed images.
\newblock In \emph{Proceedings of the IEEE/CVF Conference on Computer Vision
  and Pattern Recognition (CVPR)}, pages 1265--1276, 2026{\natexlab{b}}.

\bibitem[Cordts et~al.(2016)Cordts, Omran, Ramos, Rehfeld, Enzweiler, Benenson,
  Franke, Roth, and Schiele]{geoli_cityscapes}
Marius Cordts, Mohamed Omran, Sebastian Ramos, Timo Rehfeld, Markus Enzweiler,
  Rodrigo Benenson, Uwe Franke, Stefan Roth, and Bernt Schiele.
\newblock The {Cityscapes} dataset for semantic urban scene understanding.
\newblock In \emph{Proceedings of the IEEE Conference on Computer Vision and
  Pattern Recognition (CVPR)}, pages 3213--3223, 2016.

\bibitem[Gao et~al.(2022)Gao, Li, Tulsiani, Russell, and Kanazawa]{dycheck}
Hang Gao, Ruilong Li, Shubham Tulsiani, Bryan Russell, and Angjoo Kanazawa.
\newblock Monocular dynamic view synthesis: A reality check.
\newblock In \emph{Advances in Neural Information Processing Systems}, 2022.

\bibitem[Geiger et~al.(2013)Geiger, Lenz, Stiller, and Urtasun]{geoli_kitti}
Andreas Geiger, Philip Lenz, Christoph Stiller, and Raquel Urtasun.
\newblock Vision meets robotics: The {KITTI} dataset.
\newblock \emph{The International Journal of Robotics Research}, 2013.

\bibitem[Geyer et~al.(2024)Geyer, Bar-Tal, Bagon, and Dekel]{tokenflow}
Michal Geyer, Omer Bar-Tal, Shai Bagon, and Tali Dekel.
\newblock {TokenFlow}: Consistent diffusion features for consistent video
  editing.
\newblock In \emph{International Conference on Learning Representations
  (ICLR)}, 2024.

\bibitem[Huang et~al.(2024)Huang, Yu, Chen, Geiger, and Gao]{gs2d}
Binbin Huang, Zehao Yu, Anpei Chen, Andreas Geiger, and Shenghua Gao.
\newblock {2D} {Gaussian} splatting for geometrically accurate radiance fields.
\newblock In \emph{SIGGRAPH 2024 Conference Papers}, 2024.

\bibitem[Hur et~al.(2026)Hur, Herrmann, Peng, Henzler, Ma, Zickler, and
  Sun]{ufo}
Junhwa Hur, Charles Herrmann, Songyou Peng, Philipp Henzler, Zeyu Ma, Todd
  Zickler, and Deqing Sun.
\newblock {UFO-4D}: Unposed feedforward {4D} reconstruction from two images.
\newblock In \emph{International Conference on Learning Representations
  (ICLR)}, 2026.

\bibitem[Jeon et~al.(2026)Jeon, Karhade, Ramanan, and Tulsiani]{point4d}
Minsik Jeon, Jay Karhade, Deva Ramanan, and Shubham Tulsiani.
\newblock {Point4D}: Long-range {4D} motion reconstruction.
\newblock In \emph{Advances in Neural Information Processing Systems}, 2026.
\newblock Accepted.

\bibitem[Jhuang et~al.(2013)Jhuang, Gall, Zuffi, Schmid, and
  Black]{geoli_jhmdb}
Hueihan Jhuang, Juergen Gall, Silvia Zuffi, Cordelia Schmid, and Michael~J.
  Black.
\newblock Towards understanding action recognition.
\newblock In \emph{Proceedings of the IEEE International Conference on Computer
  Vision (ICCV)}, 2013.

\bibitem[Karaev et~al.(2023)Karaev, Rocco, Graham, Neverova, Vedaldi, and
  Rupprecht]{geoli_dynamic_replica}
Nikita Karaev, Ignacio Rocco, Benjamin Graham, Natalia Neverova, Andrea
  Vedaldi, and Christian Rupprecht.
\newblock {DynamicStereo}: Consistent dynamic depth from stereo videos.
\newblock In \emph{Proceedings of the IEEE/CVF Conference on Computer Vision
  and Pattern Recognition (CVPR)}, pages 13229--13239, 2023.

\bibitem[Keetha et~al.(2026)Keetha, M{\"u}ller, Sch{\"o}nberger, Porzi, Zhang,
  Fischer, Knapitsch, Zauss, Weber, Antunes, Luiten, Lopez-Antequera,
  Rota~Bul{\`o}, Richardt, Ramanan, Scherer, and Kontschieder]{mapanything}
Nikhil Keetha, Norman M{\"u}ller, Johannes Sch{\"o}nberger, Lorenzo Porzi,
  Yuchen Zhang, Tobias Fischer, Arno Knapitsch, Duncan Zauss, Ethan Weber,
  Nelson Antunes, Jonathon Luiten, Manuel Lopez-Antequera, Samuel
  Rota~Bul{\`o}, Christian Richardt, Deva Ramanan, Sebastian Scherer, and Peter
  Kontschieder.
\newblock {MapAnything}: Universal feed-forward metric {3D} reconstruction.
\newblock In \emph{International Conference on 3D Vision (3DV)}, 2026.

\bibitem[Kim et~al.(2026)Kim, Jeon, An, Jung, Ko, Han, Yu, Shin, Hong,
  Narihira, Fukuda, Mitsufuji, and Kim]{c4g}
Mungyeom Kim, Minkyeong Jeon, Honggyu An, Jaewoo Jung, Hyuna Ko, Jisang Han,
  Hyeonseo Yu, Donghwan Shin, Sunghwan Hong, Takuya Narihira, Kazumi Fukuda,
  Yuki Mitsufuji, and Seungryong Kim.
\newblock Learning global motion with compact {Gaussians} for feed-forward {4D}
  reconstruction.
\newblock \emph{arXiv preprint arXiv:2605.31595}, 2026.

\bibitem[Leroy et~al.(2024)Leroy, Cabon, and Revaud]{mast3r}
Vincent Leroy, Yohann Cabon, and J{\'e}r{\^o}me Revaud.
\newblock Grounding image matching in {3D} with {MASt3R}.
\newblock In \emph{European Conference on Computer Vision (ECCV)}, pages
  71--91, 2024.

\bibitem[Lin et~al.(2026{\natexlab{a}})Lin, Lin, Pan, Yu, Hu, Yan, Fragkiadaki,
  and Mu]{movies}
Chenguo Lin, Yuchen Lin, Panwang Pan, Yifan Yu, Tao Hu, Honglei Yan, Katerina
  Fragkiadaki, and Yadong Mu.
\newblock {MoVieS}: Motion-aware {4D} dynamic view synthesis in one second.
\newblock In \emph{Proceedings of the IEEE/CVF Conference on Computer Vision
  and Pattern Recognition (CVPR)}, pages 295--306, 2026{\natexlab{a}}.

\bibitem[Lin et~al.(2026{\natexlab{b}})Lin, Chen, Liew, Chen, Li, Zhao, Peng,
  Guo, Zhou, Shi, Feng, and Kang]{da3}
Haotong Lin, Sili Chen, Jun~Hao Liew, Donny~Y. Chen, Zhenyu Li, Yang Zhao, Sida
  Peng, Hengkai Guo, Xiaowei Zhou, Guang Shi, Jiashi Feng, and Bingyi Kang.
\newblock {Depth Anything 3}: Recovering the visual space from any views.
\newblock In \emph{International Conference on Learning Representations
  (ICLR)}, 2026{\natexlab{b}}.

\bibitem[Liu et~al.(2026)Liu, Xiao, Chen, Feng, Tai, Tang, and
  Kang]{traceanything}
Xinhang Liu, Yuxi Xiao, Donny~Y. Chen, Jiashi Feng, Yu-Wing Tai, Chi-Keung
  Tang, and Bingyi Kang.
\newblock {Trace Anything}: Representing any video in {4D} via trajectory
  fields.
\newblock In \emph{International Conference on Learning Representations
  (ICLR)}, 2026.

\bibitem[Luo et~al.(2026)Luo, Zhou, Lan, Pan, and Loy]{fourrc}
Yihang Luo, Shangchen Zhou, Yushi Lan, Xingang Pan, and Chen~Change Loy.
\newblock {4RC}: {4D} reconstruction via conditional querying anytime and
  anywhere.
\newblock In \emph{Proceedings of the 43rd International Conference on Machine
  Learning}, pages 83198--83214. PMLR, 2026.

\bibitem[Palazzolo et~al.(2019)Palazzolo, Behley, Lottes, Gigu\`ere, and
  Stachniss]{bonn_refusion}
Emanuele Palazzolo, Jens Behley, Philipp Lottes, Philippe Gigu\`ere, and Cyrill
  Stachniss.
\newblock {ReFusion}: {3D} reconstruction in dynamic environments for {RGB-D}
  cameras exploiting residuals.
\newblock In \emph{IEEE/RSJ International Conference on Intelligent Robots and
  Systems (IROS)}, 2019.

\bibitem[Pan et~al.(2023)Pan, Charron, Yang, Peters, Whelan, Kong, Parkhi,
  Newcombe, and Ren]{adt}
Xiaqing Pan, Nicholas Charron, Yongqian Yang, Scott Peters, Thomas Whelan, Chen
  Kong, Omkar Parkhi, Richard Newcombe, and Yuheng~(Carl) Ren.
\newblock {Aria Digital Twin}: A new benchmark dataset for egocentric {3D}
  machine perception.
\newblock In \emph{Proceedings of the IEEE/CVF International Conference on
  Computer Vision (ICCV)}, pages 20133--20143, 2023.

\bibitem[Peebles and Xie(2023)]{dit}
William Peebles and Saining Xie.
\newblock Scalable diffusion models with transformers.
\newblock In \emph{Proceedings of the IEEE/CVF International Conference on
  Computer Vision (ICCV)}, pages 4195--4205, 2023.

\bibitem[Ren et~al.(2026)Ren, Tyszkiewicz, Huang, and Gojcic]{tokengs}
Jiawei Ren, Michal~Jan Tyszkiewicz, Jiahui Huang, and Zan Gojcic.
\newblock {TokenGS}: Decoupling {3D} {Gaussian} prediction from pixels with
  learnable tokens.
\newblock In \emph{Proceedings of the IEEE/CVF Conference on Computer Vision
  and Pattern Recognition (CVPR)}, pages 15365--15375, 2026.

\bibitem[Sch{\"o}ps et~al.(2017)Sch{\"o}ps, Sch{\"o}nberger, Galliani, Sattler,
  Schindler, Pollefeys, and Geiger]{eth3d}
Thomas Sch{\"o}ps, Johannes~L. Sch{\"o}nberger, Silvano Galliani, Torsten
  Sattler, Konrad Schindler, Marc Pollefeys, and Andreas Geiger.
\newblock A multi-view stereo benchmark with high-resolution images and
  multi-camera videos.
\newblock In \emph{Proceedings of the IEEE Conference on Computer Vision and
  Pattern Recognition (CVPR)}, pages 3260--3269, 2017.

\bibitem[Seo et~al.(2025)Seo, Oh, and Kim]{bimvfi}
Wonyong Seo, Jihyong Oh, and Munchurl Kim.
\newblock {BiM-VFI}: Bidirectional motion field-guided frame interpolation for
  video with non-uniform motions.
\newblock In \emph{Proceedings of the IEEE/CVF Conference on Computer Vision
  and Pattern Recognition (CVPR)}, pages 7244--7253, 2025.

\bibitem[Sturm et~al.(2012)Sturm, Engelhard, Endres, Burgard, and
  Cremers]{tum_rgbd}
J{\"u}rgen Sturm, Nikolas Engelhard, Felix Endres, Wolfram Burgard, and Daniel
  Cremers.
\newblock A benchmark for the evaluation of {RGB-D SLAM} systems.
\newblock In \emph{IEEE/RSJ International Conference on Intelligent Robots and
  Systems (IROS)}, pages 573--580, 2012.

\bibitem[Su et~al.(2024)Su, Ahmed, Lu, Pan, Bo, and Liu]{roformer}
Jianlin Su, Murtadha Ahmed, Yu Lu, Shengfeng Pan, Wen Bo, and Yunfeng Liu.
\newblock {RoFormer}: Enhanced transformer with rotary position embedding.
\newblock \emph{Neurocomputing}, 568:\penalty0 127063, 2024.

\bibitem[Sun et~al.(2026)Sun, Wang, Zhang, Liu, Jia, Song, Huang, and
  Luo]{vggtworld}
Xiangyu Sun, Shijie Wang, Fengyi Zhang, Lin Liu, Caiyan Jia, Ziying Song, Zi
  Huang, and Yadan Luo.
\newblock {VGGT-World}: Transforming {VGGT} into an autoregressive geometry
  world model.
\newblock In \emph{European Conference on Computer Vision (ECCV)}, pages
  382--400, 2026.

\bibitem[Teed and Deng(2020)]{raft}
Zachary Teed and Jia Deng.
\newblock {RAFT}: Recurrent all-pairs field transforms for optical flow.
\newblock In \emph{European Conference on Computer Vision (ECCV)}, 2020.

\bibitem[Tsui et~al.(2026)Tsui, Tuan, Lai, and Wang]{stady4d}
Hao-Tang Tsui, Yu-Rou Tuan, Ethan Lai, and Chen-Yu Wang.
\newblock {StaDy4D}: Towards complete {4D} static-dynamic reconstruction with
  {SIGMA}.
\newblock In \emph{Proceedings of the IEEE/CVF Conference on Computer Vision
  and Pattern Recognition (CVPR) Workshops}, pages 4697--4707, 2026.

\bibitem[Vaswani et~al.(2017)Vaswani, Shazeer, Parmar, Uszkoreit, Jones, Gomez,
  Kaiser, and Polosukhin]{attention}
Ashish Vaswani, Noam Shazeer, Niki Parmar, Jakob Uszkoreit, Llion Jones,
  Aidan~N. Gomez, Lukasz Kaiser, and Illia Polosukhin.
\newblock Attention is all you need.
\newblock In \emph{Advances in Neural Information Processing Systems}, pages
  5998--6008, 2017.

\bibitem[Wang et~al.(2025)Wang, Chen, Karaev, Vedaldi, Rupprecht, and
  Novotny]{vggt}
Jianyuan Wang, Minghao Chen, Nikita Karaev, Andrea Vedaldi, Christian
  Rupprecht, and David Novotny.
\newblock {VGGT}: Visual geometry grounded transformer.
\newblock In \emph{Proceedings of the IEEE/CVF Conference on Computer Vision
  and Pattern Recognition (CVPR)}, pages 5294--5306, 2025.

\bibitem[Wang et~al.(2026{\natexlab{a}})Wang, Chen, Zhang, Karaev,
  Sch{\"o}nberger, Labatut, Bojanowski, Novotny, Vedaldi, and
  Rupprecht]{vggtomega}
Jianyuan Wang, Minghao Chen, Shangzhan Zhang, Nikita Karaev, Johannes
  Sch{\"o}nberger, Patrick Labatut, Piotr Bojanowski, David Novotny, Andrea
  Vedaldi, and Christian Rupprecht.
\newblock {VGGT-$\Omega$}.
\newblock In \emph{Proceedings of the IEEE/CVF Conference on Computer Vision
  and Pattern Recognition (CVPR)}, pages 21486--21499, 2026{\natexlab{a}}.

\bibitem[Wang et~al.(2024)Wang, Leroy, Cabon, Chidlovskii, and Revaud]{dust3r}
Shuzhe Wang, Vincent Leroy, Yohann Cabon, Boris Chidlovskii, and Jerome Revaud.
\newblock {DUSt3R}: Geometric {3D} vision made easy.
\newblock In \emph{Proceedings of the IEEE/CVF Conference on Computer Vision
  and Pattern Recognition (CVPR)}, pages 20697--20709, 2024.

\bibitem[Wang et~al.(2020)Wang, Zhu, Wang, Hu, Qiu, Wang, Hu, Kapoor, and
  Scherer]{geoli_tartanair}
Wenshan Wang, Delong Zhu, Xiangwei Wang, Yaoyu Hu, Yuheng Qiu, Chen Wang, Yafei
  Hu, Ashish Kapoor, and Sebastian Scherer.
\newblock {TartanAir}: A dataset to push the limits of visual {SLAM}.
\newblock In \emph{IEEE/RSJ International Conference on Intelligent Robots and
  Systems (IROS)}, 2020.

\bibitem[Wang et~al.(2026{\natexlab{b}})Wang, Zhou, Zhu, Chang, Zhou, Li, Chen,
  Pang, Shen, and He]{pi3}
Yifan Wang, Jianjun Zhou, Haoyi Zhu, Wenzheng Chang, Yang Zhou, Zizun Li, Junyi
  Chen, Jiangmiao Pang, Chunhua Shen, and Tong He.
\newblock {$\pi^3$}: Permutation-equivariant visual geometry learning.
\newblock In \emph{International Conference on Learning Representations
  (ICLR)}, 2026{\natexlab{b}}.

\bibitem[Wu et~al.(2026)Wu, Fu, Guo, Han, and Li]{vtinker}
Chenyang Wu, Jiayi Fu, Chun-Le Guo, Shuhao Han, and Chongyi Li.
\newblock {VTinker}: Guided flow upsampling and texture mapping for
  high-resolution video frame interpolation.
\newblock In \emph{Proceedings of the AAAI Conference on Artificial
  Intelligence}, pages 10638--10645, 2026.

\bibitem[Xu et~al.(2015)Xu, Hsieh, Xiong, and Corso]{geoli_a2d}
Chenliang Xu, Shao-Hang Hsieh, Caiming Xiong, and Jason~J. Corso.
\newblock Can humans fly? {Action} understanding with multiple classes of
  actors.
\newblock In \emph{Proceedings of the IEEE Conference on Computer Vision and
  Pattern Recognition (CVPR)}, pages 2264--2273, 2015.

\bibitem[Yang et~al.(2025)Yang, Sax, Liang, Henaff, Tang, Cao, Chai, Meier, and
  Feiszli]{fast3r}
Jianing Yang, Alexander Sax, Kevin~J. Liang, Mikael Henaff, Hao Tang, Ang Cao,
  Joyce Chai, Franziska Meier, and Matt Feiszli.
\newblock {Fast3R}: Towards {3D} reconstruction of 1000+ images in one forward
  pass.
\newblock In \emph{Proceedings of the IEEE/CVF Conference on Computer Vision
  and Pattern Recognition (CVPR)}, pages 21924--21935, 2025.

\bibitem[Yeshwanth et~al.(2023)Yeshwanth, Liu, Nie{\ss}ner, and Dai]{scannetpp}
Chandan Yeshwanth, Yueh-Cheng Liu, Matthias Nie{\ss}ner, and Angela Dai.
\newblock {ScanNet++}: A high-fidelity dataset of {3D} indoor scenes.
\newblock In \emph{Proceedings of the IEEE/CVF International Conference on
  Computer Vision (ICCV)}, pages 12--22, 2023.

\bibitem[Zhang et~al.(2026{\natexlab{a}})Zhang, Le~Moing, Koppula, Rocco,
  Momeni, Xie, Sun, Sukthankar, Barral, Hadsell, Ghahramani, Zisserman, Zhang,
  and Sajjadi]{d4rt}
Chuhan Zhang, Guillaume Le~Moing, Skanda Koppula, Ignacio Rocco, Liliane
  Momeni, Junyu Xie, Shuyang Sun, Rahul Sukthankar, Jo{\"e}lle~K. Barral, Raia
  Hadsell, Zoubin Ghahramani, Andrew Zisserman, Junlin Zhang, and Mehdi S.~M.
  Sajjadi.
\newblock Efficiently reconstructing dynamic scenes one {D4RT} at a time.
\newblock In \emph{Proceedings of the IEEE/CVF Conference on Computer Vision
  and Pattern Recognition (CVPR)}, pages 7382--7392, 2026{\natexlab{a}}.

\bibitem[Zhang et~al.(2025)Zhang, Wang, Xu, Xue, Rupprecht, Zhou, Shen, and
  Wetzstein]{flare}
Shangzhan Zhang, Jianyuan Wang, Yinghao Xu, Nan Xue, Christian Rupprecht,
  Xiaowei Zhou, Yujun Shen, and Gordon Wetzstein.
\newblock {FLARE}: Feed-forward geometry, appearance and camera estimation from
  uncalibrated sparse views.
\newblock In \emph{Proceedings of the IEEE/CVF Conference on Computer Vision
  and Pattern Recognition (CVPR)}, pages 21936--21947, 2025.

\bibitem[Zhang et~al.(2026{\natexlab{b}})Zhang, Ouyang, Chen, Mei, Chen, Ren,
  Sun, Zhang, Liu, and Wang]{latentbridge}
Shuai Zhang, Zhanpeng Ouyang, Zhengqing Chen, Ruohong Mei, Shaoyu Chen,
  Weiqiang Ren, Hui Sun, Qian Zhang, Wenyu Liu, and Xinggang Wang.
\newblock {Latent Bridge}: From video latents to {3D} geometry via feature
  alignment.
\newblock \emph{arXiv preprint arXiv:2610.28521}, 2026{\natexlab{b}}.

\end{thebibliography}
\par
}

\clearpage
\begingroup
\appendix
\setlength{\textwidth}{6.55in}\setlength{\oddsidemargin}{-.025in}\setlength{\evensidemargin}{-.025in}
\setlength{\topmargin}{-.55in}\setlength{\textheight}{9.35in}\setlength{\headheight}{12pt}\setlength{\headsep}{12pt}
\widowpenalty=10000\displaywidowpenalty=10000
\raggedbottom\setlength{\parindent}{1em}\setlength{\parskip}{2.1pt}\setlength{\tabcolsep}{5.5pt}\renewcommand{\arraystretch}{1.12}
\setlength{\abovedisplayskip}{5pt}\setlength{\belowdisplayskip}{5pt}

\renewcommand{\thesection}{\Alph{section}}
\renewcommand{\thetable}{S\arabic{table}}
\renewcommand{\thefigure}{S\arabic{figure}}

\makeatletter
\makeatother

\newcommand{\lead}[1]{\par\smallskip\noindent\textbf{#1.}\nobreak\hspace{.3em}}
\newcommand{\tabcap}[3]{\par\smallskip\refstepcounter{table}\label{#1}\noindent{\small\raggedright\textbf{Table \thetable. #2.} #3\par}\nopagebreak\vspace{2pt}}
\newcommand{\figcap}[3]{\par\vspace{2pt}\refstepcounter{figure}\label{#1}\noindent{\small\raggedright\textbf{Figure \thefigure. #2.} #3\par}\vspace{2pt}}
\newcommand{\pic}[3]{\par\noindent\makebox[\linewidth]{\includegraphics[width=#2\linewidth,height=#3\textheight,keepaspectratio]{appendix/figures/#1}}\par}

\newcommand{\F}{\mathbf F}
\newcommand{\A}{\mathrm{AbsRel}}
\newcommand{\D}{\delta_{1.25}}
\makeatletter\let\readtable\@@input\makeatother

\definecolor{gaussianRows}{HTML}{DBEBFC}
\definecolor{motionRows}{HTML}{DEF2DF}
\definecolor{geoliRows}{HTML}{EEE6F8}
\definecolor{explicitRows}{HTML}{EDEDED}
\definecolor{nvsRows}{HTML}{FFF3D6}
\newlength{\metriccolwidth}
\renewcommand{\best}[1]{\textbf{#1}}
\renewcommand{\second}[1]{\underline{#1}}

\setcounter{topnumber}{4}
\setcounter{bottomnumber}{2}
\setcounter{totalnumber}{6}
\renewcommand{\topfraction}{.95}
\renewcommand{\bottomfraction}{.75}
\renewcommand{\textfraction}{.05}
\renewcommand{\floatpagefraction}{.75}
\makeatletter
\setlength{\@fptop}{0pt}
\setlength{\@fpsep}{8pt}
\setlength{\textfloatsep}{10pt plus 2pt minus 2pt}
\setlength{\floatsep}{8pt plus 2pt minus 2pt}
\setlength{\intextsep}{9pt plus 2pt minus 2pt}
\setlength{\@fpbot}{0pt plus 1fil}
\makeatother

\setcounter{table}{0}\setcounter{figure}{0}\setcounter{equation}{0}
\renewcommand{\theequation}{S\arabic{equation}}
\renewcommand{\theHsection}{appendix.\Alph{section}}
\renewcommand{\theHtable}{appendix.\arabic{table}}
\renewcommand{\theHfigure}{appendix.\arabic{figure}}
\renewcommand{\theHequation}{appendix.\arabic{equation}}
\onecolumn
\begin{center}{\Large\bfseries Appendix}\end{center}
\noindent This appendix provides motivation experiments showing that internal geometric tokens correspond closely to scene changes (Sec.~\ref{app:sec:mot}), examines the causal mechanism of geometry-guided token reorganization (Sec.~\ref{app:sec:cam}), and presents additional ablation studies (Sec.~\ref{app:sec:abl}). We then report supplementary reconstruction benchmarks, calibrated viewpoint-control evaluations, and dense depth videos (Sec.~\ref{app:sec:additional}), and detail backbone interfaces, training configurations, runtime efficiency, and evaluation protocols (Secs.~\ref{app:sec:impl} and~\ref{app:sec:eval}).

\section{Motivation: Geometric Token Changes Under Scene Motion}\label{app:sec:mot}
GBF predicts the internal geometric tokens of an unobserved intermediate frame and passes them through the backbone decoder to reconstruct 3D geometry. To validate the physical basis for token-space prediction---and verify whether GBF captures these token-space dynamics---we conduct two diagnostic experiments examining how closely internal geometric tokens track physical scene changes. Specifically, we test whether local token differences encode depth changes across time, and whether tokens relocate with a moving surface across the 2D spatial grid. All diagnostics in this section use Pi3X tokens following the setup in Sec.~\ref{app:sec:motion-protocol} and evaluate three token sources: real reference tokens, the only branch observing target RGB; fixed-grid linearly interpolated tokens from the bracketing observations as defined in Sec.~\ref{app:sec:linear-definition}; and GBF predicted tokens.

\subsection{Correlation Between Token Changes and Depth Changes}\label{app:sec:depth-motion}
Scene motion induces local depth changes across timestamps. To test whether internal geometric tokens encode this depth signal, we fit a simple linear depth-change readout on internal token differences from separate sequences and keep its weights fixed across all three token sources. Positive readout values indicate increasing depth as a surface moves farther away, whereas negative values indicate decreasing depth as a surface moves closer.

Figure~\ref{app:f:movi} shows two fixed-camera MOVi-D examples from Kubric~\hyperlink{bib-kubric}{[S2]} in which a moving object occupies disjoint regions across two timestamps, producing opposite-sign depth changes at its earlier and later positions. In both scenes, the readout from real reference tokens closely tracks ground-truth log-depth change with $r=0.96$ and $0.90$, confirming that internal token differences carry a clear physical depth signal. By contrast, fixed-grid linear interpolation heavily attenuates or misplaces this signal with $r=0.31$ and $0.59$, showing that naive blending in token space cannot capture motion-induced depth changes. Evaluated under the same fixed readout, GBF's predicted tokens preserve both the sign and spatial footprint of these depth changes with $r=0.87$ and $0.91$. In the right example of Fig.~\ref{app:f:movi}, where ground-truth patch-level log-depth changes in the two regions are $+0.503$ and $-0.327$, linear interpolation yields only $+0.092$ and $-0.230$, whereas GBF recovers $+0.434$ and $-0.371$.

\begin{figure}[hb]
\centering
\includegraphics[width=.94\linewidth]{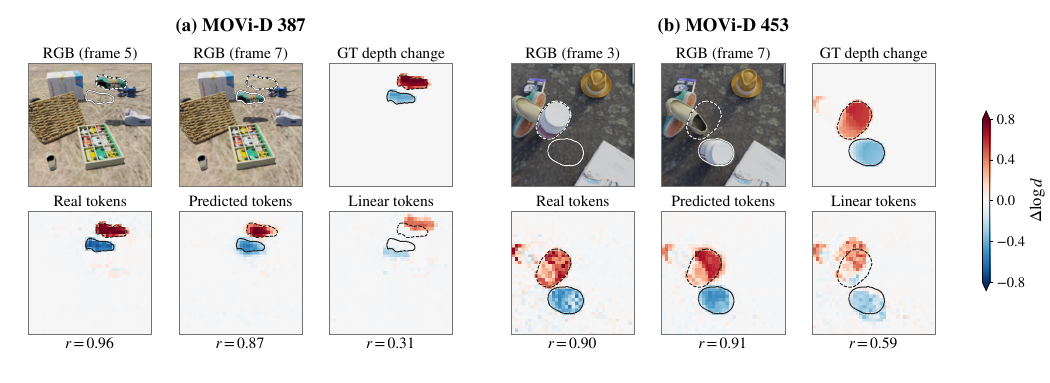}
\figcap{app:f:movi}{Linear depth-change readout on two fixed-camera MOVi-D examples}{Dashed and solid contours mark the earlier and later object silhouettes on a shared color scale; \emph{spatial $r$} reports patchwise Pearson correlation with ground-truth log-depth change.}
\end{figure}

\subsection{Following a Moving Surface Across the Spatial Grid}\label{app:sec:surface-motion}
Beyond local depth variations, predicting intermediate geometry in token space also requires surface representations to relocate with moving objects on the 2D token grid rather than staying anchored at their original image coordinates. To isolate 2D surface motion from depth changes, we render a fixed-camera synthetic scene in which a cuboid translates laterally by approximately 93 pixels in the $640\times 480$ rendered frame while its front face stays at a constant depth of 3.85\,m. For each valid foreground patch in the first observation, we match all spatial tokens in the intermediate target frame by cosine similarity and measure the horizontal displacement of the best-matching token.

Figure~\ref{app:f:motion} compares the recovered displacements across 168 valid foreground patches against the ground-truth displacement of 6.09 grid cells. Real reference tokens recover a median horizontal shift of 6.00 cells, confirming that surface identity indeed moves across the 2D token grid, whereas fixed-grid linear interpolation remains largely anchored at 1.00 cell with only 0.6\% of patches matched within one grid cell of ground truth. Under the same matching test, GBF's predicted tokens likewise recover the median shift of 6.00 cells, matching the real reference tokens. The fractions of patches matched within one grid cell of ground truth are 31.0\% for reference tokens and 40.5\% for GBF. Because the nearly textureless cuboid face induces nearest-neighbor drift across similar interior patches, even reference tokens reach 31.0\%, while GBF's higher hit rate reflects smoother patch representations across the face. Together with Sec.~\ref{app:sec:depth-motion}, these diagnostics show that real internal geometric tokens faithfully encode both depth variations and spatial object motion, and that this mapping cannot be predicted by simple linear token interpolation and therefore requires learned prediction; evaluated under the same probes, GBF's predicted tokens capture both dynamics.

\begin{figure}[htbp]
\centering
\includegraphics[width=.78\linewidth]{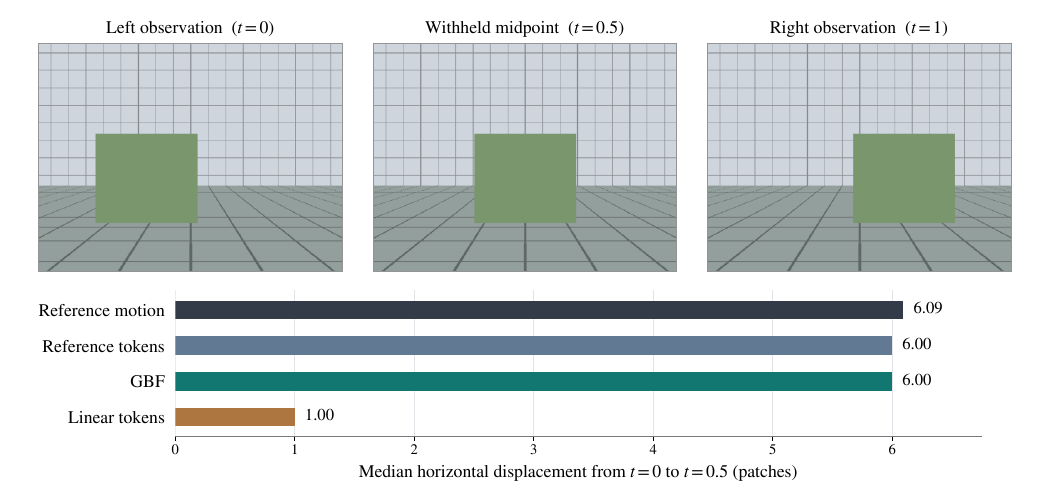}
\figcap{app:f:motion}{Token correspondence under lateral motion}{Median horizontal displacement in $14\times 14$ patch cells recovered by nearest-neighbor cosine matching across 168 foreground patches.}
\end{figure}

\section{Mechanism and Motivation of Geometry-Guided Token Reorganization}\label{app:sec:cam}
Geometry-guided token reorganization projects observed internal geometric tokens onto the spatial grid of a target camera prior before prediction. This section analyzes the working principle, feasibility, and camera-prior following behavior of this design on Pi3X, with full experimental protocols detailed in Sec.~\ref{app:sec:token-protocol}.

\subsection{Role of 2D Spatial Correspondence in Camera Estimation}\label{app:sec:cam-factorial}
We first investigate how strongly per-frame camera estimation in the geometric backbone depends on the correct 2D spatial correspondence of feature tokens across frames. On 53 three-frame sequences $(A, C, B)$ from 20 Dynamic Replica scenes, our core idea is to swap patch tokens representing the same physical surface between frames~$A$ and~$B$ at their corresponding 2D patch locations while keeping frame~$C$ unchanged. If camera estimation depends primarily on maintaining accurate cross-frame 2D spatial correspondences rather than on each frame's original view-specific token content, then swapping corresponding tokens at the right 2D locations should preserve most of the camera accuracy, whereas randomly shuffling token positions across the grid should severely degrade it.

\lead{Prerequisite: swapped tokens preserve cross-frame correspondence} For this comparison to be valid, we must first verify that after swapping corresponding surface tokens between frames~$A$ and~$B$, each swapped token placed at its matching 2D location still attends to the same physical surface in frame~$C$. We trace block~23 cross-frame attention from frames~$A$ and~$B$ to frame~$C$ on the 53 windows, evaluating static and dynamic surfaces separately via GT correspondences. For each query patch~$q$ whose surface projects to ground-truth coordinate $u^\star_C(q)$ in frame~$C$, we locate the peak-attended patch $k^\star(q)$ in frame~$C$ with center $\hat u_C(k^\star)$ and count a \emph{hit} if $\|\hat u_C(k^\star) - u^\star_C(q)\|_2 \le 14\,\mathrm{px}$.

\begin{table}[htbp]
\centering
\tabcap{app:t:identity}{Cross-frame correspondence under token swap and position shuffling on 53 windows}{Peak-attended hit rate at block~23 within one 14-pixel patch width of the receiving surface's GT projection in frame~$C$, evaluated separately on static and dynamic surfaces.}
\footnotesize\renewcommand{\arraystretch}{1.06}\begin{tabular*}{.80\linewidth}{@{\extracolsep{\fill}}lccc@{}}\toprule
Surface type & Native (\%) $\uparrow$ & Correct swap (\%) $\uparrow$ & Shuffled placement (\%)\\\midrule
Static & 49.95 & 49.71 & 0.69\\
Dynamic & 63.65 & 64.01 & 2.15\\\bottomrule
\end{tabular*}
\end{table}

Table~\ref{app:t:identity} confirms this validity condition. When a token from the other view is placed at the receiving view's corresponding 2D patch location, the cross-frame correspondence hit rate stays virtually unchanged: 49.95\% versus 49.71\% on static surfaces, and 63.65\% versus 64.01\% on dynamic surfaces. By contrast, randomly shuffling token positions across the grid destroys correspondence to the receiving location, dropping the hit rate to 0.69\% on static surfaces and 2.15\% on dynamic surfaces. Swapped tokens therefore continue to form accurate cross-frame correspondences when placed at the right 2D locations, establishing the prerequisite for our 2$\times$2 pose intervention.

\lead{Joint static and dynamic 2$\times$2 camera intervention} Building on this validity condition, we jointly intervene on both static and moving corresponding surface patches between frames~$A$ and~$B$ on the same 53 windows. Because each replacement token describes the same physical surface and is placed at its corresponding 2D patch location in the receiving view, Table~\ref{app:t:identity} ensures that its cross-frame correspondence with frame~$C$ remains intact while only the source-view token content changes. We contrast this cross-view swap against disrupting 2D placement by randomly shuffling token positions across the selected patches, while keeping frame~$C$ unchanged.

\begin{table}[htbp]
\centering
\tabcap{app:t:factor}{Joint static-and-dynamic 2$\times$2 intervention on 53 three-frame sequences}{Camera pose errors under native versus cross-view token content and correct versus randomly shuffled 2D placement. ATE is the $\mathrm{Sim}(3)$-aligned RMSE in native GT coordinate units; rotation averages relative errors across all three frame pairs.}
\footnotesize\renewcommand{\arraystretch}{1.06}\begin{tabular*}{.88\linewidth}{@{\extracolsep{\fill}}lcccc@{}}\toprule
&\multicolumn{2}{c}{Correct 2D placement}&\multicolumn{2}{c}{Shuffled placement}\\
\cmidrule(lr){2-3}\cmidrule(lr){4-5}
Token content & ATE $\downarrow$ & Rotation ($^\circ$) $\downarrow$ & ATE $\downarrow$ & Rotation ($^\circ$) $\downarrow$\\\midrule
Native view & 0.00195 & 0.100 & 0.01925 & 0.861\\
Swapped from other view & 0.00367 & 0.186 & 0.01758 & 0.775\\\bottomrule
\end{tabular*}
\end{table}

Table~\ref{app:t:factor} shows a clear separation between token source and 2D spatial correspondence. When correct 2D placement is preserved, replacing tokens with corresponding surface tokens from the other view increases ATE by only $+0.00172$ and rotation error by $+0.086^\circ$. Once 2D spatial correspondence is disrupted by shuffling token positions, ATE jumps by $+0.01730$ and rotation error by $+0.761^\circ$ for native tokens, worsening in 50/53 windows for ATE and 52/53 for rotation, and by $+0.01391$ and $+0.589^\circ$ for swapped tokens---roughly an order of magnitude larger than changing token source at fixed 2D correspondence. Together with Table~\ref{app:t:identity}, these results show that correct 2D spatial correspondence of feature tokens across frames plays a critical role in per-frame camera estimation.

\subsection{Steering the Estimated Camera through Coherent 2D Token Warping}\label{app:sec:cam-yaw}
Section~\ref{app:sec:cam-factorial} shows that correct 2D spatial correspondence strongly influences per-frame camera estimation, and disrupting it severely degrades camera accuracy. A natural follow-up question is whether applying a \emph{coherent} 2D token warp to a frame can intentionally steer its estimated camera in a directionally consistent and predictable manner. To test this, we apply a pure-yaw planar homography $H = K R_{\mathrm{yaw}}(\theta) K^{-1}$ around the vertical camera axis along the downward $+y$ axis in OpenCV camera coordinates at fixed camera center to the RGB-derived tokens of frame~$B$ across 12 distinct Dynamic Replica three-frame sequences from Sec.~\ref{app:sec:cam-factorial}. Frames~$A$ and~$C$ remain unchanged, and the decoder receives only the warped token grid without the requested angle.

Evaluating over a shared valid grid relative to the zero-yaw readout, applied rotations of $-10^\circ$, $-5^\circ$, $+5^\circ$, and $+10^\circ$ yield median decoded yaw shifts of $-8.59^\circ$, $-3.27^\circ$, $+3.02^\circ$, and $+7.99^\circ$. As shown in Fig.~\ref{app:f:yaw}(a), the token-homography response follows a consistent linear trend across all 12 windows, matching the trend of warping and re-encoding the RGB image. Meanwhile, Fig.~\ref{app:f:yaw}(b) confirms that this shift stays localized to frame~$B$: the median relative orientation drift between untouched frames~$A$ and~$C$ remains negligible at $0.04^\circ$--$0.09^\circ$. Thus, coherently warping tokens in 2D directly steers the estimated camera of that frame in the intended direction---demonstrating the core principle and feasibility of geometry-guided token reorganization.

\begin{figure}[htbp]
\centering
\pic{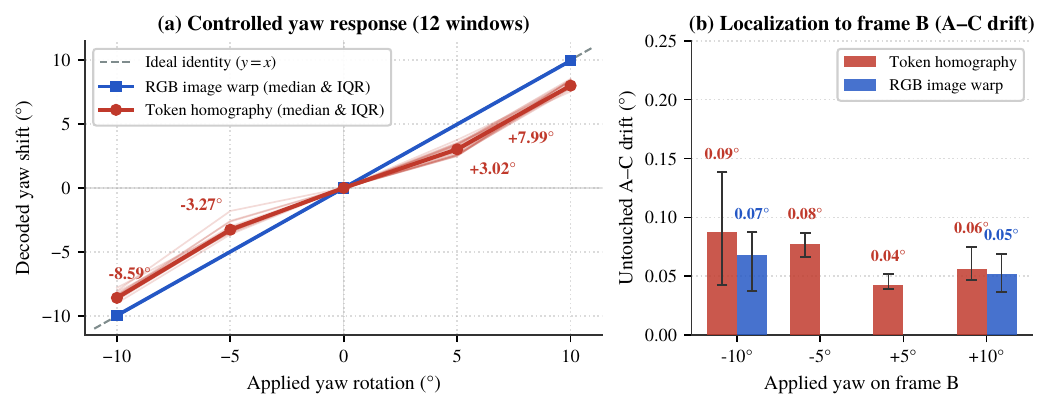}{.88}{.21}
\figcap{app:f:yaw}{Decoded yaw response and anchor localization under fixed-center rotation}{(a) Decoded yaw shift versus applied yaw across 12 Dynamic Replica windows for 2D token warping in red and RGB image warping in blue, with faint curves showing individual windows. (b) Relative orientation drift between untouched frames~$A$ and~$C$; RGB image warping is evaluated at $\pm 10^\circ$.}
\end{figure}

\subsection{Motivation and Camera-Prior Following in GBF}\label{app:sec:cam-prior}
Following the finding in Secs.~\ref{app:sec:cam-factorial} and~\ref{app:sec:cam-yaw}---that reorganizing a frame's 2D token positions shifts its effective camera---GBF employs \emph{geometry-guided token reorganization} to project \emph{all} observed frames onto a single target camera prior before prediction. This design serves three concrete motivations:
\begin{enumerate}
\item \textbf{Decoupling camera and object motion.} In raw observations, a surface's 2D displacement across frames mixes camera motion and object motion, forcing the predictor to disentangle both simultaneously. Applying geometry-guided token reorganization to align all observed frames onto one common camera view eliminates inter-frame camera differences beforehand, so remaining 2D variations reflect primarily object motion, lowering prediction difficulty and improving geometric accuracy.
\item \textbf{Resolving target-camera ambiguity.} Between sparse observations, multiple plausible camera trajectories exist, whereas training provides only a single ground-truth path per clip. Without an explicit viewpoint condition, the predictor faces a one-to-many mapping and ambiguous camera outputs. Aligning all observations to a single prior view provides a definite camera condition for prediction, constraining target-token prediction to the supplied camera prior.
\item \textbf{Enabling specified-camera control.} Because placing all observations in a target view guides the model to decode geometry in that view, geometry-guided token reorganization naturally endows GBF with the ability to follow a specified target camera at unobserved timestamps---an important functional extension evaluated in Sec.~\ref{app:sec:novel-view}.
\end{enumerate}

Given the mechanism and feasibility established in Secs.~\ref{app:sec:cam-factorial}--\ref{app:sec:cam-yaw}, we next verify directly whether GBF (Pi3X) follows changes in its supplied target camera prior. On 96 validation windows spanning Dynamic Replica and TartanAir, we perturb the spline-fitted target camera prior in rotation by $+1^\circ$, $+3^\circ$, and $+10^\circ$, and in camera center by 2\%, 10\%, and 30\% of each window's input history center RMS~$B_w$, while holding observed tokens, source geometry, and predictor weights fixed. For each perturbation, we measure the actual decoded rotation or center shift relative to the unperturbed baseline output.

\begin{table}[htbp]
\centering
\tabcap{app:t:prior}{Input--output camera-prior following of GBF (Pi3X) on 96 validation windows}{Actual decoded pose change relative to the unperturbed baseline output under rotation perturbations in degrees and camera-center offsets in percent of each window's input history center RMS $B_w$.}
\footnotesize\renewcommand{\arraystretch}{1.06}\begin{tabular*}{.86\linewidth}{@{\extracolsep{\fill}}lcc@{}}\toprule
Input prior perturbation & Dynamic Replica, 24 windows & TartanAir, 72 windows\\\midrule
\multicolumn{3}{l}{\emph{Decoded rotation change ($^\circ$) under input rotation perturbation}}\\
Rotation $+1^\circ$ & $0.92^\circ$ & $1.04^\circ$\\
Rotation $+3^\circ$ & $2.83^\circ$ & $3.02^\circ$\\
Rotation $+10^\circ$ & $9.39^\circ$ & $9.99^\circ$\\
\midrule
\multicolumn{3}{l}{\emph{Decoded center shift (\% of input history RMS $B_w$) under input center offset}}\\
Center $+2\%$ RMS & 2.11\% & 2.56\%\\
Center $+10\%$ RMS & 9.96\% & 9.60\%\\
Center $+30\%$ RMS & 28.60\% & 28.96\%\\\bottomrule
\end{tabular*}
\end{table}

\begin{figure}[htbp]
\centering
\includegraphics[width=.88\linewidth]{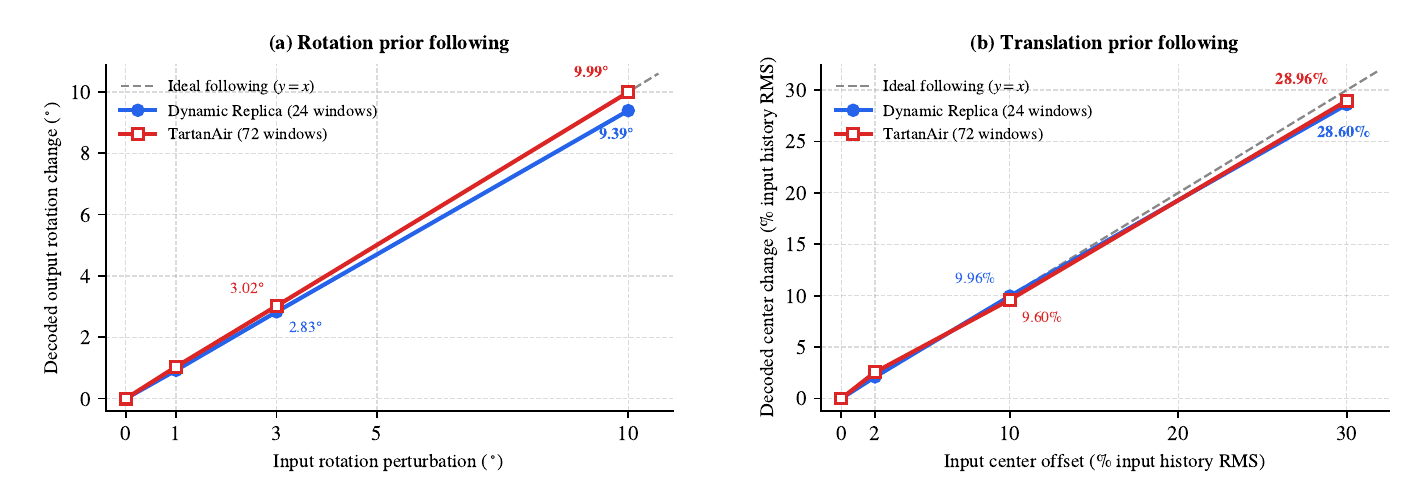}
\figcap{app:f:prior-resp}{Decoded pose change versus input camera-prior perturbation}{(a) Decoded output rotation change versus applied input rotation. (b) Decoded output center shift versus applied input center offset in percent of fixed input history center RMS $B_w$. Dashed lines mark ideal $y=x$ following.}
\end{figure}

Table~\ref{app:t:prior} and Fig.~\ref{app:f:prior-resp} show that the decoded camera follows commanded changes in the supplied camera prior closely across both datasets. In both rotation and translation, the output shift tracks the input perturbation along a nearly one-to-one trend, confirming that geometry-guided token reorganization reliably steers GBF toward the supplied target camera prior.

\section{Additional Ablation Studies}\label{app:sec:abl}
Complementing the ablation studies in the main paper, this section examines three questions: the necessity of a learned token predictor compared with fixed-grid linear token interpolation, how the gain from geometry guidance scales with inter-frame camera rotation, and the contribution of the attention consistency loss $\mathcal L_{\mathrm{attn}}$.

\subsection{Necessity of a Learned Token Predictor}\label{app:sec:predictor-abl}
We compare GBF against fixed-grid linear token interpolation defined in Sec.~\ref{app:sec:linear-definition}. Both methods decode target tokens through the exact same backbone decoder, isolating the contribution of the learned, geometry-guided prediction path.

Across all six backbone configurations---including both VGGT-$\Omega$ checkpoints detailed in Sec.~\ref{app:sec:omega-compare}, where the main paper's VGGT-$\Omega$ corresponds to VGGT-$\Omega$512---and eight datasets in Tables~\ref{app:t:fdepth} and~\ref{app:t:fcloud}, GBF improves $\D$ in all 48 comparisons and lowers AbsRel in 47 at the reported precision, while outperforming linear interpolation in 46 of 48 CD entries and 45 of 48 PE entries. Beyond consistent win rates, the gains are substantial across static and dynamic benchmarks alike---for example, cutting AbsRel and PE roughly in half on NRGBD across Pi3X and VGGT-$\Omega$ and by 33\%--50\% on BONN-D for Pi3X and VGGT-$\Omega$512, while raising ScanNet++ $\D$ by at least 6 percentage points across every backbone. These margins confirm that a learned token predictor is essential rather than simply reusing the backbone decoder on linearly blended tokens.

\par\medskip\noindent\begin{minipage}{\linewidth}\centering
\tabcap{app:t:fdepth}{Depth estimation from linear versus predicted tokens}{Each pair shares the exact same backbone and decoder across all six evaluated backbone configurations, including both VGGT-$\Omega$512 and VGGT-$\Omega$416. Bold marks the better value in each pair. Rel denotes AbsRel ($\downarrow$) and $\D$ is in percent ($\uparrow$).}
\fontsize{6.5}{8}\selectfont
\setlength{\tabcolsep}{1.1pt}\renewcommand{\arraystretch}{1.16}
\setlength{\metriccolwidth}{\dimexpr(\linewidth-.205\linewidth-32\tabcolsep)/16\relax}
\begin{tabular}{@{}p{.205\linewidth}*{16}{>{\centering\arraybackslash}p{\metriccolwidth}}@{}}\toprule
&\multicolumn{6}{c}{Static scenes}&\multicolumn{10}{c}{Dynamic scenes}\\
\cmidrule(lr){2-7}\cmidrule(lr){8-17}
&\multicolumn{2}{c}{ETH3D}&\multicolumn{2}{c}{NRGBD}&\multicolumn{2}{c}{ScanNet++}&\multicolumn{2}{c}{BONN-D}&\multicolumn{2}{c}{TUM-D}&\multicolumn{2}{c}{Sintel}&\multicolumn{2}{c}{StaDy4D-D}&\multicolumn{2}{c}{DyCheck}\\
\cmidrule(lr){2-3}\cmidrule(lr){4-5}\cmidrule(lr){6-7}\cmidrule(lr){8-9}\cmidrule(lr){10-11}\cmidrule(lr){12-13}\cmidrule(lr){14-15}\cmidrule(lr){16-17}
Method&Rel$\downarrow$&$\D\!\uparrow$&Rel$\downarrow$&$\D\!\uparrow$&Rel$\downarrow$&$\D\!\uparrow$&Rel$\downarrow$&$\D\!\uparrow$&Rel$\downarrow$&$\D\!\uparrow$&Rel$\downarrow$&$\D\!\uparrow$&Rel$\downarrow$&$\D\!\uparrow$&Rel$\downarrow$&$\D\!\uparrow$\\\midrule
\rowcolor{explicitRows}Pi3X / Linear&0.137&88.7&0.060&93.7&0.146&80.9&0.123&88.8&0.176&81.8&0.919&64.2&0.188&84.5&0.139&85.3\\
\rowcolor{geoliRows}GBF (Pi3X)&\textbf{0.091}&\textbf{93.7}&\textbf{0.026}&\textbf{97.6}&\textbf{0.109}&\textbf{87.1}&\textbf{0.067}&\textbf{94.3}&\textbf{0.148}&\textbf{86.5}&\textbf{0.813}&\textbf{69.6}&\textbf{0.128}&\textbf{89.7}&\textbf{0.125}&\textbf{87.6}\\
\rowcolor{explicitRows}VGGT-$\Omega$512 / Linear&0.133&88.9&0.061&94.0&0.164&79.5&0.112&88.7&0.164&84.7&0.395&77.6&0.193&85.2&0.148&86.6\\
\rowcolor{geoliRows}GBF (VGGT-$\Omega$512)&\textbf{0.093}&\textbf{92.9}&\textbf{0.027}&\textbf{97.7}&\textbf{0.126}&\textbf{85.5}&\textbf{0.075}&\textbf{93.3}&\textbf{0.129}&\textbf{89.2}&\textbf{0.344}&\textbf{82.5}&\textbf{0.143}&\textbf{90.1}&\textbf{0.136}&\textbf{88.5}\\
\rowcolor{explicitRows}VGGT-$\Omega$416 / Linear&0.129&89.3&0.060&93.9&0.161&79.9&0.114&88.4&0.253&79.6&0.441&66.0&0.183&83.7&0.151&85.7\\
\rowcolor{geoliRows}GBF (VGGT-$\Omega$416)&\textbf{0.100}&\textbf{93.0}&\textbf{0.028}&\textbf{97.5}&\textbf{0.122}&\textbf{86.2}&\textbf{0.094}&\textbf{91.4}&\textbf{0.217}&\textbf{83.4}&\textbf{0.388}&\textbf{68.9}&\textbf{0.143}&\textbf{88.0}&\textbf{0.140}&\textbf{87.5}\\
\rowcolor{explicitRows}DA3 / Linear&0.144&87.9&0.062&93.6&0.151&80.4&0.114&88.3&0.207&79.5&0.533&63.3&0.182&82.8&0.148&83.9\\
\rowcolor{geoliRows}GBF (DA3)&\textbf{0.107}&\textbf{91.4}&\textbf{0.027}&\textbf{97.5}&\textbf{0.114}&\textbf{86.5}&\textbf{0.083}&\textbf{92.3}&\textbf{0.194}&\textbf{83.6}&\textbf{0.458}&\textbf{66.8}&\textbf{0.147}&\textbf{86.8}&\textbf{0.141}&\textbf{85.7}\\
\rowcolor{explicitRows}4RC / Linear&0.137&87.8&0.062&93.5&0.151&80.3&0.116&88.1&0.196&78.8&0.507&60.6&0.192&78.4&0.149&84.4\\
\rowcolor{geoliRows}GBF (4RC)&\textbf{0.106}&\textbf{92.0}&\textbf{0.027}&\textbf{97.5}&\textbf{0.111}&\textbf{86.8}&\textbf{0.078}&\textbf{93.5}&\textbf{0.175}&\textbf{83.2}&\textbf{0.501}&\textbf{62.7}&\textbf{0.167}&\textbf{82.2}&\textbf{0.139}&\textbf{85.9}\\
\rowcolor{explicitRows}Point4D / Linear&0.148&88.5&0.072&92.6&0.150&80.8&0.116&88.2&0.270&78.4&\textbf{0.540}&64.0&0.293&78.3&0.159&84.3\\
\rowcolor{geoliRows}GBF (Point4D)&\textbf{0.113}&\textbf{92.7}&\textbf{0.041}&\textbf{96.4}&\textbf{0.111}&\textbf{87.0}&\textbf{0.077}&\textbf{93.3}&\textbf{0.226}&\textbf{83.4}&0.606&\textbf{66.1}&\textbf{0.253}&\textbf{81.1}&\textbf{0.148}&\textbf{86.1}\\
\bottomrule\end{tabular}
\end{minipage}\par\medskip

\par\medskip\noindent\begin{minipage}{\linewidth}\centering
\tabcap{app:t:fcloud}{Point-cloud reconstruction from linear versus predicted tokens}{Each pair shares the same backbone and decoder across all six evaluated backbone configurations. Bold marks the better value in each pair; lower is better for both CD and PE.}
\fontsize{6.5}{8}\selectfont
\setlength{\tabcolsep}{1.1pt}\renewcommand{\arraystretch}{1.16}
\setlength{\metriccolwidth}{\dimexpr(\linewidth-.205\linewidth-32\tabcolsep)/16\relax}
\begin{tabular}{@{}p{.205\linewidth}*{16}{>{\centering\arraybackslash}p{\metriccolwidth}}@{}}\toprule
&\multicolumn{6}{c}{Static scenes}&\multicolumn{10}{c}{Dynamic scenes}\\
\cmidrule(lr){2-7}\cmidrule(lr){8-17}
&\multicolumn{2}{c}{ETH3D}&\multicolumn{2}{c}{NRGBD}&\multicolumn{2}{c}{ScanNet++}&\multicolumn{2}{c}{BONN-D}&\multicolumn{2}{c}{TUM-D}&\multicolumn{2}{c}{Sintel}&\multicolumn{2}{c}{StaDy4D-D}&\multicolumn{2}{c}{DyCheck}\\
\cmidrule(lr){2-3}\cmidrule(lr){4-5}\cmidrule(lr){6-7}\cmidrule(lr){8-9}\cmidrule(lr){10-11}\cmidrule(lr){12-13}\cmidrule(lr){14-15}\cmidrule(lr){16-17}
Method&CD$\downarrow$&PE$\downarrow$&CD$\downarrow$&PE$\downarrow$&CD$\downarrow$&PE$\downarrow$&CD$\downarrow$&PE$\downarrow$&CD$\downarrow$&PE$\downarrow$&CD$\downarrow$&PE$\downarrow$&CD$\downarrow$&PE$\downarrow$&CD$\downarrow$&PE$\downarrow$\\\midrule
\rowcolor{explicitRows}Pi3X / Linear&0.084&0.431&0.042&0.232&0.091&0.574&0.070&0.415&0.204&0.613&0.870&8.406&2.303&9.482&0.036&0.150\\
\rowcolor{geoliRows}GBF (Pi3X)&\textbf{0.057}&\textbf{0.323}&\textbf{0.022}&\textbf{0.095}&\textbf{0.066}&\textbf{0.393}&\textbf{0.042}&\textbf{0.208}&\textbf{0.182}&\textbf{0.508}&\textbf{0.828}&\textbf{3.590}&\textbf{2.000}&\textbf{6.866}&\textbf{0.033}&\textbf{0.136}\\
\rowcolor{explicitRows}VGGT-$\Omega$512 / Linear&0.084&0.412&0.036&0.216&0.112&0.570&0.069&0.333&0.157&0.518&0.630&8.409&2.430&9.974&0.036&0.146\\
\rowcolor{geoliRows}GBF (VGGT-$\Omega$512)&\textbf{0.065}&\textbf{0.307}&\textbf{0.017}&\textbf{0.083}&\textbf{0.085}&\textbf{0.426}&\textbf{0.047}&\textbf{0.224}&\textbf{0.124}&\textbf{0.376}&\textbf{0.621}&\textbf{3.869}&\textbf{2.254}&\textbf{7.477}&\textbf{0.033}&\textbf{0.131}\\
\rowcolor{explicitRows}VGGT-$\Omega$416 / Linear&0.088&0.424&0.042&0.227&0.110&0.598&0.070&0.378&0.255&0.754&0.861&8.029&3.985&11.814&0.037&0.150\\
\rowcolor{geoliRows}GBF (VGGT-$\Omega$416)&\textbf{0.068}&\textbf{0.324}&\textbf{0.025}&\textbf{0.109}&\textbf{0.084}&\textbf{0.427}&\textbf{0.057}&\textbf{0.250}&\textbf{0.225}&\textbf{0.629}&\textbf{0.860}&\textbf{4.183}&\textbf{3.796}&\textbf{9.816}&\textbf{0.034}&\textbf{0.140}\\
\rowcolor{explicitRows}DA3 / Linear&0.095&0.451&0.045&0.246&0.094&0.538&0.070&0.365&0.262&0.709&\textbf{0.902}&\textbf{9.896}&4.382&12.569&0.041&0.158\\
\rowcolor{geoliRows}GBF (DA3)&\textbf{0.072}&\textbf{0.341}&\textbf{0.025}&\textbf{0.097}&\textbf{0.071}&\textbf{0.397}&\textbf{0.049}&\textbf{0.249}&\textbf{0.253}&\textbf{0.643}&0.908&14.986&\textbf{4.170}&\textbf{10.957}&\textbf{0.039}&\textbf{0.144}\\
\rowcolor{explicitRows}4RC / Linear&0.090&0.476&0.045&0.230&0.094&0.540&0.071&0.338&0.252&0.704&\textbf{1.158}&\textbf{9.799}&5.957&15.088&0.042&0.174\\
\rowcolor{geoliRows}GBF (4RC)&\textbf{0.068}&\textbf{0.367}&\textbf{0.025}&\textbf{0.096}&\textbf{0.067}&\textbf{0.386}&\textbf{0.046}&\textbf{0.223}&\textbf{0.240}&\textbf{0.614}&1.168&14.070&\textbf{5.721}&\textbf{13.908}&\textbf{0.041}&\textbf{0.161}\\
\rowcolor{explicitRows}Point4D / Linear&0.095&0.447&0.064&0.258&0.091&0.550&0.072&0.335&0.350&0.870&0.725&\textbf{5.893}&4.270&13.677&0.041&0.159\\
\rowcolor{geoliRows}GBF (Point4D)&\textbf{0.075}&\textbf{0.345}&\textbf{0.046}&\textbf{0.146}&\textbf{0.066}&\textbf{0.390}&\textbf{0.046}&\textbf{0.215}&\textbf{0.316}&\textbf{0.728}&\textbf{0.716}&10.188&\textbf{4.155}&\textbf{12.340}&\textbf{0.039}&\textbf{0.145}\\
\bottomrule\end{tabular}
\end{minipage}\par\medskip

\subsection{Geometry Guidance Across Camera Rotations}\label{app:sec:guide-abl}
A core role of geometry-guided token reorganization is to decouple camera motion from object motion, thereby improving prediction accuracy; this benefit should be more pronounced on windows with larger camera motion. To verify this, we stratify the main-paper guidance ablation on Pi3X and VGGT-$\Omega$ by the geodesic rotation between bracketing GT cameras, following the evaluation split in Sec.~\ref{app:sec:eval-sampling}.

\begin{table}[htbp]\centering
\tabcap{app:t:guidebin}{Geometry guidance stratified by camera rotation}{Guided and unguided predictors on identical targets per rotation bin. A single evaluation window can contribute targets to more than one bin, so the per-bin window counts of 82, 87, and 65 sum to more than the 199 unique windows; $\Delta\%$ and $\Delta$\,pp report relative error reductions and $\D$ gains.}
\footnotesize\renewcommand{\arraystretch}{1.05}\setlength{\tabcolsep}{2.5pt}
\begin{tabular}{@{}p{.135\linewidth}p{.125\linewidth}p{.095\linewidth}*{4}{>{\centering\arraybackslash}p{\dimexpr(.645\linewidth-12\tabcolsep)/4\relax}}@{}}\toprule
Backbone & Rotation & Guidance & AbsRel $\downarrow$ & $\D$ (\%) $\uparrow$ & CD $\downarrow$ & PE $\downarrow$\\\midrule
Pi3X & $<5^\circ$ & w/o & 0.1243 & 85.53 & 0.0956 & 0.2808\\
\rowcolor{geoliRows} & & w/ ($\Delta$) & \textbf{0.1188} {\scriptsize($-4.4\%$)} & \textbf{86.14} {\scriptsize($+0.61$)} & \textbf{0.0930} {\scriptsize($-2.7\%$)} & \textbf{0.2647} {\scriptsize($-5.7\%$)}\\
Pi3X & $5$--$<15^\circ$ & w/o & 0.1010 & 90.40 & 0.0716 & 0.3809\\
\rowcolor{geoliRows} & & w/ ($\Delta$) & \textbf{0.0953} {\scriptsize($-5.6\%$)} & \textbf{90.95} {\scriptsize($+0.55$)} & \textbf{0.0696} {\scriptsize($-2.8\%$)} & \textbf{0.3660} {\scriptsize($-3.9\%$)}\\
Pi3X & $\geq 15^\circ$ & w/o & 0.2049 & 76.14 & 0.1793 & 1.0292\\
\rowcolor{geoliRows} & & w/ ($\Delta$) & \textbf{0.1879} {\scriptsize($-8.3\%$)} & \textbf{78.82} {\scriptsize($+2.68$)} & \textbf{0.1551} {\scriptsize($-13.5\%$)} & \textbf{0.9830} {\scriptsize($-4.5\%$)}\\
\midrule
VGGT-$\Omega$ & $<5^\circ$ & w/o & 0.0907 & 90.78 & 0.0565 & 0.2059\\
\rowcolor{geoliRows} & & w/ ($\Delta$) & \textbf{0.0872} {\scriptsize($-3.9\%$)} & \textbf{91.90} {\scriptsize($+1.12$)} & \textbf{0.0561} {\scriptsize($-0.7\%$)} & \textbf{0.2048} {\scriptsize($-0.5\%$)}\\
VGGT-$\Omega$ & $5$--$<15^\circ$ & w/o & 0.0888 & 93.48 & 0.0500 & 0.2517\\
\rowcolor{geoliRows} & & w/ ($\Delta$) & \textbf{0.0874} {\scriptsize($-1.6\%$)} & \textbf{94.00} {\scriptsize($+0.52$)} & \textbf{0.0479} {\scriptsize($-4.2\%$)} & \textbf{0.2341} {\scriptsize($-7.0\%$)}\\
VGGT-$\Omega$ & $\geq 15^\circ$ & w/o & 0.2064 & 77.45 & 0.1665 & 0.8573\\
\rowcolor{geoliRows} & & w/ ($\Delta$) & \textbf{0.1867} {\scriptsize($-9.5\%$)} & \textbf{81.83} {\scriptsize($+4.38$)} & \textbf{0.1303} {\scriptsize($-21.7\%$)} & \textbf{0.6615} {\scriptsize($-22.8\%$)}\\
\bottomrule\end{tabular}
\end{table}

\begin{figure}[htbp]
\centering
\includegraphics[width=.88\linewidth]{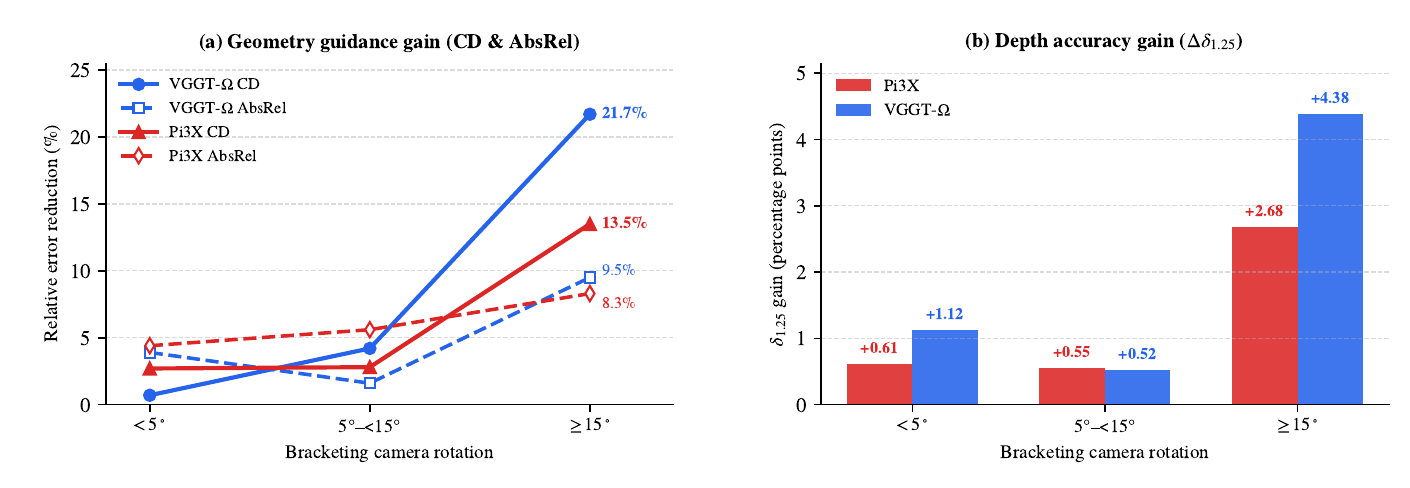}
\figcap{app:f:guide-gain}{Relative gains from geometry guidance across camera rotation regimes}{Left: relative error reduction in CD and AbsRel for both backbones. Right: $\D$ gain in percentage points.}
\end{figure}

Table~\ref{app:t:guidebin} and Fig.~\ref{app:f:guide-gain} show that geometry guidance improves all four metrics across every rotation regime on both Pi3X and VGGT-$\Omega$. Overall, the geometric gains become markedly more pronounced under large camera rotations of at least $15^\circ$, confirming that projecting observed tokens onto a common camera view is especially beneficial when camera motion is substantial.

\subsection{Attention Consistency Loss}\label{app:sec:attn-abl}
Beyond input reorganization, we isolate the contribution of the attention consistency objective $\mathcal L_{\mathrm{attn}}$ in main-paper Eq.~(9). We train two identical Pi3X predictors from scratch for 3,000 updates on the same 2,500-window subset drawn from Dynamic Replica and TartanAir: one minimizes only the feature reconstruction loss $\mathcal L_{\mathrm{feat}}$ in main-paper Eq.~(8), while the other adds $\mathcal L_{\mathrm{attn}}$ with weight $\lambda=0.006$ to align predicted and reference target attention distributions over observed patches at the next global-attention layer.

\begin{table}[htbp]
\centering
\tabcap{app:t:qk}{Attention-consistency ablation on Pi3X across 794 held-out windows and 7,034 targets at 3,000 updates}{Dynamic Replica comprises 650 windows with 5,784 targets and TartanAir comprises 144 windows with 1,250 targets; Rot., Trans., and AUC@5 are defined in Sec.~\ref{app:sec:token-protocol}.}
\fontsize{7.4}{9.0}\selectfont
\setlength{\tabcolsep}{2.4pt}\renewcommand{\arraystretch}{1.15}
\begin{tabular*}{\linewidth}{@{\extracolsep{\fill}}llccccccc@{}}\toprule
Dataset & Objective & AbsRel $\downarrow$ & $\D$ (\%) $\uparrow$ & CD $\downarrow$ & PE $\downarrow$ & Rot. ($^\circ$) $\downarrow$ & Trans. ($^\circ$) $\downarrow$ & AUC@5 (\%) $\uparrow$\\\midrule
\readtable appendix/tables/qk.tex
\bottomrule\end{tabular*}
\end{table}

As shown in Table~\ref{app:t:qk}, adding $\mathcal L_{\mathrm{attn}}$ delivers across-the-board improvements on every geometry and camera pose metric on both Dynamic Replica and TartanAir, indicating that attention consistency supervision strengthens cross-frame geometric alignment without altering the predictor architecture.

\section{Additional Reconstruction Results and Viewpoint Control}\label{app:sec:additional}

\subsection{Reconstruction Under Known Target Cameras}\label{app:sec:gt-camera}
In the main paper, to evaluate reconstruction under realistic conditions where neither target images nor target cameras are available, we estimate the target camera by fitting the observed trajectory and compare predictions against the actual withheld frames; consequently, camera-estimation error enters the overall reconstruction error. Here, we supply the GT target camera without target RGB at each query timestamp to further compare GBF and baseline methods in reconstructing geometry at a known unobserved viewpoint. Each method is aligned to the GT coordinate system using only its observed cameras: GBF uses the aligned GT camera for token reorganization, Gaussian baselines use it for rendering, and point-based baselines use it for projection. Frame-interpolation baselines accept no external camera input and are already evaluated in the main paper.

Tables~\ref{app:t:oracledepth} and~\ref{app:t:oraclecloud} report depth and point-cloud results across all eight datasets under this known-camera protocol, while Fig.~\ref{app:f:radar-gt} summarizes all four metrics in a normalized 1$\times$4 radar chart. Consistent with the fitted-camera results in the main paper, GBF achieves the strongest overall accuracy across both static and dynamic scenes when target cameras are known. GBF (VGGT-$\Omega$512) leads across NRGBD, TUM-D, and DyCheck; on Sintel$^\ast$, it raises $\D$ to 74.0\% compared with 57.4\% for VGGT-$\Omega$512 + Flow and 52.3\% for DGGT while reaching the lowest PE of 2.142 and second-lowest CD of 0.699, just behind GBF (Point4D) at 0.689 CD and 2.231 PE. GBF (Pi3X) achieves the strongest overall results on ETH3D, BONN-D, and StaDy4D-D, while GBF (4RC) and GBF (Point4D) achieve the top ScanNet++ AbsRel/PE and CD, respectively. Across most benchmarks and metrics, GBF models generally outperform their paired explicit interpolation baselines, particularly in $\D$ coverage and point-cloud accuracy.

\par\medskip\noindent\begin{minipage}{\linewidth}\centering
\tabcap{app:t:oracledepth}{Depth estimation with known target cameras}{Rows follow the main-paper method groups and colors; bold and underline mark the best and second-best values per column. Rel denotes AbsRel ($\downarrow$) and $\D$ is in percent ($\uparrow$). Sintel$^\ast$ excludes four outlier windows, as detailed in Sec.~\ref{app:sec:eval-sampling}.}
\fontsize{6.5}{8}\selectfont
\setlength{\tabcolsep}{1.1pt}\renewcommand{\arraystretch}{1.16}
\setlength{\metriccolwidth}{\dimexpr(\linewidth-.205\linewidth-32\tabcolsep)/16\relax}
\begin{tabular}{@{}p{.205\linewidth}*{16}{>{\centering\arraybackslash}p{\metriccolwidth}}@{}}\toprule
&\multicolumn{6}{c}{Static scenes}&\multicolumn{10}{c}{Dynamic scenes}\\
\cmidrule(lr){2-7}\cmidrule(lr){8-17}
&\multicolumn{2}{c}{ETH3D}&\multicolumn{2}{c}{NRGBD}&\multicolumn{2}{c}{ScanNet++}&\multicolumn{2}{c}{BONN-D}&\multicolumn{2}{c}{TUM-D}&\multicolumn{2}{c}{Sintel$^\ast$}&\multicolumn{2}{c}{StaDy4D-D}&\multicolumn{2}{c}{DyCheck}\\
\cmidrule(lr){2-3}\cmidrule(lr){4-5}\cmidrule(lr){6-7}\cmidrule(lr){8-9}\cmidrule(lr){10-11}\cmidrule(lr){12-13}\cmidrule(lr){14-15}\cmidrule(lr){16-17}
Method&Rel$\downarrow$&$\D\!\uparrow$&Rel$\downarrow$&$\D\!\uparrow$&Rel$\downarrow$&$\D\!\uparrow$&Rel$\downarrow$&$\D\!\uparrow$&Rel$\downarrow$&$\D\!\uparrow$&Rel$\downarrow$&$\D\!\uparrow$&Rel$\downarrow$&$\D\!\uparrow$&Rel$\downarrow$&$\D\!\uparrow$\\\midrule
\rowcolor{gaussianRows}C4G&0.189&77.7&0.097&90.2&0.255&68.5&0.140&83.4&0.205&71.6&0.649&38.3&0.507&48.8&0.200&77.3\\
\rowcolor{gaussianRows}TokenGS&0.122&88.7&0.031&97.3&0.106&91.4&0.083&90.8&0.162&82.4&1.252&46.6&0.244&84.3&0.128&86.4\\
\midrule
\rowcolor{motionRows}UFO&0.144&82.1&0.053&95.7&0.089&89.4&0.081&88.3&0.158&74.8&0.513&42.6&0.252&62.2&0.198&70.0\\
\rowcolor{motionRows}DGGT&0.143&78.9&0.049&93.5&0.061&87.5&0.123&80.3&0.202&73.1&\best{0.411}&52.3&0.269&68.7&0.172&69.8\\
\rowcolor{motionRows}MoVieS&0.125&87.3&0.035&97.6&0.081&91.4&0.096&89.9&0.210&79.3&\second{0.425}&49.0&0.224&72.0&0.142&84.0\\
\rowcolor{motionRows}Trace Anything&0.168&54.5&0.110&77.7&0.208&52.4&0.145&72.9&0.226&61.3&0.498&29.7&0.343&46.2&0.199&55.7\\
\midrule
\rowcolor{explicitRows}Pi3X + Flow&\best{0.098}&78.2&0.021&93.0&0.048&84.2&0.093&86.2&0.145&81.1&0.839&43.2&\second{0.143}&74.1&0.112&79.2\\
\rowcolor{explicitRows}VGGT-$\Omega$512 + Flow&0.122&78.7&\best{0.019}&94.3&0.057&83.7&0.095&85.7&0.131&\second{86.5}&0.527&57.4&0.179&73.8&\best{0.105}&83.7\\
\rowcolor{explicitRows}VGGT-$\Omega$416 + Flow&0.119&79.7&0.026&92.4&0.060&83.1&0.085&87.7&0.173&80.2&0.649&40.2&0.165&70.7&0.109&83.6\\
\rowcolor{explicitRows}DA3 + Flow&0.112&78.4&0.021&93.2&0.074&81.8&0.090&85.8&0.154&78.0&0.644&37.9&0.173&68.7&0.113&80.5\\
\rowcolor{explicitRows}4RC + Trajectory&0.115&78.0&0.026&90.1&0.050&85.1&0.069&89.3&0.140&81.3&0.474&42.3&0.203&62.3&0.148&69.1\\
\rowcolor{explicitRows}Point4D + Trajectory&0.123&73.7&0.043&87.9&0.066&76.6&0.069&86.3&0.159&76.3&0.524&46.9&0.271&56.0&0.116&77.7\\
\midrule
\rowcolor{geoliRows}GBF (Pi3X)&\second{0.102}&\best{91.1}&0.023&98.0&\second{0.047}&\best{96.5}&\best{0.059}&93.5&\second{0.130}&86.0&0.680&58.6&\best{0.124}&\best{88.8}&0.109&89.7\\
\rowcolor{geoliRows}GBF (VGGT-$\Omega$512)&0.113&\second{90.6}&\best{0.019}&\best{98.7}&0.060&94.9&0.070&93.8&\best{0.122}&\best{91.1}&0.432&\best{74.0}&0.155&\best{88.8}&\second{0.106}&\best{91.9}\\
\rowcolor{geoliRows}GBF (VGGT-$\Omega$416)&0.120&90.4&0.025&98.1&0.060&95.3&0.086&92.8&0.187&85.6&0.446&54.8&0.153&\second{86.6}&0.111&\second{90.9}\\
\rowcolor{geoliRows}GBF (DA3)&0.119&88.1&\second{0.020}&\second{98.4}&0.062&95.1&0.068&92.6&0.152&82.2&0.474&55.9&0.163&84.5&0.122&87.7\\
\rowcolor{geoliRows}GBF (4RC)&0.115&89.3&0.026&97.7&\best{0.045}&\second{96.4}&0.072&\second{94.1}&0.170&83.4&0.572&52.8&0.209&77.4&0.162&82.5\\
\rowcolor{geoliRows}GBF (Point4D)&0.119&90.0&0.035&96.7&0.049&96.0&\second{0.062}&\best{94.4}&0.164&83.9&0.457&\second{61.6}&0.257&79.8&0.122&89.2\\
\bottomrule\end{tabular}
\end{minipage}\par\medskip

\par\medskip\noindent\begin{minipage}{\linewidth}\centering
\tabcap{app:t:oraclecloud}{Point-cloud reconstruction with known target cameras}{CD and PE follow Sec.~\ref{app:sec:scores}; method groups, colors, rank markers, and Sintel$^\ast$ follow Table~\ref{app:t:oracledepth}.}
\fontsize{6.5}{8}\selectfont
\setlength{\tabcolsep}{1.1pt}\renewcommand{\arraystretch}{1.16}
\setlength{\metriccolwidth}{\dimexpr(\linewidth-.205\linewidth-32\tabcolsep)/16\relax}
\begin{tabular}{@{}p{.205\linewidth}*{16}{>{\centering\arraybackslash}p{\metriccolwidth}}@{}}\toprule
&\multicolumn{6}{c}{Static scenes}&\multicolumn{10}{c}{Dynamic scenes}\\
\cmidrule(lr){2-7}\cmidrule(lr){8-17}
&\multicolumn{2}{c}{ETH3D}&\multicolumn{2}{c}{NRGBD}&\multicolumn{2}{c}{ScanNet++}&\multicolumn{2}{c}{BONN-D}&\multicolumn{2}{c}{TUM-D}&\multicolumn{2}{c}{Sintel$^\ast$}&\multicolumn{2}{c}{StaDy4D-D}&\multicolumn{2}{c}{DyCheck}\\
\cmidrule(lr){2-3}\cmidrule(lr){4-5}\cmidrule(lr){6-7}\cmidrule(lr){8-9}\cmidrule(lr){10-11}\cmidrule(lr){12-13}\cmidrule(lr){14-15}\cmidrule(lr){16-17}
Method&CD$\downarrow$&PE$\downarrow$&CD$\downarrow$&PE$\downarrow$&CD$\downarrow$&PE$\downarrow$&CD$\downarrow$&PE$\downarrow$&CD$\downarrow$&PE$\downarrow$&CD$\downarrow$&PE$\downarrow$&CD$\downarrow$&PE$\downarrow$&CD$\downarrow$&PE$\downarrow$\\\midrule
\rowcolor{gaussianRows}C4G&0.129&0.721&0.070&0.373&0.189&0.702&0.081&0.444&0.260&0.786&1.464&5.390&5.796&17.523&0.060&0.219\\
\rowcolor{gaussianRows}TokenGS&\second{0.057}&0.287&0.023&0.095&0.066&0.228&0.054&0.183&0.214&0.497&1.255&4.425&2.337&8.560&0.038&0.117\\
\midrule
\rowcolor{motionRows}UFO&0.085&0.330&0.041&0.170&0.070&0.242&0.049&0.191&0.255&0.592&1.326&3.400&7.050&16.619&0.061&0.619\\
\rowcolor{motionRows}DGGT&0.083&0.315&0.039&0.119&0.038&0.135&0.078&0.259&0.218&0.560&0.756&2.743&3.639&14.427&0.058&0.141\\
\rowcolor{motionRows}MoVieS&0.075&0.289&0.032&0.107&0.068&0.216&0.067&0.210&0.249&0.612&0.973&4.081&4.983&13.660&0.044&0.117\\
\rowcolor{motionRows}Trace Anything&0.157&0.448&0.106&0.310&0.195&0.511&0.118&0.335&0.275&0.776&1.404&3.683&7.085&19.764&0.079&0.202\\
\midrule
\rowcolor{explicitRows}Pi3X + Flow&0.059&\second{0.236}&0.018&0.067&0.036&0.127&0.057&0.191&0.186&0.440&1.196&3.737&\second{2.059}&\second{7.548}&0.035&0.094\\
\rowcolor{explicitRows}VGGT-$\Omega$512 + Flow&0.067&0.274&\second{0.013}&\second{0.050}&0.039&0.141&0.064&0.217&\best{0.119}&\second{0.312}&0.837&2.348&2.338&8.500&\second{0.032}&\best{0.081}\\
\rowcolor{explicitRows}VGGT-$\Omega$416 + Flow&0.068&0.257&0.021&0.075&0.043&0.154&0.055&0.198&0.182&0.464&1.047&3.224&3.831&11.242&\best{0.030}&0.089\\
\rowcolor{explicitRows}DA3 + Flow&0.067&0.254&0.021&0.059&0.056&0.180&0.060&0.212&0.206&0.457&1.183&3.491&4.406&12.581&0.038&0.098\\
\rowcolor{explicitRows}4RC + Trajectory&0.066&0.271&0.025&0.072&0.036&\second{0.114}&0.048&0.173&0.192&0.485&1.336&3.478&6.284&17.015&0.054&0.126\\
\rowcolor{explicitRows}Point4D + Trajectory&0.073&0.256&0.045&0.132&0.043&0.171&0.045&0.160&0.236&0.465&0.774&2.246&4.382&12.689&0.035&0.092\\
\midrule
\rowcolor{geoliRows}GBF (Pi3X)&\best{0.054}&\best{0.235}&0.018&0.076&0.028&0.130&\best{0.039}&\best{0.142}&\second{0.178}&0.424&1.119&3.380&\best{1.955}&\best{7.192}&0.034&0.098\\
\rowcolor{geoliRows}GBF (VGGT-$\Omega$512)&0.061&0.268&\best{0.012}&\best{0.048}&0.033&0.148&0.048&0.183&\best{0.119}&\best{0.290}&\second{0.699}&\best{2.142}&2.227&7.890&\best{0.030}&\second{0.082}\\
\rowcolor{geoliRows}GBF (VGGT-$\Omega$416)&0.068&0.291&0.021&0.079&0.037&0.158&0.053&0.192&0.198&0.502&0.960&3.052&3.692&10.293&\best{0.030}&0.094\\
\rowcolor{geoliRows}GBF (DA3)&0.066&0.257&0.020&0.067&0.037&0.156&\second{0.044}&0.173&0.207&0.474&1.079&3.357&4.333&11.971&0.039&0.109\\
\rowcolor{geoliRows}GBF (4RC)&0.066&0.295&0.025&0.076&\second{0.027}&\best{0.112}&0.047&0.182&0.237&0.606&1.143&3.980&6.362&16.336&0.052&0.150\\
\rowcolor{geoliRows}GBF (Point4D)&0.067&0.246&0.042&0.116&\best{0.025}&0.134&\best{0.039}&\second{0.147}&0.269&0.507&\best{0.689}&\second{2.231}&4.249&12.807&0.036&0.103\\
\bottomrule\end{tabular}
\end{minipage}\par\medskip

\begin{figure}[tbp]
\centering
\includegraphics[width=\linewidth]{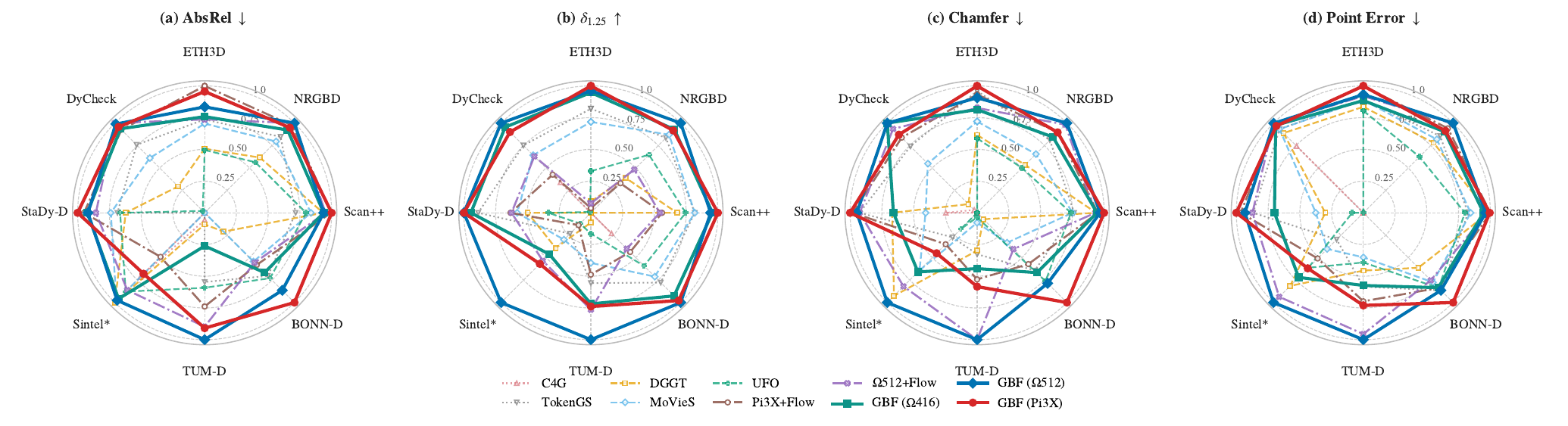}
\figcap{app:f:radar-gt}{Multi-dataset radar comparison under known target cameras}{Normalized per-dataset scores across all eight benchmarks using linear range normalization $(v - v_{\mathrm{worst}})/(v_{\mathrm{best}} - v_{\mathrm{worst}}) \in [0,1]$, where Scan++ denotes ScanNet++ and StaDy-D denotes StaDy4D-D; larger radius indicates better relative performance.}
\end{figure}

\subsection{VGGT-$\Omega$512 Versus VGGT-$\Omega$416 Under Fitted Cameras}\label{app:sec:omega-compare}
In the official VGGT-$\Omega$ release, \texttt{VGGT-Omega-1B-512} is the original pretrained checkpoint. The authors subsequently released the reproduction checkpoint \texttt{VGGT-Omega-1B-416-\allowbreak Reproduction}, trained on data re-checked for overlap with the evaluation benchmarks; this checkpoint also uses a different training configuration, including a fixed $416\times 416$ pixel budget and no self-supervised stage. To assess GBF on the official reproduction checkpoint, we additionally evaluate GBF with VGGT-$\Omega$416 alongside all baselines. Table~\ref{app:t:omega-cmp} compares both checkpoints across all eight datasets under the main-paper fitted-camera protocol, and Fig.~\ref{app:f:radar-fitted} presents the full 1$\times$4 radar comparison.

\begin{table}[tbp]
\centering
\tabcap{app:t:omega-cmp}{Fitted-camera comparison of VGGT-$\Omega$512 and VGGT-$\Omega$416 across eight datasets}{Evaluated under the main-paper fitted-camera protocol from Tables~2 and~3; $\D$ is in percent and bold marks the stronger checkpoint per metric.}
\fontsize{7.0}{8.5}\selectfont
\setlength{\tabcolsep}{1.6pt}\renewcommand{\arraystretch}{1.16}
\begin{tabular*}{\linewidth}{@{\extracolsep{\fill}}lcccccccc@{}}\toprule
Method / Metric & ETH3D & NRGBD & ScanNet++ & BONN-D & TUM-D & Sintel & StaDy4D-D & DyCheck\\\midrule
\multicolumn{9}{l}{\emph{Depth estimation: AbsRel $\downarrow$ / $\D$ (\%) $\uparrow$}}\\
GBF (VGGT-$\Omega$416) & 0.100 / \textbf{93.0} & 0.028 / 97.5 & \textbf{0.122} / \textbf{86.2} & 0.094 / 91.4 & 0.217 / 83.4 & 0.388 / 68.9 & \textbf{0.143} / 88.0 & 0.140 / 87.5\\
\rowcolor{geoliRows}GBF (VGGT-$\Omega$512) & \textbf{0.093} / 92.9 & \textbf{0.027} / \textbf{97.7} & 0.126 / 85.5 & \textbf{0.075} / \textbf{93.3} & \textbf{0.129} / \textbf{89.2} & \textbf{0.344} / \textbf{82.5} & \textbf{0.143} / \textbf{90.1} & \textbf{0.136} / \textbf{88.5}\\
\midrule
\multicolumn{9}{l}{\emph{Point-cloud reconstruction: CD $\downarrow$ / PE $\downarrow$}}\\
GBF (VGGT-$\Omega$416) & 0.068 / 0.324 & 0.025 / 0.109 & \textbf{0.084} / 0.427 & 0.057 / 0.250 & 0.225 / 0.629 & 0.860 / 4.183 & 3.796 / 9.816 & 0.034 / 0.140\\
\rowcolor{geoliRows}GBF (VGGT-$\Omega$512) & \textbf{0.065} / \textbf{0.307} & \textbf{0.017} / \textbf{0.083} & 0.085 / \textbf{0.426} & \textbf{0.047} / \textbf{0.224} & \textbf{0.124} / \textbf{0.376} & \textbf{0.621} / \textbf{3.869} & \textbf{2.254} / \textbf{7.477} & \textbf{0.033} / \textbf{0.131}\\
\bottomrule\end{tabular*}
\end{table}

\begin{figure}[tbp]
\centering
\includegraphics[width=\linewidth]{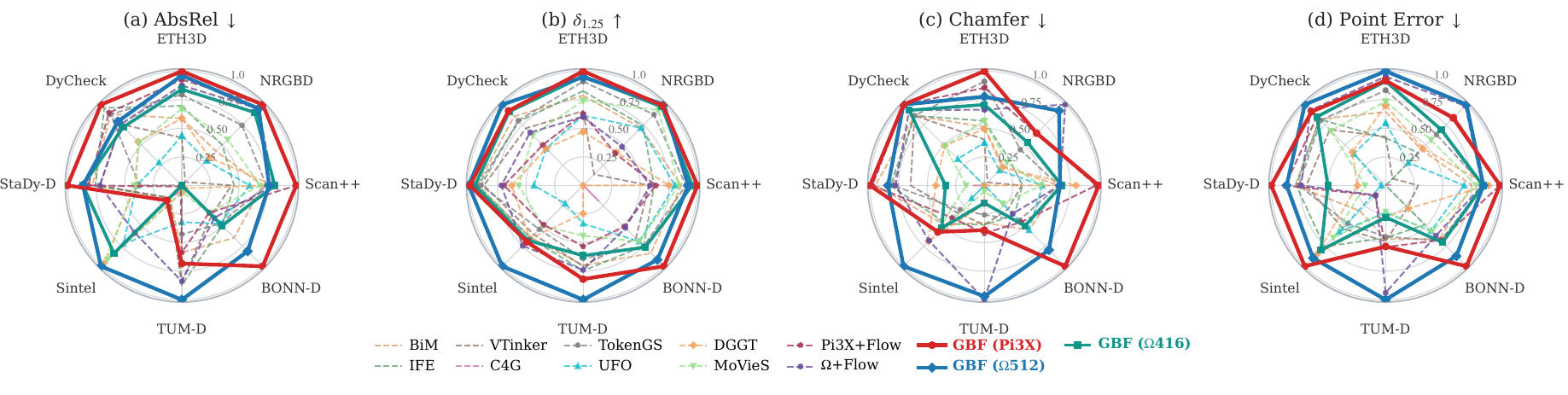}
\figcap{app:f:radar-fitted}{Multi-dataset radar comparison under fitted cameras}{Per-dataset scores under the main-paper protocol, linearly rescaled across the plotted methods as $(v - v_{\mathrm{worst}})/(v_{\mathrm{best}} - v_{\mathrm{worst}}) \in [0,1]$ on each axis, where $v_{\mathrm{best}}$ is the minimum for AbsRel, CD, and PE and the maximum for $\D$.}
\end{figure}

These results show that GBF remains effective on the official reproduction checkpoint, with gains that vary across datasets and metrics. Under known target cameras, GBF (VGGT-$\Omega$416) consistently improves over its paired VGGT-$\Omega$416 + Flow baseline in $\D$ across all eight benchmarks---including $+10.7$\,pp on ETH3D, $+12.2$\,pp on ScanNet++, $+14.6$\,pp on Sintel$^\ast$, and $+15.9$\,pp on StaDy4D-D---while matching or improving CD on seven of eight datasets. Under fitted cameras, it likewise outperforms VGGT-$\Omega$416 linear token interpolation across every dataset and metric in Tables~\ref{app:t:fdepth} and~\ref{app:t:fcloud} while remaining broadly competitive with external baselines.

\subsection{Specified Viewpoint Control at Unobserved Cameras}\label{app:sec:novel-view}
Geometry-guided token reorganization, together with camera-aligned training, enables GBF to predict geometry conditioned on the supplied camera prior. While the main paper supplies trajectory-fitted priors to reconstruct the withheld monocular view, we evaluate specified-viewpoint reconstruction across five GBF backbones---Pi3X, the overlap-checked VGGT-$\Omega$416 checkpoint from Sec.~\ref{app:sec:omega-compare}, DA3, Point4D, and 4RC---using their existing 20K checkpoints without additional training or multi-view fine-tuning. Below, we evaluate this capability qualitatively via virtual orbital queries and quantitatively across 11 static and dynamic novel-view geometry benchmarks.

\lead{Decoupling query time and viewpoint} Figure~\ref{app:f:time-view} illustrates independent control over time and viewpoint on a KITTI evaluation window using GBF (Pi3X) given six monocular left-camera observations spanning $0.0$--$4.0$\,s. At three intermediate timestamps relative to the earliest observation, $t = 1.8\,\mathrm{s}$, $2.0\,\mathrm{s}$, and $2.2\,\mathrm{s}$, we query three virtual cameras along an orbital arc at $-10^\circ$, $0^\circ$, and $+10^\circ$ around the central view. Moving vertically down each column reveals smooth object motion of the rider across time from a fixed viewpoint, while moving horizontally across each row captures coherent viewpoint shifts of the scene at the exact same instant, demonstrating independent time--viewpoint control.

\begin{figure}[tbp]
\centering
\pic{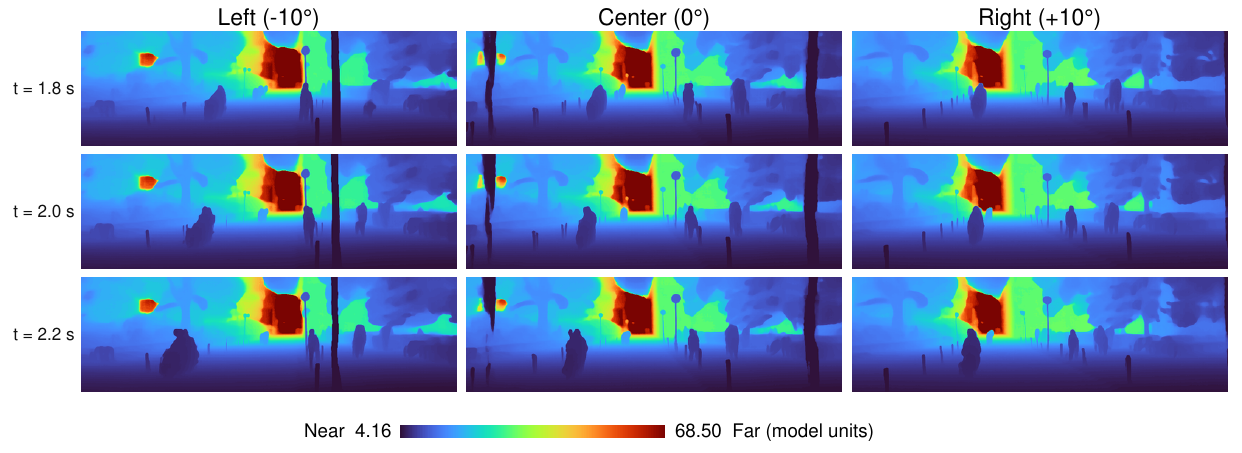}{.90}{.225}
\figcap{app:f:time-view}{Decoupled query time and specified camera prior on a KITTI window}{Predicted depth on a shared color scale across three intermediate timestamps along rows and three orbital camera offsets along columns from six left-camera observations.}
\end{figure}

\lead{Multi-dataset novel-view geometry benchmark} To evaluate specified-viewpoint geometry systematically across backbones, we benchmark all five GBF models across six static datasets against seven baselines---spanning Gaussian splatting, continuous motion, and dedicated static novel-view models RnG~\hyperlink{bib-rng}{[S7]} and MoAI~\hyperlink{bib-moai}{[S8]}---and across five dynamic datasets against five baselines under the per-metric common-target protocol in Secs.~\ref{app:sec:eval-sampling} and~\ref{app:sec:output-recipes}. All methods receive sparse observed RGB frames and known target camera parameters, with target RGB and target GT depth strictly withheld.

Under novel-view shifts, different methods exhibit large differences in valid depth coverage, ranging from 36.5\% to 100\% on DTU and from 55.5\% to 100\% on SceneHub4D. Metrics evaluated solely over each method's valid predicted pixels, such as AbsRel and PE, therefore compare different spatial regions across methods: sparse predictors that output depth only on easy, high-confidence regions can appear artificially accurate, whereas dense predictors that reconstruct harder disoccluded regions are penalized. For a fair comparison that accounts for both geometric accuracy and completeness, we report $\D$, which is computed over the full valid GT reference mask and penalizes uncovered pixels, together with bidirectional Chamfer Distance, which combines accuracy and completion over the full target surface.

\begin{table}[tbp]
\centering
\tabcap{app:t:nvs-static}{Specified novel-view geometry on six static benchmarks across five GBF backbones}{All methods receive sparse observed RGB frames and known target camera intrinsics and extrinsics without target RGB; all five GBF models use their existing 20K checkpoints without multi-view fine-tuning. Under per-metric common-target intersection (Sec.~\ref{app:sec:eval-sampling}), $\D$ covers 428 windows / 1,550 targets and CD covers 395 windows / 1,360 targets. $\D$ is in percent and CD is in each dataset's native GT units; bold and underline mark best and second-best values per column based on full-precision scores.}
\fontsize{7.0}{8.6}\selectfont
\setlength{\tabcolsep}{1.6pt}\renewcommand{\arraystretch}{1.14}
\begin{tabular}{@{}p{.19\linewidth}*{12}{>{\centering\arraybackslash}p{\dimexpr(.81\linewidth-24\tabcolsep)/12\relax}}@{}}\toprule
&\multicolumn{2}{c}{ScanNet++}&\multicolumn{2}{c}{DTU}&\multicolumn{2}{c}{ETH3D}&\multicolumn{2}{c}{7-Scenes}&\multicolumn{2}{c}{BundleFusion}&\multicolumn{2}{c}{NRGBD}\\
\cmidrule(lr){2-3}\cmidrule(lr){4-5}\cmidrule(lr){6-7}\cmidrule(lr){8-9}\cmidrule(lr){10-11}\cmidrule(lr){12-13}
Method&$\D\!\uparrow$&CD$\downarrow$&$\D\!\uparrow$&CD$\downarrow$&$\D\!\uparrow$&CD$\downarrow$&$\D\!\uparrow$&CD$\downarrow$&$\D\!\uparrow$&CD$\downarrow$&$\D\!\uparrow$&CD$\downarrow$\\\midrule
\rowcolor{gaussianRows}C4G&56.7&0.228&77.6&0.156&62.0&0.755&82.7&0.093&84.3&0.086&83.9&0.138\\
\rowcolor{gaussianRows}TokenGS&59.2&0.208&85.7&0.122&66.2&0.565&82.4&0.094&76.7&0.103&77.9&0.163\\
\rowcolor{gaussianRows}DA3-GS&50.1&0.352&55.4&0.251&61.2&1.177&76.5&0.117&74.3&0.145&88.2&0.147\\
\midrule
\rowcolor{motionRows}DGGT&83.1&0.056&32.8&0.242&89.5&0.234&93.3&0.035&82.3&0.041&96.2&0.032\\
\rowcolor{motionRows}MoVieS&82.9&0.092&87.2&0.102&90.1&0.300&93.1&0.055&88.6&0.042&98.0&0.034\\
\midrule
\rowcolor{nvsRows}RnG&37.9&0.313&90.2&0.132&35.8&1.016&60.0&0.144&56.1&0.143&63.2&0.241\\
\rowcolor{nvsRows}MoAI&75.0&0.113&96.8&0.076&66.2&0.461&86.5&0.061&89.8&0.054&89.4&0.089\\
\midrule
\rowcolor{geoliRows}GBF (Pi3X)&\best{93.3}&\best{0.043}&\best{98.2}&\best{0.068}&\second{96.1}&0.248&94.9&0.036&\best{96.9}&\best{0.023}&98.0&\best{0.020}\\
\rowcolor{geoliRows}GBF (VGGT-$\Omega$416)&90.7&0.052&97.3&\second{0.075}&\best{96.2}&\best{0.153}&95.4&0.035&96.3&0.030&\second{98.1}&0.022\\
\rowcolor{geoliRows}GBF (DA3)&88.8&0.073&\second{98.0}&0.081&93.9&0.202&\second{95.4}&0.037&\second{96.6}&0.032&97.2&0.031\\
\rowcolor{geoliRows}GBF (Point4D)&90.8&0.047&97.5&0.104&92.1&0.211&\best{95.7}&\best{0.031}&96.4&\second{0.025}&96.5&0.045\\
\rowcolor{geoliRows}GBF (4RC)&\second{92.2}&\second{0.045}&95.4&0.095&93.9&\second{0.165}&95.0&\second{0.031}&96.0&0.028&\best{98.3}&\second{0.021}\\
\bottomrule\end{tabular}
\end{table}

\begin{table}[tbp]
\centering
\tabcap{app:t:nvs-dynamic}{Specified novel-view geometry on five dynamic benchmarks across five GBF backbones}{All methods receive four bracketing observed RGB frames and known target cameras at withheld intermediate timestamps without target RGB; all five GBF models use their existing 20K checkpoints without multi-view fine-tuning. Under per-metric common-target intersection (Sec.~\ref{app:sec:eval-sampling}), $\D$ covers 709 windows / 3,798 targets and CD covers 703 windows / 3,747 targets. ParDom denotes ParallelDomain-4D~\hyperlink{bib-gcd}{[S3]}; formatting follows Table~\ref{app:t:nvs-static}.}
\fontsize{7.1}{8.7}\selectfont
\setlength{\tabcolsep}{1.8pt}\renewcommand{\arraystretch}{1.14}
\begin{tabular}{@{}p{.19\linewidth}*{10}{>{\centering\arraybackslash}p{\dimexpr(.81\linewidth-20\tabcolsep)/10\relax}}@{}}\toprule
&\multicolumn{2}{c}{Syn4D}&\multicolumn{2}{c}{ParDom}&\multicolumn{2}{c}{OSN}&\multicolumn{2}{c}{LBM}&\multicolumn{2}{c}{SceneHub4D}\\
\cmidrule(lr){2-3}\cmidrule(lr){4-5}\cmidrule(lr){6-7}\cmidrule(lr){8-9}\cmidrule(lr){10-11}
Method&$\D\!\uparrow$&CD$\downarrow$&$\D\!\uparrow$&CD$\downarrow$&$\D\!\uparrow$&CD$\downarrow$&$\D\!\uparrow$&CD$\downarrow$&$\D\!\uparrow$&CD$\downarrow$\\\midrule
\rowcolor{gaussianRows}C4G&65.7&0.453&39.1&16.327&53.0&0.327&61.7&\best{0.084}&29.5&0.526\\
\rowcolor{gaussianRows}TokenGS&63.1&0.524&78.2&13.338&83.3&0.168&64.4&0.106&22.5&0.432\\
\rowcolor{gaussianRows}DA3-GS&37.7&0.710&19.5&15.106&42.6&0.556&21.3&0.126&36.2&0.508\\
\midrule
\rowcolor{motionRows}DGGT&59.8&0.499&82.0&\second{11.763}&81.0&0.090&47.8&0.109&51.2&0.289\\
\rowcolor{motionRows}MoVieS&62.6&0.462&85.4&14.598&81.1&0.128&71.8&0.094&37.7&0.405\\
\midrule
\rowcolor{geoliRows}GBF (Pi3X)&68.7&0.435&\best{92.0}&13.117&\second{94.7}&0.063&\best{80.9}&0.106&51.2&0.316\\
\rowcolor{geoliRows}GBF (VGGT-$\Omega$416)&\best{77.2}&\best{0.213}&\second{89.1}&14.921&94.4&\second{0.059}&75.1&\second{0.093}&\best{61.5}&\best{0.262}\\
\rowcolor{geoliRows}GBF (DA3)&\second{70.2}&0.318&86.7&\best{11.554}&93.9&0.073&\second{79.5}&0.112&\second{58.4}&\second{0.282}\\
\rowcolor{geoliRows}GBF (Point4D)&65.6&0.329&88.1&13.822&\best{95.5}&\best{0.052}&75.8&0.109&56.9&0.295\\
\rowcolor{geoliRows}GBF (4RC)&67.1&\second{0.270}&77.1&13.121&94.1&0.076&65.0&0.111&57.2&0.290\\
\bottomrule\end{tabular}
\end{table}

\begin{figure}[tbp]
\centering
\includegraphics[width=\linewidth]{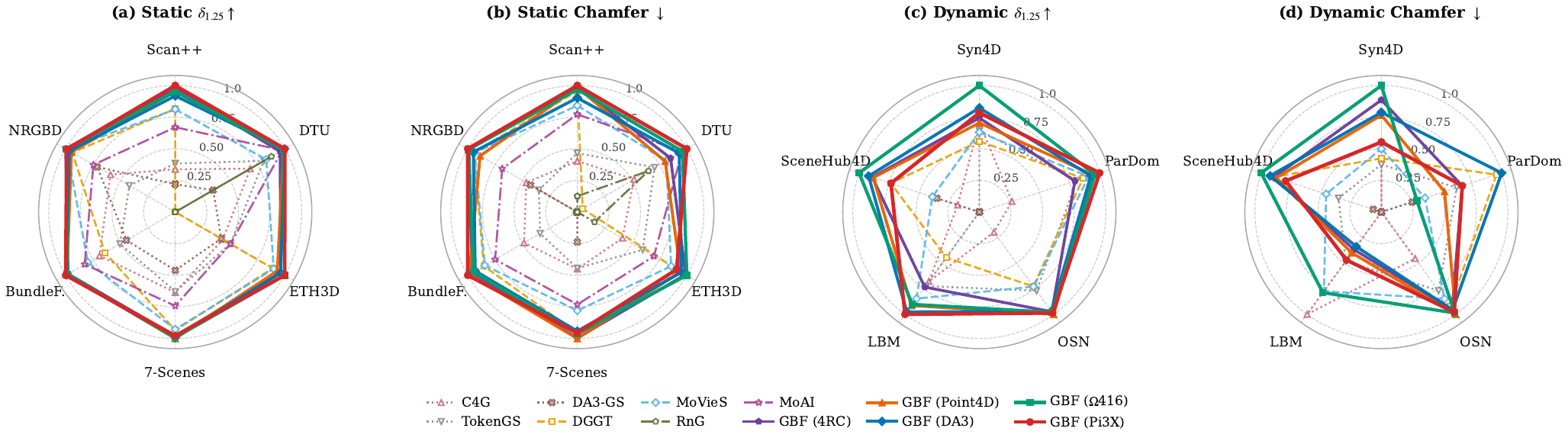}
\figcap{app:f:radar-nvs}{Multi-dataset novel-view geometry radar comparison across five GBF backbones and external baselines}{Normalized per-dataset scores from Tables~\ref{app:t:nvs-static} and~\ref{app:t:nvs-dynamic} using $(v - v_{\mathrm{worst}})/(v_{\mathrm{best}} - v_{\mathrm{worst}}) \in [0,1]$; BundleF.\ denotes BundleFusion and ParDom denotes ParallelDomain-4D. RnG and MoAI are evaluated on the six static benchmarks in panels (a)--(b). Solid curves denote the five GBF backbones; larger radius indicates better relative performance.}
\end{figure}

Tables~\ref{app:t:nvs-static}--\ref{app:t:nvs-dynamic} and Fig.~\ref{app:f:radar-nvs} show that zero-shot specified-viewpoint geometry is a broad, backbone-agnostic strength of GBF rather than a property tied to a single architecture. Across all 22 dataset--metric columns in Tables~\ref{app:t:nvs-static}--\ref{app:t:nvs-dynamic}, GBF models win 21 of 22 first places, sweeping all six static $\D$, all six static CD, all five dynamic $\D$, and four of five dynamic CD benchmarks, with only LBM CD led by C4G at 0.084 versus 0.093 for GBF (VGGT-$\Omega$416). All five GBF backbones achieve 100\% dense depth coverage on the evaluated targets, and Fig.~\ref{app:f:radar-nvs} illustrates their strong overall performance across both static and dynamic benchmarks. Moreover, all five backbones exhibit complementary strengths and every variant claims at least one top rank: GBF (Pi3X) earns nine first places across ScanNet++, DTU, BundleFusion, NRGBD CD, ParDom $\D$, and LBM $\D$; GBF (VGGT-$\Omega$416) earns six first places by sweeping ETH3D, Syn4D, and SceneHub4D in both $\D$ and CD; GBF (Point4D) earns four first places by sweeping 7-Scenes and OSN in both metrics; GBF (DA3) leads ParDom CD at 11.554; and GBF (4RC) leads NRGBD $\D$ at 98.3\%. Because all five models achieve these results zero-shot without multi-view adaptation, dedicated multi-view fine-tuning represents a promising direction for further gains.

\subsection{Supplementary Videos: AnyTime Prediction and AnyView Control}\label{app:sec:dense-videos}
To illustrate both dense arbitrary-time prediction and specified-viewpoint control beyond static snapshots, we provide six rendered depth videos generated by GBF (Pi3X) in the \texttt{Video/} directory in the ancillary files accompanying this paper, summarized in Table~\ref{app:t:videos}. In each video, the top row displays the sparse input RGB observations above a scene-time timeline, while the lower panel shows predicted depth on a shared color scale. Sequence \texttt{V01} showcases dense arbitrary-time depth prediction along a driving scene. Sequences \texttt{V02}--\texttt{V06} directly demonstrate GBF's camera viewpoint control capability: at a chosen intermediate timestamp, scene time is held fixed while we query novel target cameras along a smooth trajectory before returning to the starting pose and resuming temporal playback. Because every novel view is decoded directly from the same sparse observations and fixed query time by supplying the target camera prior, these sequences show independent arbitrary-time prediction and specified-viewpoint camera control within a single model.

\begin{table}[htbp]
\centering
\tabcap{app:t:videos}{Supplementary depth videos in the \texttt{Video/} directory}{All six sequences are generated by GBF (Pi3X) from sparse RGB observations. V01 illustrates dense temporal prediction; V02--V06 demonstrate camera viewpoint control at fixed intermediate timestamps interleaved with temporal playback.}
\footnotesize
\setlength{\tabcolsep}{6pt}\renewcommand{\arraystretch}{1.22}
\begin{tabular}{@{}l >{\raggedright\arraybackslash}p{.36\linewidth} >{\raggedright\arraybackslash}p{.55\linewidth}@{}}\toprule
ID & Title and file in \texttt{Video/} & Scene content\\\midrule
\texttt{V01} & Driving Past Roadside Trees\newline{\scriptsize\texttt{Driving\_Past\_Roadside\_Trees.mp4}} & Roadside driving sequence with dense intermediate depth prediction between sparse observations.\\[3pt]
\texttt{V02} & Moving Around an Indoor Desk\newline{\scriptsize\texttt{Moving\_Around\_an\_Indoor\_Desk.mp4}} & Indoor desk with a foreground teddy bear; fixed-time viewpoint sweep highlighting static parallax and camera control.\\[3pt]
\texttt{V03} & Balloon in Motion\newline{\scriptsize\texttt{Balloon\_in\_Motion.mp4}} & Person and balloon moving indoors; fixed-time camera viewpoint control during motion before resuming playback.\\[3pt]
\texttt{V04} & View Through a Doorway\newline{\scriptsize\texttt{View\_Through\_a\_Doorway.mp4}} & Outdoor traffic viewed through a doorway; fixed-time novel-view sweep during vehicle motion.\\[3pt]
\texttt{V05} & Moving Objects from Above\newline{\scriptsize\texttt{Moving\_Objects\_from\_Above.mp4}} & Multiple objects moving on a surface in MOVi-D 453; temporal prediction interleaved with fixed-time viewpoint control.\\[3pt]
\texttt{V06} & Tumbling Object\newline{\scriptsize\texttt{Tumbling\_Object.mp4}} & Rotating object in MOVi-D 845; fixed-time camera viewpoint sweep before resuming temporal playback.\\
\bottomrule\end{tabular}
\end{table}

\section{Backbone Interfaces, Training, and Efficiency}\label{app:sec:impl}
\subsection{Backbone Interfaces and Token Reorganization}\label{app:sec:impl-arch}
Given sparse observations bracketing a query timestamp $\tau$, GBF predicts the complete spatial token grid and backbone-specific special tokens expected at extraction layer~$\ell$ (Table~\ref{app:t:config}), then decodes them through the remaining backbone layers.

\lead{Reorganizing observed tokens} For each observed frame~$i$, the backbone estimates a depth map $D_i$ and camera $C_i=(T_i,K_i)$ with camera-to-world pose $T_i$ and intrinsics $K_i$. To project a patch token onto the target prior view $\bar C_j=(\bar T_j,\bar K_j)$, we sample its image patch on a $4\times 4$ sub-grid. All 16 samples inherit the source patch token while reading per-pixel depth $D_i(u)$. Let $(R_{ji}, t_{ji})$ denote the relative rotation and translation extracted from $\bar T_j^{-1}T_i$. A sample at homogeneous pixel $\tilde u=(u_x,u_y,1)^\top$ maps to target-camera 3D coordinates $X_j$ and image coordinates $u_j$ via
\[
 X_j=R_{ji}\bigl(D_i(u)K_i^{-1}\tilde u\bigr)+t_{ji},
 \qquad u_j=\pi(\bar K_j X_j),
\]
where $\pi$ denotes perspective division by the third coordinate. Samples from one source patch may therefore land across multiple target patches. Within each source frame, a projected sample~$s$ splats onto its four neighboring cells on a $4H_p\times 4W_p$ fine grid with bilinear weights $b_{sg}$. Let $c_s$ denote sample confidence: for Pi3X, VGGT-$\Omega$, DA3, and 4RC, $c_s$ is the backbone's native per-pixel depth/point confidence output clamped to positive values, whereas Point4D provides no learned depth confidence to this branch and sets $c_s=1$. With $z_s$ denoting projected depth and $z_g$ the nearest valid depth at fine cell~$g$, features are pooled as
\[
 w_{sg}=b_{sg}c_s\,\mathbf 1[z_s\leq 1.02 z_g]\exp\!\left(-\frac{z_s-z_g}{0.01 z_g}\right),\qquad
 f_g=\frac{\sum_s w_{sg} f_s}{\sum_s w_{sg}}.
\]
Empty fine cells are masked. Two successive $2\times 2$ patch-merging stages restore the native $H_p\times W_p$ grid. Each stage concatenates the four neighboring features, projects them from $4d$ to $d$ channels, and rescales the linear contribution by $4/m$, where $m\in\{1,\dots,4\}$ is the number of valid child cells; empty groups remain masked. A depth-gated two-layer $3\times 3$ CNN with GELU activation refines the merged grid via a residual branch initialized with gain 0.01, where each merged patch takes the mean pooled depth of its valid fine cells and a $3\times 3$ neighbor contributes only if valid and within 5\% of the center depth. Each observed frame preserves its own reorganized grid and source timestamp, and retains its original special tokens unchanged.

\lead{Target token predictor} Each query timestamp is initialized with learnable tokens matching the backbone's spatial grid and special tokens. Eight observation-reading Transformer blocks allow each target to cross-attend to its reorganized observations, with target tokens forming queries and concatenated observation-plus-target tokens forming keys and values (main-paper Eq.~(4)). Spatiotemporal RoPE encodes the window-normalized timestamp $(t-t_1)/(t_N-t_1)$ and 2D grid coordinates into the attention queries and keys. Within each 64-channel head, 16 channels encode time and 24 each encode the grid row and column. A separate time embedding conditions the attention and feed-forward updates through AdaLN, combining Fourier features with the window-normalized query time $(\tau-t_1)/(t_N-t_1)$, the bracketing interval length, and the query's interval-relative phase $(\tau-t_a)/(t_b-t_a)$ and distances to its bracketing endpoints. Two subsequent joint-refinement blocks perform full self-attention across all jointly queried targets before passing predicted and observed tokens into the remaining backbone layers. Predictor width matches the backbone interface: 1,024 channels with 16 heads for Pi3X and VGGT-$\Omega$, and 1,536 channels with 24 heads for DA3, 4RC, and Point4D, all with $4\times$ feed-forward expansion.

\begin{table}[htbp]
\centering
\tabcap{app:t:config}{Backbone interfaces and training configurations}{Trainable parameters include the predictor and learnable reorganization modules; $\lambda$ is the attention-loss weight in Sec.~\ref{app:sec:training}. VGGT-$\Omega$416 and VGGT-$\Omega$512 share the listed interface. Main-paper DA3 is instantiated as DA3 Giant, and $\lambda$ scales $\mathcal L_{\mathrm{attn}}$ to each backbone's feature-MSE magnitude.}
\footnotesize\renewcommand{\arraystretch}{1.06}\begin{tabular*}{.92\linewidth}{@{\extracolsep{\fill}}llcccc@{}}\toprule
Backbone & Extraction point & \shortstack{Special\\tokens} & Updates & \shortstack{Loss\\weight $\lambda$} & \shortstack{Params\\(M)}\\\midrule
Pi3X & After local block 11 & 5 & 20,000 & 0.006 & 241.92\\
VGGT-$\Omega$ & After frame block 4 & 17 & 20,000 & 0.006 & 241.93\\
DA3 Giant & After block 18 & 1 & 20,000 & 0.100 & 543.74\\
4RC & After block 18 & 2 & 20,000 & 0.05648 & 543.75\\
Point4D & After block 18 & 2 & 20,000 & 0.1276 & 548.47\\\bottomrule
\end{tabular*}
\end{table}

Table~\ref{app:t:config} lists the backbone interfaces using zero-based layer indices. Pi3X uses $14\times14$ patches, while VGGT-$\Omega$ uses $16\times16$ patches. The next global-attention layers used for supervision are specified below. Table~\ref{app:t:variants} lists the backbone variants used in each supplementary experiment.

\begin{table}[htbp]
\centering
\tabcap{app:t:variants}{Model configurations used across supplementary experiments}{All standard predictors use 20,000 updates; only the attention-loss ablation uses 3,000 updates.}
\footnotesize\renewcommand{\arraystretch}{1.06}\begin{tabular*}{\linewidth}{@{\extracolsep{\fill}}p{.40\linewidth}p{.54\linewidth}@{}}\toprule
Experiment & Backbone configuration\\\midrule
Token-motion \& prior tests (Secs.~\ref{app:sec:mot},~\ref{app:sec:cam}) & Pi3X\\
Linear-token ablation (Sec.~\ref{app:sec:predictor-abl}) & All five backbones incl. VGGT-$\Omega$512 \& $\Omega$416\\
Guidance ablation (Sec.~\ref{app:sec:guide-abl}) & Pi3X and VGGT-$\Omega$512, w/ and w/o\\
Attention-loss ablation (Sec.~\ref{app:sec:attn-abl}) & Pi3X, both objectives\\
Known-camera benchmark (Sec.~\ref{app:sec:gt-camera}) & All five backbones incl. VGGT-$\Omega$512 \& $\Omega$416\\
Fitted-camera $\Omega$ comparison (Sec.~\ref{app:sec:omega-compare}) & VGGT-$\Omega$512 and VGGT-$\Omega$416\\
Specified-viewpoint benchmark (Sec.~\ref{app:sec:novel-view}) & All five backbones (Pi3X, $\Omega$416, DA3, Point4D, 4RC)\\
Supplementary depth videos (Sec.~\ref{app:sec:dense-videos}) & Pi3X\\\bottomrule
\end{tabular*}
\end{table}

\subsection{Training Data, Supervision, and Optimization}\label{app:sec:training}
All standard predictors across the five backbones, including both VGGT-$\Omega$ checkpoints, are trained on the same 24,000 windows sampled from six domains (Table~\ref{app:t:train}), containing $N\in\{3,5,7,9,12\}$ observed frames and $M\in\{1,4,8,12,16\}$ strictly interior targets for 210,120 window--target pairs in total. On A2D, Dynamic Replica, and TartanAir, sampling additionally balances distance to the nearer endpoint so long intervals do not over-represent near-endpoint queries. All Dynamic Replica and TartanAir sequences used in Secs.~\ref{app:sec:cam} and~\ref{app:sec:attn-abl} are strictly disjoint from this training split.

\begin{table}[htbp]
\centering
\tabcap{app:t:train}{Training window distribution across six datasets}{All standard predictors across the five backbones share this exact 24,000-window training split.}
\footnotesize\renewcommand{\arraystretch}{1.06}\begin{tabular*}{.92\linewidth}{@{\extracolsep{\fill}}lccccccc@{}}\toprule
& A2D & Cityscapes & Dynamic Replica & JHMDB & KITTI & TartanAir & Total\\\midrule
Windows & 4,800 & 3,200 & 8,400 & 600 & 3,000 & 4,000 & 24,000\\\bottomrule
\end{tabular*}
\end{table}

\lead{Constructing inputs and supervision} We encode the $N$ observed RGB frames jointly without target images to obtain the predictor's input tokens. To generate supervision $\F^\star_{\tau_j}$ for target~$\tau_j$, we encode that target image jointly with the $N$ observations in a separate backbone pass and retain the target's patch and special tokens. To supply a matching camera condition during training, we estimate observed depths and target cameras in a joint geometry pass over all observations and targets, then reorganize observed tokens accordingly. At inference, geometry is estimated solely from observed frames and the target camera is obtained by trajectory fitting (Table~\ref{app:t:source}).

\begin{table}[htbp]
\centering
\tabcap{app:t:source}{Comparison of inputs and supervision signals at training versus inference}{During training, target RGB supplies reference tokens and the aligned camera condition; default evaluation uses observed RGB alone.}
\footnotesize\renewcommand{\arraystretch}{1.06}\begin{tabular*}{\linewidth}{@{\extracolsep{\fill}}p{.27\linewidth}p{.36\linewidth}p{.31\linewidth}@{}}\toprule
Quantity & Training & Default evaluation\\\midrule
Conditioning tokens & Observed RGB & Observed RGB\\
Depth for reorganization & Observed depth (joint geometry pass) & Observed depth from backbone\\
Target camera prior & Joint geometry pass (obs. + targets) & Trajectory fitted on observations\\
Reference target tokens & One target with all observations & Token diagnostics only\\
Reference target geometry & Not supplied to predictor & Evaluation only\\\bottomrule
\end{tabular*}
\end{table}

\lead{Training objective} Each target is supervised by feature MSE $\mathcal L_{\mathrm{feat},j}$ over all patch and special tokens (main-paper Eq.~(8)) plus attention consistency $\mathcal L_{\mathrm{attn},j}$ (main-paper Eq.~(9)). For $\mathcal L_{\mathrm{attn},j}$, predicted and reference target patch tokens act as separate queries to the next global-attention layer---global layer~23 in Pi3X, inter-frame block~4 in VGGT-$\Omega$, and block~19 in DA3, 4RC, and Point4D---attending over identical observed patch keys with native $1/\sqrt{64}$ scaling and temperature~1 while excluding special tokens. Normalizing logits into distributions $\hat p_{jhq}$ and $p^\star_{jhq}$ over observed patch keys~$k$, the window loss is
\[
 \mathcal L_w=\frac{1}{M}\sum_{j=1}^{M}\left[
 \mathcal L_{\mathrm{feat},j}+
 \lambda\,\underbrace{\frac{1}{n_h n_q}\sum_{h,q}\sum_k
 p^\star_{jhqk}\log\frac{p^\star_{jhqk}}{\hat p_{jhqk}}}_{\mathcal L_{\mathrm{attn},j}}\right],
\]
where $n_h$ and $n_q$ denote the numbers of attention heads and target query patch tokens. The window loss $\mathcal L_w$ is averaged equally across all windows in each batch regardless of~$M$.

\lead{Optimization} Keeping all backbone parameters frozen, we optimize the predictor and learnable reorganization modules for 20,000 updates with a global batch size of 16 windows using AdamW with $\beta_1=0.9$, $\beta_2=0.95$, and $\epsilon=10^{-8}$, linear warmup over 1,000 updates to $2\times 10^{-4}$, and cosine decay to $2\times 10^{-5}$. Weight decay is 0.05 for tensors with $\ge 2$ dimensions and 0 for vectors and scalars. Forward passes use BF16 autocasting, both $\mathcal L_{\mathrm{feat}}$ and $\mathcal L_{\mathrm{attn}}$ are computed in FP32, and global gradient norms are clipped to~1.

\subsection{Inference Efficiency and Training Speed}\label{app:sec:efficiency}
Table~\ref{app:t:infer-eff} reports end-to-end and per-stage inference latency alongside peak GPU memory on a single 32\,GB NVIDIA GeForce RTX 5090 using PyTorch 2.8.0 and CUDA 12.8 with BF16 autocasting and TF32 disabled across all five backbones. Each model is timed over the same 50 real evaluation windows after 10 warmup runs at batch size~1 with 7 observed frames and 1 target query, starting from preprocessed RGB tensors already resident on GPU and excluding disk I/O, image preprocessing, scoring, and saving. The \emph{Obs.\ proc.} stage covers observed-frame backbone encoding together with observed depth and camera estimation, while end-to-end total latency, measured in an independent uninstrumented pass, also includes CPU spline camera fitting; per-stage timings use explicit synchronization and therefore do not sum exactly to the total. Across all five backbones, the learned token predictor adds 8.3--16.7\,ms per query, under 3\% of total runtime. Together, token reorganization and prediction account for 16.6\%--25.0\% of end-to-end latency, with observed-frame processing and native backbone decoding making up the remainder.

\begin{table}[htbp]
\centering
\tabcap{app:t:infer-eff}{Single-GPU inference latency and peak memory on NVIDIA GeForce RTX 5090}{Mean latency in milliseconds and peak allocated VRAM in decimal GB across 50 real windows with 7 observed frames and 1 target query across all five backbones.}
\fontsize{7.6}{9.2}\selectfont
\setlength{\tabcolsep}{3.0pt}\renewcommand{\arraystretch}{1.15}
\begin{tabular*}{\linewidth}{@{\extracolsep{\fill}}lccccccc@{}}\toprule
Backbone & Input $H\times W$ & \shortstack{Obs. proc.\\(ms)} & \shortstack{Reorg.\\(ms)} & \shortstack{Predictor\\(ms)} & \shortstack{Decode\\(ms)} & \shortstack{Total\\(ms)} & \shortstack{Peak VRAM\\(GB)}\\\midrule
Pi3X & $448\times 588$ & 416.2 & 146.3 & 16.5 & 168.3 & 746.2 & 8.60\\
VGGT-$\Omega$512 & $448\times 592$ & 220.7 & 111.8 & 8.3 & 141.3 & 480.4 & 5.98\\
DA3 Giant & $448\times 588$ & 420.1 & 142.8 & 16.3 & 377.7 & 955.7 & 10.73\\
4RC & $448\times 588$ & 403.8 & 141.2 & 16.3 & 348.5 & 911.6 & 10.38\\
Point4D & $448\times 588$ & 422.5 & 141.1 & 16.7 & 344.5 & 923.2 & 11.38\\\bottomrule
\end{tabular*}
\end{table}

Table~\ref{app:t:train-speed} summarizes multi-GPU optimizer-step training speed on 8$\times$ NVIDIA GeForce RTX 5090 GPUs under distributed data parallelism with a global batch size of 16 windows, excluding the first 1,000 warmup updates, with Pi3X logging every 10 steps starting at 1,010. Per-step timing logs were not retained for standard 4RC (20K), which shares the 1,536-channel predictor width with DA3 Giant and Point4D. On Pi3X, wall-clock training from checkpoint step~1,000 through step~20,000 took 6.78\,hours, corresponding to 1.285\,s/step or 12.46\,windows/s including checkpointing overhead.

\begin{table}[htbp]
\centering
\tabcap{app:t:train-speed}{Multi-GPU training step latency on 8$\times$ NVIDIA GeForce RTX 5090}{Optimizer-step timing at global batch size 16 windows after the 1,000-step warmup. Per-step timing logs were not retained for standard 4RC (20K).}
\footnotesize\renewcommand{\arraystretch}{1.06}\begin{tabular*}{.84\linewidth}{@{\extracolsep{\fill}}lccc@{}}\toprule
Training configuration & Logged step range & Median (s/step) & P90 (s/step)\\\midrule
VGGT-$\Omega$512 (20K) & 1,001--20,000 & 0.828 & 1.785\\
Pi3X (20K) & 1,010--20,000 & 1.186 & 2.260\\
DA3 Giant (20K) & 1,001--20,000 & 1.901 & 3.781\\
Point4D (20K) & 1,001--20,000 & 1.892 & 3.784\\\bottomrule
\end{tabular*}
\end{table}

\section{Data and Evaluation Protocols}\label{app:sec:eval}
\subsection{Benchmark Sampling and Calibration}\label{app:sec:eval-sampling}
All methods receive identical observed frames and query timestamps and are evaluated against the ground-truth depth and 3D geometry of the actual withheld frame. In the main benchmark, target cameras are estimated from observations alone, whereas Sec.~\ref{app:sec:gt-camera} supplies the GT target camera.

Windows are selected prior to running any model based on temporal spacing, observation/target counts, and camera-motion coverage, yielding 6,394 queries across 1,043 windows in eight datasets (Table~\ref{app:t:data}). Each target is uniquely identified by its $(\text{window}, \text{frame})$ pair because a frame may be queried from different observation contexts. Five Sintel queries lack sufficient reference support for PE in the Pi3X linear-token diagnostic; Sec.~\ref{app:sec:scores} details metric-specific target matching.

\begin{table}[htbp]
\centering
\tabcap{app:t:data}{Evaluation windows and query counts across eight datasets}{Valid PE counts reflect the Pi3X linear-token diagnostic, where five Sintel queries lack sufficient valid observed pixels to estimate the history depth scale $s_H$. Gap denotes median / maximum inter-observation interval in seconds, with NRGBD using nominal 30\,fps frame timing. Paired comparisons use metric-specific intersections (Sec.~\ref{app:sec:scores}).}
\footnotesize\renewcommand{\arraystretch}{1.06}\begin{tabular*}{.92\linewidth}{@{\extracolsep{\fill}}lcccccc@{}}\toprule
Domain & Windows & Queries & Valid PE & Obs./win. & Queries/win. & Gap med./max (s)\\\midrule
\readtable appendix/tables/samples.tex
\bottomrule\end{tabular*}
\end{table}

\lead{Within-window sampling} For static scenes across ETH3D, NRGBD, and ScanNet++, each window selects $N\in\{3,5,7\}$ observations and allocates $M\in\{3,4,5,8,12\}$ targets in a 20\%/20\%/30\%/20\%/10\% ratio before integer rounding, split evenly between single-interval and multi-interval query layouts. NRGBD similarly balances uniform and nonuniform spacing across 72 windows from nine scenes spanning 407 non-overlapping targets, augmented by eight ICL-NUIM~\emph{kt0} windows~\hyperlink{bib-icl}{[S1]}; normalized frame indices at a nominal 30\,fps rate govern sampling quotas.

\lead{Reference depth and calibration} On BONN-D and TUM-D, integer RGB-D depth maps are converted to meters by dividing by 5,000 and resampled via nearest neighbor to preserve missing-depth masks; point-cloud evaluation uses calibrated undistorted rays on BONN-D and registered-grid intrinsics on TUM-D. On Sintel, we evaluate the \emph{final} pass and exclude \emph{ambush\_2}, \emph{temple\_2}, and \emph{temple\_3} across both fitted- and known-camera protocols under the fixed evaluation split. In Tables~\ref{app:t:oracledepth} and~\ref{app:t:oraclecloud}, Sintel$^\ast$ is a post-hoc sensitivity analysis that additionally excludes four \emph{mountain\_1} windows, retaining 76 of 80 windows and 528 candidate targets, and aggregates all 18 methods on the unified per-metric common valid support. Those four windows exhibit severe inconsistencies between target and observation depth scales under known-camera conditioning, strongly amplifying uncapped point error; this exclusion is a post-hoc sensitivity analysis rather than a ground-truth validity filter. All methods share identical reference masks and crops on each target.

\lead{Mechanism and specified-viewpoint datasets} The rotation-stratified guidance ablation (Sec.~\ref{app:sec:guide-abl}) uses 119 ADT windows and the same 80-window NRGBD/ICL evaluation set used in the main benchmark totaling 199 windows and 1,078 matched targets. Token-motion diagnostics (Sec.~\ref{app:sec:mot}) use a synthetic cuboid scene and fixed-camera MOVi-D pairs detailed in Sec.~\ref{app:sec:motion-protocol}. For the specified novel-view geometry benchmark (Sec.~\ref{app:sec:novel-view}), we evaluate six static benchmarks from 670 planned windows and 2,203 targets and five dynamic benchmarks from 735 planned windows and 3,950 targets under per-metric common-target intersection. Dataset-level counts after per-metric common-target intersection are reported in Table~\ref{app:t:view-support}.

\begin{table}[htbp]
\centering
\tabcap{app:t:view-support}{Common evaluation support for specified-viewpoint reconstruction}{Counts are reported separately for $\D$ and CD after intersecting valid targets across methods. The initial static and dynamic pools contain 670/2,203 and 735/3,950 windows/targets, respectively. NRGBD includes ICL-NUIM \emph{kt0}. OSN and LBM denote Object Scale Network and Large Behavior Models, respectively.}
\footnotesize
\begin{tabular*}{.94\linewidth}{@{\extracolsep{\fill}}lrrrr@{}}\toprule
& \multicolumn{2}{c}{$\D$} & \multicolumn{2}{c}{CD}\\
Dataset & Windows & Targets & Windows & Targets\\\midrule
\multicolumn{5}{l}{\textit{Static scenes}}\\
ScanNet++ & 148 & 296 & 129 & 238\\
DTU~\hyperlink{bib-dtu}{[S4]} & 15 & 60 & 15 & 60\\
ETH3D high-res & 18 & 90 & 18 & 72\\
7-Scenes~\hyperlink{bib-7scenes}{[S5]} & 106 & 585 & 103 & 524\\
BundleFusion~\hyperlink{bib-bundlefusion}{[S6]} & 77 & 154 & 68 & 126\\
NRGBD + ICL \emph{kt0} & 64 & 365 & 62 & 340\\
\textbf{Static total} & \textbf{428} & \textbf{1,550} & \textbf{395} & \textbf{1,360}\\\midrule
\multicolumn{5}{l}{\textit{Dynamic scenes}}\\
Syn4D~\hyperlink{bib-syn4d}{[S9]} & 48 & 192 & 48 & 192\\
ParallelDomain-4D~\hyperlink{bib-gcd}{[S3]} & 345 & 1,380 & 345 & 1,380\\
OSN~\hyperlink{bib-osn}{[S10]} & 25 & 250 & 25 & 250\\
LBM~\hyperlink{bib-lbm}{[S11]} & 203 & 1,624 & 203 & 1,624\\
SceneHub4D~\hyperlink{bib-scenehub4d}{[S12]} & 88 & 352 & 82 & 301\\
\textbf{Dynamic total} & \textbf{709} & \textbf{3,798} & \textbf{703} & \textbf{3,747}\\\bottomrule
\end{tabular*}
\end{table}

 All methods receive sparse observed RGB frames, source calibrations, and known target camera intrinsics and extrinsics without target RGB or target GT depth, and map target cameras into their native coordinate frames using observed cameras alone; dynamic benchmarks supply four bracketing observations with withheld intermediate timestamps and disjoint target camera IDs, while static source counts, pseudo-timestamps, per-method extraction, per-metric target filtering, and DTU ICP scaling are detailed in Sec.~\ref{app:sec:output-recipes}.

\subsection{Method-Specific Output Procedures}\label{app:sec:output-recipes}
To complement the high-level baseline descriptions in main-paper Sec.~4.1, we specify the exact camera-fitting, interpolation, and projection steps used to extract depth maps and point clouds from each method family.

\lead{Linear token interpolation}\label{app:sec:linear-definition} Replacing GBF's learned predictor and geometry guidance with fixed-grid interpolation, we encode the observed frames once and linearly blend bracketing tokens at each spatial coordinate~$u$ in FP32:
\[
 \widehat{\F}^{\rm lin}_{\tau}(u)=(1-\alpha)\F_a(u)+\alpha\F_b(u),\qquad \alpha=\frac{\tau-t_a}{t_b-t_a},
\]
before decoding with the original observed tokens through the identical backbone decoder.

\lead{GBF and trajectory-fitted cameras} Observed depths, intrinsics, and camera-to-world poses are estimated by the selected backbone. We fit a cubic Hermite spline to observed camera centers with finite-difference time tangents and a SciPy $\mathrm{SO}(3)$ rotation spline to observed orientations, while interpolating focal lengths in log space and principal points linearly in pixels between bracketing observations. Evaluating this trajectory at $\tau$ supplies the camera prior for token reorganization; GBF then decodes each target alongside the observed tokens and retains the decoded camera for evaluation.

\lead{Frame interpolation, Gaussian rendering, and continuous motion} BiM-VFI, IFE, and VTinker synthesize target RGB from the two bracketing observations, which Pi3X jointly reconstructs with all observed frames independently per target. C4G and TokenGS render target RGB from the Pi3X-fitted trajectory camera before Pi3X reconstruction, and are scored with the reconstructed camera. DGGT, MoVieS, and UFO, with UFO conditioning on the two bracketing frames, render depth directly from the fitted camera and back-project it to 3D points; Trace Anything evaluates 3D point trajectories at $\tau$ and projects them into the fitted camera for depth.

\lead{Specified-viewpoint conditioning and inference} In Sec.~\ref{app:sec:novel-view}, all five GBF backbones---Pi3X, VGGT-$\Omega$416, DA3, Point4D, and 4RC---use their existing 20K checkpoints without multi-view fine-tuning; when multiple target viewpoints share the same timestamp, GBF (Pi3X) decodes each viewpoint independently alongside the observations so distinct cameras are not conflated with sequential frames. To supply the target camera prior in each model's native coordinate system, every method estimates a $\mathrm{Sim}(3)$ similarity transform between the ground-truth world frame and its native frame solely from the observed cameras, without target RGB or ground-truth depth, and applies that fixed transform to the target camera. GBF (Pi3X) estimates this ground-truth-to-native similarity transform directly via SVD, whereas the remaining four backbones and external adapters estimate the native-to-ground-truth transform via rotation averaging and invert it for the target pose; both paths rely exclusively on observed cameras.

\lead{Specified-viewpoint baselines and back-projection} Gaussian baselines differ from the main-paper monocular pipeline: rather than rendering target RGB for Pi3X reconstruction, C4G and TokenGS render Gaussian depth directly at the specified target camera without target-RGB Pi3X refinement, with C4G retaining its native $\alpha\ge 0.5$ validity gate while all other methods use positive finite depth masks. DA3-GS uses DA3 Giant's native Gaussian head to predict static 3D Gaussians from observed RGB alone and renders expected axial depth at the target camera. RnG~\hyperlink{bib-rng}{[S7]} uses its official FP32/BF16 release to cache source-view key--value features with its own estimated source cameras and queries target camera rays at $256\times 256$ to decode point-map depth, whereas MoAI~\hyperlink{bib-moai}{[S8]} estimates source geometry via VGGT and runs 20-step dual image--geometry point-map diffusion to output target-view geometry directly without intermediate RGB-to-depth estimation. We back-project predicted depths into target-local point clouds using the intrinsics associated with each method's output, retaining GBF's decoded intrinsics rather than replacing them with the supplied target intrinsics.

\lead{Specified-viewpoint sampling, common support, and CD scaling} On static benchmarks, windows supply 2 observed frames on DTU, 4 on ScanNet++ and BundleFusion, 5 on ETH3D high-res, and 3, 5, or 7 on 7-Scenes and NRGBD; static methods ignore timestamps, whereas dynamic methods assign uniform ordered pseudo-timestamps $\mathrm{linspace}(0,1,H)$ to the $H$ source frames and a fixed interior query pseudo-timestamp of $0.382$ as an interface convention rather than physical motion. Common evaluation support is constructed independently per metric at the individual target level across the full candidate pool: a target ID indexed by frame, view, and timestamp enters metric $k$'s support only when every evaluated method yields a finite score on that target, retaining remaining valid targets within partially valid windows and excluding a window only when zero common targets remain before equal-window averaging. Surface CD uses the identical Umeyama $\mathrm{Sim}(3)$ and 30-iteration rigid point-to-point ICP procedure from Sec.~\ref{app:sec:scores}, with the default 0.1 GT-unit correspondence threshold on all benchmarks except DTU, where the ICP threshold is scaled from 100 scanner units via each window's scanner-to-scene calibration.

\lead{Explicit geometric interpolation} Each explicit baseline uses its own backbone's observed geometry and fitted trajectory. For the 3D backbones Pi3X, DA3, and VGGT-$\Omega$, let $f$ be the forward RAFT flow at left-frame pixel~$u$ and $b$ the bilinearly sampled backward flow at $u+f$. A correspondence is accepted if it projects in-bounds, both 3D points and flows are finite, and $\|f+b\|_2^2 \le 0.01(\|f\|_2^2+\|b\|_2^2)+0.5$ with $f, b$ in pixels. Matched anchors $X_a, X_b$ are linearly interpolated to $X_a+\alpha(X_b-X_a)$ and symmetrically from the right frame with weight $1-\alpha$, while unmatched anchors remain stationary. For the 4D backbones 4RC and Point4D, we directly interpolate native 3D point trajectories. Resulting point clouds are rasterized into the fitted camera, retaining the nearest positive depth per pixel and leaving uncovered pixels empty.

\subsection{Depth, Point-Cloud Metrics, and Aggregation}\label{app:sec:scores}
\lead{Validity and depth metrics} Let $G$ denote valid ground-truth target pixels within the evaluation crop, retaining $0<D^\star<70$\,m on Sintel final and $0<D^\star<999$\,m on StaDy4D, and $V\subseteq G$ pixels with positive finite predicted depth unfiltered by confidence. Grid conversions apply a common crop and half-pixel convention. Using per-target median scale $s_T=\operatorname{med}_V D^\star / \operatorname{med}_V \hat D$, we compute
\[
 \A=\frac{1}{|V|}\sum_{p\in V}\frac{|s_T\hat D_p-D^\star_p|}{D^\star_p},\qquad
 \D=\frac{100}{|G|}\sum_{p\in V}
 \mathbf 1\!\left[\max\!\left(\frac{s_T\hat D_p}{D^\star_p},\frac{D^\star_p}{s_T\hat D_p}\right)<1.25\right].
\]
Uncovered pixels in $G\setminus V$ count as failures for $\D$; targets with $|V|=0$ yield $\D=0$ and undefined AbsRel, while targets with $|G|=0$ are excluded. Because each target has its own depth scale, shared across all evaluated regions in that frame, the depth metrics capture shape accuracy while removing some temporal scale variation.

\lead{Point error (PE) in the first observed camera frame} Following VGGT-$\Omega$~\hyperlink{bib-omega}{[35]}, predicted depth $\hat D_p$ is back-projected to $\hat x_p=\hat D_p\hat K^{-1}(u,v,1)^\top$ and transformed into the first observed camera frame via relative pose $\hat T_0^{-1}\hat T_\tau=(\hat R,\hat t)$, while reference depth is back-projected with calibrated sensor rays and transformed via $(T_0^\star)^{-1}T_\tau^\star$. To put the two point maps on a common scale, we use depths from the observations that produced the target reconstruction: for RGB-based reconstruction, the observations decoded alongside that synthesized image, and for explicit interpolation, the anchor reconstruction. Retaining observed frames with at least 16 jointly valid pixels, we pool those pixels across frames and set $s_H$ to the ratio of median reference depth to median predicted depth. Over target pixels $V_{\rm 3D}$ where both 3D points are valid and finite,
\[
 \mathrm{PE}=\frac{1}{|V_{\rm 3D}|}\sum_{p\in V_{\rm 3D}}
 \left\|s_H(\hat R\hat x_p+\hat t)-(R^\star x^\star_p+t^\star)\right\|_2.
\]
The observation-derived scale $s_H$ multiplies both the predicted local point and the relative camera translation. We report uncapped PE without post-hoc registration so target pose, intrinsics, and scale errors all enter PE. Pixels without a corresponding prediction incur no fixed penalty, and targets without a valid $s_H$ are excluded.

\lead{Chamfer distance (CD)} Following the non-DTU protocol of $\pi^3$~\hyperlink{bib-pi}{[38]}, we register the target-local predicted cloud $P$ on $V$ to the full valid reference cloud $Q$ on $G$ via Umeyama similarity alignment followed by rigid point-to-point ICP with correspondence threshold 0.1 reference units---except DTU in Sec.~\ref{app:sec:novel-view}, where the threshold is scaled from 100 scanner units as noted in Sec.~\ref{app:sec:output-recipes}---up to 30 iterations, and relative fitness and RMSE tolerances $10^{-6}$, and compute unsquared
\[
 {\rm Acc}=\frac{1}{|P|}\sum_{p\in P}\min_{q\in Q}\|p-q\|_2,\quad
 {\rm Comp}=\frac{1}{|Q|}\sum_{q\in Q}\min_{p\in P}\|q-p\|_2,\quad
 {\rm CD}=\tfrac12({\rm Acc}+{\rm Comp}).
\]
Completion measures how far each reference point lies from the nearest predicted point, so missing regions can increase completion error, although a nearby incorrect surface can still yield a small distance. CD evaluates surface shape after registration, whereas PE retains the effects of the estimated camera and observation-derived scale.

\lead{Equal-window aggregation} To prevent long windows from dominating dataset averages, we average valid targets $T_w$ within each window $w$ first and then average equally over contributing windows $\mathcal W$:
\[
 \bar m=\frac{1}{|\mathcal W|}\sum_{w\in\mathcal W}\frac{1}{|T_w|}\sum_{t\in T_w}m_{w,t}.
\]
Paired comparisons across the 18 methods in Sec.~\ref{app:sec:gt-camera} intersect valid $(\text{window},\text{frame})$ identifiers separately per metric prior to averaging. In the post-hoc Sintel$^\ast$ sensitivity analysis (Tables~\ref{app:t:oracledepth} and~\ref{app:t:oraclecloud}), intersecting all 18 methods after excluding the four \emph{mountain\_1} windows yields 66 windows and 449 common valid targets for AbsRel, CD, and PE, excluding 10 windows where at least one baseline has zero valid coverage, and 76 windows and 528 targets for $\D$, where zero-coverage predictions score 0 under the full reference-mask denominator. Each method retains its own valid-pixel mask for AbsRel and PE, while $\D$ uses the full valid reference mask. An undefined target metric is excluded from the mean.

\subsection{Camera Alignment, Perturbations, and Pose Metrics}\label{app:sec:token-protocol}
In a common coordinate frame, rotation error between $R$ and $R^\star$ is $e_{\mathrm{rot}}=180\arccos(\mathrm{clip}((\mathrm{tr}(R^{\star\top}R)-1)/2,-1,1))/\pi$ degrees, and camera-center error is Euclidean distance.

\lead{Joint token intervention (Sec.~\ref{app:sec:cam-factorial})} On the 53 Dynamic Replica windows, static patch correspondences between frames~$A$ and~$B$ are constructed from GT depth, calibration, static-surface labels, and bidirectional visibility checks, while dynamic correspondences use GT mesh vertex trajectories mutually visible across $(A,C,B)$ requiring $\ge 3$ voting vertices, $\ge 25\%$ mutual visibility support per patch, and motion $\ge 0.02$ world units. Merging static and dynamic pairs yields 21,949 static and 1,757 dynamic correspondences, averaging 33.81\% patch coverage per frame with dynamic pairs taking precedence on 76 overlapping slots. Both shuffled conditions apply the same seeded random shuffling of token positions over the joint patch set. Absolute trajectory error (ATE) is the RMSE of the three camera centers in native GT coordinate units after $\mathrm{Sim}(3)$ alignment, and relative rotation error averages all three frame pairs. For pure-yaw warping (Sec.~\ref{app:sec:cam-yaw}), we rotate around the camera's vertical $+y$ axis under the OpenCV convention of $+x$ right, $+y$ down, and $+z$ forward in frame~$B$'s camera frame at fixed center via $H=KR_{\mathrm{yaw}}(\theta)K^{-1}$, and measure signed yaw change relative to the zero-rotation readout.

\lead{Camera-prior following (Sec.~\ref{app:sec:cam-prior})} On 96 stratified validation windows comprising 24 Dynamic Replica and 72 TartanAir windows with up to 3 decoded targets per window and 254 targets in total, we perturb the spline-fitted target camera priors of GBF (Pi3X) along per-window deterministic unit axes $\mathbf a_w$ and $\mathbf b_w$: rotation perturbations right-multiply the target camera pose by $\operatorname{Exp}(\theta[\mathbf a_w]_\times)$ in the target camera frame ($\theta\in\{1^\circ,3^\circ,10^\circ\}$), and translation perturbations shift the target camera center by $\alpha B_w \mathbf b_w$ in the first observed camera frame ($\alpha\in\{0.02,0.10,0.30\}$), where $B_w=\sqrt{\frac{1}{H_w}\sum_{i=1}^{H_w}\|C^{H,\mathrm{native}}_{w,i}-\bar C^{H,\mathrm{native}}_w\|_2^2}$ is the window's input history center RMS dispersion about its mean. Decoded outputs are compared directly in the native first-observed-camera frame relative to the unperturbed baseline output $(R^{\mathrm{out},0}, C^{\mathrm{out},0})$ via actual rotation change $A_R=\operatorname{angle}((R^{\mathrm{out},0})^\top R^{\mathrm{out},\delta})$ and normalized center shift $A_C=100\|C^{\mathrm{out},\delta}-C^{\mathrm{out},0}\|_2/B_w$, averaged within each window and then equally across windows. For Secs.~\ref{app:sec:gt-camera} and~\ref{app:sec:novel-view}, coordinate alignment is estimated solely from observed cameras and applied to the withheld camera.

In Table~\ref{app:t:qk}, \emph{Trans.} ($^\circ$) measures the angular error between the predicted and ground-truth unit relative translation direction vectors across all camera pairs connecting each queried target to the observed frames in its window, averaged per target and then equally over windows. \emph{AUC@5} (\%) computes the area under the cumulative accuracy curve up to a $5^\circ$ threshold of the combined pair error $\max(e_{\mathrm{rot}}, e_{\mathrm{trans}})$ over those same target--observation pairs, aggregated within each window and averaged equally across windows.

\subsection{Token-Motion Diagnostics}\label{app:sec:motion-protocol}
All diagnostics in Sec.~\ref{app:sec:mot} use Pi3X tokens and the standard GBF predictor, comparing reference tokens encoded jointly with target RGB, GBF predictions, and fixed-grid linear interpolation from Sec.~\ref{app:sec:linear-definition}.

\lead{Surface matching} The synthetic cuboid sequence is rendered at $640\times 480$. Each of the 168 valid foreground patches in the first frame queries all spatial tokens at the midpoint by cosine similarity, with displacements measured in $14\times 14$ patch-grid cells.

\lead{Signed-depth readout} An $L_2$-regularized ridge regressor maps raw 1,024-dimensional same-patch token differences $\F_{t_2}(p)-\F_{t_1}(p)$ to patchwise mean log-depth change $\Delta \log D(p)$ averaged over valid GT pixels per patch. Fitted on six separate NRGBD and Sintel windows spanning 50 targets and 44 consecutive pairs with standard feature centering and ridge regularization selected on the fitting split, the readout weights are held fixed across all three token sources on MOVi-D. The two fixed-camera MOVi-D pairs have unchanged camera extrinsics and non-overlapping foreground masks across the two target timestamps.

\begingroup\small\setlength{\parskip}{1.5pt}
\vspace{-4pt}\section*{References}\vspace{-3pt}
\noindent\hypertarget{bib-omega}{[35]} Jianyuan Wang, Minghao Chen, Shangzhan Zhang, Nikita Karaev, Johannes Sch\"onberger, Patrick Labatut, Piotr Bojanowski, David Novotny, Andrea Vedaldi, and Christian Rupprecht. VGGT-$\Omega$. In \emph{Proceedings of the IEEE/CVF Conference on Computer Vision and Pattern Recognition (CVPR)}, pages 21486--21499, 2026.\par
\noindent\hypertarget{bib-pi}{[38]} Yifan Wang, Jianjun Zhou, Haoyi Zhu, Wenzheng Chang, Yang Zhou, Zizun Li, Junyi Chen, Jiangmiao Pang, Chunhua Shen, and Tong He. $\pi^3$: Permutation-equivariant visual geometry learning. In \emph{International Conference on Learning Representations (ICLR)}, 2026.\par
\smallskip
\noindent\hypertarget{bib-icl}{[S1]} Ankur Handa, Thomas Whelan, John McDonald, and Andrew J.~Davison. A benchmark for RGB-D visual odometry, 3D reconstruction and SLAM. In \emph{IEEE International Conference on Robotics and Automation (ICRA)}, 2014.\par
\noindent\hypertarget{bib-kubric}{[S2]} Klaus Greff, Francois Belletti, Lucas Beyer, Carl Doersch, Yilun Du, Daniel Duckworth, David J.~Fleet, Dan Gnanapragasam, Florian Golemo, Charles Herrmann, Thomas Kipf, Abhijit Kundu, Dmitry Lagun, Issam Laradji, Hsueh-Ti Derek Liu, Henning Meyer, Yishu Miao, Derek Nowrouzezahrai, Cengiz Oztireli, Etienne Pot, Noha Radwan, Daniel Rebain, Sara Sabour, Mehdi S.~M.~Sajjadi, Matan Sela, Vincent Sitzmann, Austin Stone, Deqing Sun, Suhani Vora, Ziyu Wang, Tianhao Wu, Kwang Moo Yi, Fangcheng Zhong, and Andrea Tagliasacchi. Kubric: A scalable dataset generator. In \emph{Proceedings of the IEEE/CVF Conference on Computer Vision and Pattern Recognition (CVPR)}, 2022.\par
\noindent\hypertarget{bib-gcd}{[S3]} Basile Van Hoorick, Rundi Wu, Ege Ozguroglu, Kyle Sargent, Ruoshi Liu, Pavel Tokmakov, Achal Dave, Changxi Zheng, and Carl Vondrick. Generative Camera Dolly: Extreme monocular dynamic novel view synthesis. In \emph{European Conference on Computer Vision (ECCV)}, 2024.\par
\noindent\hypertarget{bib-dtu}{[S4]} Rasmus Jensen, Anders Dahl, George Vogiatzis, Engin Tola, and Henrik Aan{\ae}s. Large scale multi-view stereopsis evaluation. In \emph{Proceedings of the IEEE Conference on Computer Vision and Pattern Recognition (CVPR)}, 2014.\par
\noindent\hypertarget{bib-7scenes}{[S5]} Jamie Shotton, Ben Glocker, Christopher Zach, Shahram Izadi, Antonio Criminisi, and Andrew Fitzgibbon. Scene coordinate regression forests for camera relocalization in RGB-D images. In \emph{Proceedings of the IEEE Conference on Computer Vision and Pattern Recognition (CVPR)}, 2013.\par
\noindent\hypertarget{bib-bundlefusion}{[S6]} Angela Dai, Matthias Nie{\ss}ner, Michael Zollh\"ofer, Shahram Izadi, and Christian Theobalt. BundleFusion: Real-time globally consistent 3D reconstruction using on-the-fly surface reintegration. \emph{ACM Transactions on Graphics (TOG)}, 36(4), 2017.\par
\noindent\hypertarget{bib-rng}{[S7]} Mochu Xiang, Zhelun Shen, Xuesong Li, Jiahui Ren, Jing Zhang, Chen Zhao, Shanshan Liu, Haocheng Feng, Jingdong Wang, and Yuchao Dai. RnG: A unified transformer for complete 3D modeling from partial observations. In \emph{Proceedings of the IEEE/CVF Conference on Computer Vision and Pattern Recognition (CVPR)}, 2026.\par
\noindent\hypertarget{bib-moai}{[S8]} Min-Seop Kwak, Junho Kim, Sangdoo Yun, Dongyoon Han, Taekyoung Kim, Seungryong Kim, and Jin-Hwa Kim. MoAI: Aligned novel view image and geometry synthesis via cross-modal attention instillation. In \emph{International Conference on Learning Representations (ICLR)}, 2026.\par
\noindent\hypertarget{bib-syn4d}{[S9]} Zeren Jiang, Yushi Lan, Yihang Luo, Yufan Deng, Zihang Lai, Edgar Sucar, Christian Rupprecht, Iro Laina, Diane Larlus, Chuanxia Zheng, and Andrea Vedaldi. Syn4D: A multiview synthetic 4D dataset. In \emph{European Conference on Computer Vision (ECCV)}, 2026.\par
\noindent\hypertarget{bib-osn}{[S10]} Ziyang Song, Jinxi Li, and Bo Yang. OSN: Infinite representations of dynamic 3D scenes from monocular videos. In \emph{Proceedings of the International Conference on Machine Learning (ICML)}, pages 46089--46120, 2024.\par
\noindent\hypertarget{bib-lbm}{[S11]} TRI LBM Team. A careful examination of large behavior models for multitask dexterous manipulation. \emph{Science Robotics}, 2026.\par
\noindent\hypertarget{bib-scenehub4d}{[S12]} Jaehong Kim, Tao Jin, Mallesham Dasari, Srinivasan Seshan, and Anthony Rowe. SceneHub4D: A dataset and evaluation framework for 6-DoF 4D VR scenes. \emph{IEEE Transactions on Visualization and Computer Graphics (TVCG)}, 32(5):4143--4153, 2026.\par
\endgroup

\clearpage
\endgroup

\end{document}